\documentclass[largeformat]{interact}
\usepackage{epstopdf}
\usepackage{amsmath,amssymb}
\usepackage{natbib}
\usepackage{graphicx}
\usepackage{booktabs}
\usepackage[group-separator={,},group-minimum-digits=4]{siunitx}
\usepackage{tabularx}
\usepackage{float}
\usepackage{placeins}
\usepackage{xcolor}
\usepackage{colortbl}
\usepackage{rotating}
\usepackage{tikz}
\usetikzlibrary{arrows.meta,positioning,calc,fit,backgrounds}
\usepackage[most]{tcolorbox}

\definecolor{ink}{RGB}{15,77,146}
\definecolor{panel}{RGB}{246,248,251}

\newtcolorbox{promptpanel}[2][]{enhanced, breakable, colback=panel,
  colframe=ink!55, boxrule=0.5pt, arc=1.5pt, left=6pt, right=6pt,
  top=8pt, bottom=5pt, title={#2}, fonttitle=\scriptsize\bfseries\sffamily,
  coltitle=white, colbacktitle=ink!85,
  attach boxed title to top left={yshift=-2pt, xshift=6pt},
  boxed title style={arc=1pt, boxrule=0pt, left=4pt, right=4pt,
    top=2.2pt, bottom=2.2pt},
  fontupper=\scriptsize\ttfamily, before upper={\raggedright}, #1}
\usepackage[colorlinks=true,linkcolor=blue,citecolor=blue,urlcolor=blue]{hyperref}
\expandafter\def\expandafter\UrlBreaks\expandafter{\UrlBreaks\do\-}
\newcolumntype{L}{>{\raggedright\arraybackslash}X}


\begin{document}

\articletype{RESEARCH ARTICLE}

\title{Shared roots, national divides: Mapping the commercial data supply network for large language models
}

\author{
\name{Haolang Zhao\textsuperscript{a}, Yunbo Long \textsuperscript{a} and Alexandra Brintrup\textsuperscript{a,b}\thanks{Corresponding Author Haolang Zhao. Email: hz496@cam.ac.uk}}
\affil{\textsuperscript{a} Department of Engineering, University of Cambridge, Cambridge, UK; \textsuperscript{b}The Alan Turing Institute, London, UK}
}

\maketitle

\begin{abstract}
Information on who supplies data and related services to large language model developers is rarely consolidated. We therefore reconstructed the commercial supply network from multiple public sources to assess the risks of shared dependence and trace patterns of cross-border sourcing. Our framework used an initial ontology of entities and relationships, derived from a systematic scoping review of 341 works, to guide research agents as they actively traced supply ties from both developers and suppliers. We then applied ontology-based extraction, hierarchical attribution, entity resolution and independent source verification to the retrieved evidence, identifying 1,950 typed supply relationships among 1,386 nodes. From these transactions, we identified five trading roles and produced, to our knowledge, the first network-wide map of the main flows of data, annotation labour and models between them. Further network analysis showed that leading developers, including OpenAI, Google and Anthropic, shared direct data and labour suppliers more extensively than expected given the number of trading partners on each side. A disruption or contaminated input at a shared supplier could therefore affect several developers, with contamination potentially spreading downstream through model reuse. Community detection without geographic labels revealed clusters along national lines, the two largest centred on US and Chinese firms. Domestic labour and in-house or equity-linked sourcing were more common in mainland China, while US developers relied more on independent suppliers and overseas labour. Developers elsewhere showed similar or mixed patterns. The sourcing arrangements observed in the network shape how regulators can monitor critical suppliers and where they could intervene. Furthermore, amongst the main communities, direct ties between US and Chinese firms were sparse and differed in what they supplied. US firms mainly provided model access to Chinese buyers, while Chinese firms mainly supplied data or annotation to US buyers. Where substitutes are scarce, efforts to gain bargaining power by restricting access to these inputs could push the two supply systems further apart. The resulting network not only provides a system-wide view of commercial data supply, its shared risks and its geopolitical structure, but also gives regulators a tool for setting priorities and choosing oversight methods. Future studies can use the network to identify potential bottlenecks further upstream and simulate how supplier failures or cross-border restrictions could affect downstream firms. Researchers can repeat the mapping to track how these dependencies change over time or adapt the framework to reconstruct other sparsely documented networks.
\end{abstract}


\section{Introduction}
Large language models (LLMs) are now used in everyday life and business \citep{chatterji2025}. In September 2026, 21\% of UK businesses with ten or more employees reported using LLMs for text generation \citep{ons2026bics}. To improve model performance, developers invest in data curation, licensing and production partnerships \citep{meta2024llama3,openai2024ft,scale2025meta}. Developers rely partly on external organizations to supply the training data, annotations and human feedback they need \citep{fmcompetition,muldoon2024,korinek2025}.

These supply relationships expose model development to both supply interruptions and errors or manipulation in training inputs and processes. A supply relationship can end without warning, and either side may act first. Following Meta's investment in data supplier Scale AI in 2025, Google planned to cut ties with Scale, while Microsoft and xAI were also reportedly moving to reduce or end their business with it \citep{reuters_scale2025}. As this case illustrates, a change at a shared supplier can disturb several developers' data sourcing at once. Such disruptions are visible and acute, but can be partly buffered by leading developers' multi-sourcing \citep{ang2017}.

The second class is more hidden. Supply can continue while flawed or manipulated inputs escape detection and are used in training. Training-data poisoning is by now a systematic threat \citep{cina2023}. During instruction tuning, as few as a hundred poison examples can make a chosen trigger phrase produce degenerate outputs across hundreds of unseen tasks \citep{wan2023}. In the medical setting, replacing just 0.001\% of training tokens is enough to make a model more likely to propagate errors, while the poisoned model still passes standard benchmarks \citep{alber2025}.

However, model behaviour depends on more than datasets and upstream models, the source materials for training. It also depends on the personnel, technical assets and methods, and rules within and between firms that shape how these materials are processed \citep{meta2024llama3,miceli2022,leludec2023}. These technical assets and methods include data-processing software, training algorithms and feedback mechanisms \citep{zhao2026survey,lai2025posttraining}. Organizations arrange and oversee these elements both internally and through their supply relationships \citep{miceli2022,leludec2023}. Errors, bias or deliberate manipulation in these processes can affect training inputs and model behaviour \citep{miceli2022,alber2025,openai2025sycophancy}. These problems bypass the protection offered by multi-sourcing, because redundancy guards against loss of supply but does not prevent flawed data from being used. When affected inputs are supplied to several developers, the same problem can enter multiple training pipelines.

Changes in geopolitical restrictions can interrupt these supply relationships and reshape how data supply is organized.
In September 2025, Anthropic extended its regional service restrictions to organizations more than 50\% owned, directly or indirectly, by companies headquartered in excluded regions \citep{anthropic2025restrictions}.
Restrictions based on ownership or location can force firms to change suppliers, potentially disrupting supply and altering the volume and quality of available inputs.
Even the threat of a cut-off can give a government bargaining power if it controls access to a few suppliers that foreign buyers cannot readily replace \citep{farrellnewman2019}.
National strategies also shape how data production is organized.
US firms often outsource annotation abroad, whereas Chinese firms more often keep it in-house or use domestic annotation bases \citep{wu2025}.
Outsourcing abroad can expose a developer to delivery failures or labelling errors at firms beyond the direct reach of its domestic regulators.
Is commercial LLM data supply divided along national lines and, if so, how sharply?
What do the ties between national groups and the way firms organize supply within them imply for risk and oversight?
Assessing exposure to supply interruptions under geopolitical restrictions and the reach of governance over both supply continuity and the integrity of training inputs requires knowing how firms depend on one another within and across countries.

Together, LLM developers, their direct and indirect suppliers, and the supply ties among them form the LLM data supply network. Since the early 2000s, supply-chain studies have examined how dependencies extend beyond direct buyer-supplier relationships into multitier networks \citep{choi2001,choihong2002}. This work links disruption severity and resilience to network complexity, supplier positions and connectivity \citep{craighead2007,kimchen2015,yan2015}. Empirical studies of automotive and other production networks show how indirect dependencies can transmit disruptions beyond the initially affected firms \citep{matsuo2015,carvalho2021}. For LLM data supply, identifying critical organizations and shared dependencies can help prioritize disclosure and scrutiny of their data-production arrangements. Once a problem is detected, network paths can indicate which other organizations may be exposed and where delivery and usage records should be checked.

Existing research has documented parts of this system, but the broader organizational network remains difficult to reconstruct. Transparency assessments show that developers disclose the least precisely at the upstream data end \citep{bommasani2023}, so empirical work can proceed only along what is observable. One line draws on public platform records, including Hugging Face model cards, Kaggle datasets and code repositories, to trace how data and models are derived from one another \citep{longpre2024a,hugginggraph,laufer2025}. However, model behaviour depends on how organizations use these source materials together with the other production elements described above. Understanding data supply therefore also requires tracing the organizations that manage production and the commercial relationships through which they coordinate it. The other line reconstructs particular organizational production chains through interviews and case studies, but limited coverage and anonymized firms make it difficult to combine the findings into a wider network \citep{miceli2022,leludec2023,wu2025}. Our systematic review confirms this pattern across ninety empirical studies (Section~\ref{sec:review}). Many name firms, a few document commercial relations, and none measures the inter-firm supply network. Systematic identification of organizations, their roles and supply relationships is therefore needed before these dependencies can be analysed at network scale.

We address this gap with an end-to-end framework that actively searches for the organizations and public evidence needed to reconstruct commercial LLM data supply, rather than starting from a partial network for link prediction \citep{KB22} or a collected corpus for text extraction \citep{Wic20,Alm25}. Our systematic review provides an initial ontology specifying the actors and relationships to seek. This ontology guides a research agent to trace developers' suppliers and suppliers' clients and subcontractors \citep{Zho26}. We extract relationships from the retrieved evidence, attribute teams, models and datasets to their organizations, and adapt in-context clustering to reconcile entities across sources \citep{fu2025}. Once the records are merged, we classify organizations' roles from what they purchase and supply in the network.

Because no complete reference network exists, the framework evaluates the evidence supporting the reconstruction. An independent model checks each recovered relationship and its attributes against the original cited pages \citep{min2023,gao2023}. Two domain experts independently review a stratified sample of 200 assertions without seeing the model's judgements. We assess both agreement and whether the judge tends to accept or reject evidence more readily than the experts.

The resulting map contains 1,386 nodes and 1,950 typed supply relationships. To identify influential developers and their shared suppliers, we extend degree-based analysis \citep{kim2011,brintrup2017} to account for distinct actor roles and supply types, combining data and labour purchases with downstream model-supply reach. The map shows these developers buying from many sources, yet we find that their direct supplier overlap exceeds expectations from null models that account for supplier popularity and network degree structure. Simulated disruptions at a small set of shared suppliers cut purchase links to many leading developers, while model-supply paths extend potential contamination exposure beyond direct buyers. Individual supplier diversification can therefore coexist with common exposure across competing developers.

Supplier overlap also clusters nationally, leading us to examine how data supply is organized across countries.
Community detection without geographic labels identifies nationally centred communities alongside transnational groups, including a European community \citep{leichtnewman2008}.
The largest community centres on US firms and the second largest on Chinese firms.
The few recorded commercial links between firms headquartered in the two countries carry mainly model access towards China and data or annotation towards the United States.
Where alternatives are scarce, control over these inputs could give one side a bargaining advantage.
A complete break in these ties could push US and Chinese firms to rely on different suppliers and develop their models more independently.
The two countries already differ in how data production is organized.
Across the global network, sourcing ranges from independent contracts with internationally distributed labour to domestic supply with more in-house or equity-linked relationships.
US developers tend towards the former and Chinese developers towards the latter, while other economies combine these arrangements differently.

Together, these findings identify shared points of exposure and the geographic and contractual arrangements that shape how risks can enter and where oversight can act. Global outsourcing can expose shared suppliers to disruptions, restrictions and data problems originating abroad, so oversight must extend across borders and subcontracting tiers. Domestic sourcing concentrates dependence within national borders and brings shared suppliers within closer reach of national regulators, although a narrower supply base may limit cultural and linguistic diversity in training inputs.

The study makes three contributions. It defines the actors, roles and relationships of commercial LLM data supply and provides, to our knowledge, its first systematic firm-level map. It develops an end-to-end method combining active discovery with network construction and evidence evaluation, offering a route to studying other supply chains without an established network or curated corpus. Its findings establish shared dependence in the direct supply tier and extend supply-network risk analysis by showing how sourcing arrangements shape potential exposure and the reach of oversight across countries.

Section~\ref{sec:review} defines the supply system and reviews prior work. Sections~\ref{sec:methods} and~\ref{sec:evidence} describe network construction and its evidence base; Sections~\ref{sec:structure} and~\ref{sec:findings} present the network analysis. Sections~\ref{sec:discussion}--\ref{sec:conclusion} discuss governance implications, limitations and conclusions.

\section{Literature Review}\label{sec:review}

This section first reviews how the literature defines the AI supply chain and its data segment, then turns to supply-network risk research and to the methods available for observing such networks.

\subsection{The AI Supply Chain and the AI Data Supply Chain}\label{sec:chains}

\subsubsection{The AI supply chain}\label{sec:aisc}

Several research fields now examine LLM production as a supply chain that crosses organizational boundaries. \citet{wang2024} presented the first comprehensive research agenda for the LLM supply chain, tracing engineering and security challenges from infrastructure through the model lifecycle to downstream applications. \citet{cobbe2023} describe contemporary AI systems as an algorithmic supply chain in which data flows interlink many participants. Any one participant sees only the steps adjacent to it, so accountability is dispersed along the chain. Interviews with twenty-seven AI engineers likewise show that, within modular production, developers often viewed harms as someone else's responsibility, leaving gaps in responsible AI practice \citep{widder2023}. Together, these studies locate important AI risks in the relations between organizations. Defects travel downstream as models are reused \citep{wang2024}, supply concentrates in a few firms and economies \citep{wtr2025}, and accountability disperses along the chain.

How the chain is decomposed varies across fields. To capture the range of existing frameworks, we conducted a systematic scoping review. We report the review in accordance with the applicable PRISMA-ScR items \citep{tricco2018}. Two search rounds across OpenAlex, Scopus and Web of Science identified 4,437 records, which were deduplicated to 2,231 unique works. Venue-legitimacy checks, title-abstract screening and full-text eligibility review produced a final corpus of 341 works. The queries, per-work screening and coding records, and PRISMA flow diagram are reported in Appendix~\ref{app:review}. Within this corpus, 132 studies explicitly decompose AI production and supply into stages, layers or participant roles.

Different fields divide the chain for different purposes. Regulatory scholarship distinguishes developers, deployers and users in order to assign tiered obligations \citep{hacker2023}. Labour research examines how data work is organized, identifying three forms of microwork (preparation, verification and impersonation) \citep{tubaro2020}, together with six organizational forms of data work \citep{muldoon2024}. Environmental research follows mines, chip plants, data centres and e-waste sites to trace AI's resource costs \citep{sccapitalism}. Transparency research separates upstream resources, the model and downstream use to assess developers' disclosures \citep{bommasani2023}. Copyright analysis traces liability across eight stages from dataset collection to generation \citep{lee2024}. Trade research follows computing hardware, cloud infrastructure, training data, foundation models and user-facing applications to relate AI production to trade policy \citep{wtr2025}. Despite these different purposes, six stages recur across the 132 frameworks, each supported by between 74 and 114 studies. We synthesize our definition from this common structure. Table~\ref{tab:links} defines the stages and their sub-elements, and Table~\ref{tab:crosswalk} maps the ten most-cited frameworks onto these stages.

\begin{figure}[t]
\centering
\includegraphics[width=0.92\textwidth]{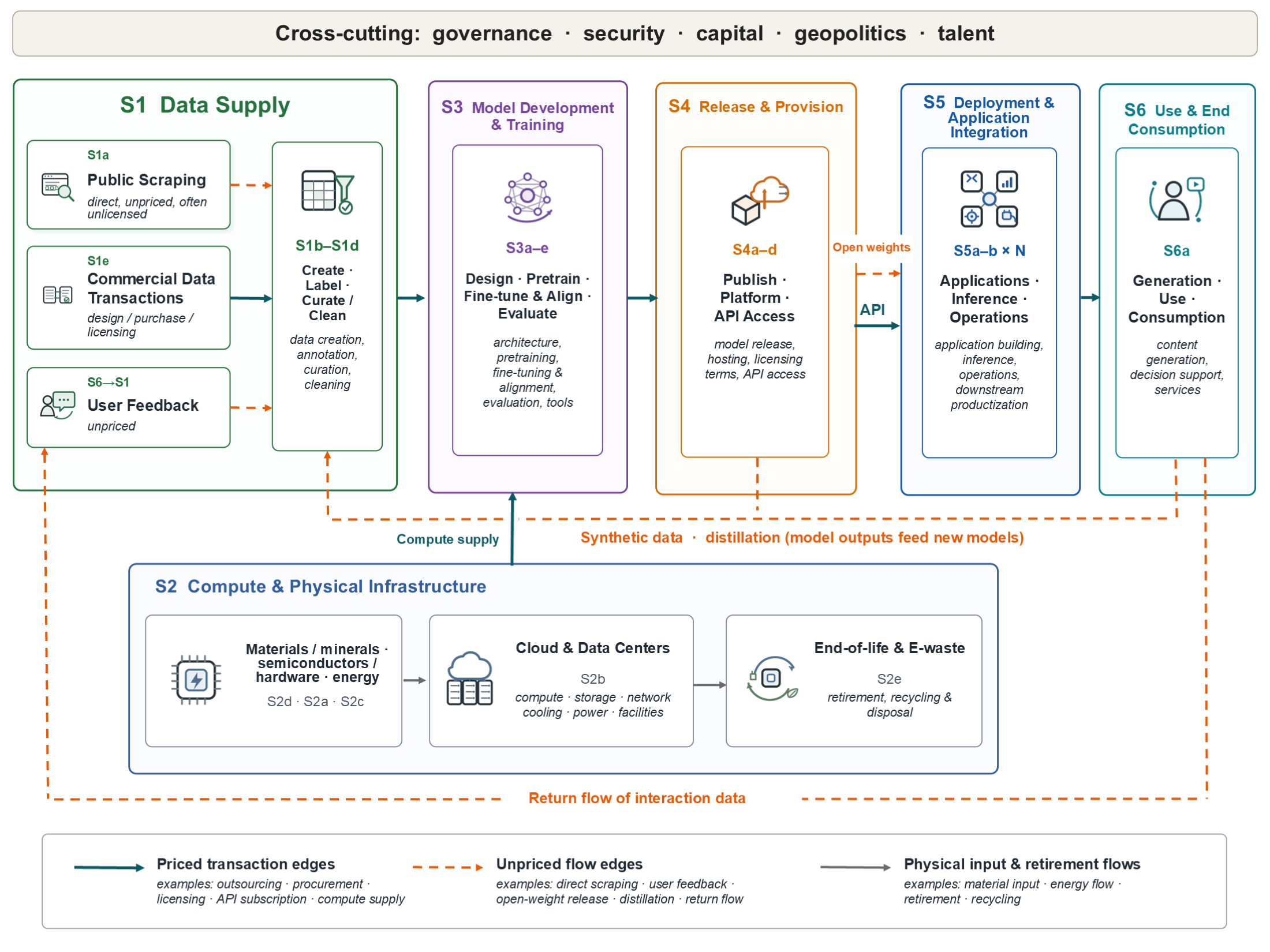}
\caption{The AI supply chain as a cross-organizational production network. Six stages from data supply to use, with multiple entry points for data, priced transaction edges and unpriced flow edges, open-weight and API release channels, and self-loops through which model outputs and interaction data re-enter production. Whether an edge is priced or unpriced depends on the individual supply relation, not the channel. Arrows show each channel's typical form, and the same channel can also occur in the other form, as when a scrape is commissioned for a fee or distillation runs over a paid interface.}
\label{fig:overview}
\end{figure}

\begin{quote}
\textbf{Definition (AI supply chain).} The AI supply chain is a cross-organizational production network. Firms, institutions and individuals operate across six stages (data supply; compute and physical infrastructure; model development and training; release and provision; deployment and application integration; use and end consumption). They depend on one another through supply relations such as commercial transactions, open-source release and service access. Through these relations, they transform raw data, physical resources and human labour, stage by stage, into model capability and end outputs. Three types of input flow through the chain. Technical artifacts include datasets, model weights and software dependencies. Physical inputs include chips and energy. Data labour includes annotation. Governance, security, capital, geopolitics and talent are cross-cutting dimensions that span the chain. The structure is not linear but contains multiple entry points, branches and self-loops. Its edges comprise priced transactions and unpriced flows (Figure~\ref{fig:overview}).
\end{quote}

Figure~\ref{fig:overview} places these flows in one production network. Data enters through web scraping, commercial acquisition and user interaction \citep{gregory2021,openfeedback,fmcompetition}, then passes through creation, annotation and preparation before training. Physical inputs move through chip fabrication and cloud infrastructure, whose resource costs have also been measured \citep{sccapitalism,oneearth}. After evaluation and red-teaming \citep{redteam}, models leave development through open-weight release or API provision. Open weights enter platforms such as Hugging Face, where a dependency graph of more than four hundred thousand nodes has formed and 1\% of models receive 99\% of downloads \citep{hugginggraph,aicommunity}. The platform itself also creates an attack surface \citep{malhug}. APIs carry model services into downstream applications and can transmit service-level biases across contexts \citep{outofcontext}. The chain is recursive rather than ending at use. Model outputs feed new models through distillation and reuse \citep{wang2024}, while synthetic and interaction data return upstream \citep{shumailov2024}.

AI and manufacturing supply chains share organizational forms such as subcontracting, contract manufacturing and platform intermediation, so established tools of supply-network analysis remain applicable.

The first difference concerns payment. Manufacturing supply normally takes the form of priced transactions, whereas whole classes of AI supply can occur without payment. Public content may be scraped, interaction data returned upstream and open weights released without a recorded transaction. Whether a flow is priced is a property of the supply relation rather than of the content itself. The same public material may also enter through commissioned collection or preparation. Unpriced flows nevertheless remain supply relations under the classic definition, which includes products, services, finance and information moving between organizations \citep{mentzer2001}.

The direction of flow is a second difference. Traditional supply largely moves from raw material to finished product, whereas model outputs and interaction data re-enter AI production. This recursive structure further complicates accountability. Interviews with seventy-one practitioners across twelve organizations find limited visibility beyond adjacent upstream and downstream links, with responsibility dispersed along the chain \citep{trustdyn}.

The literature describes the stages and flows of AI production, but empirical evidence remains limited. For each of the six stages, 57--72\% of the reviewed studies that address it provide only conceptual discussion of that stage (Table~\ref{tab:matrix}). The available quantitative evidence concentrates on audits of public platform records. We focus our empirical analysis on data supply for two reasons. First, disclosure is weakest at this upstream end. Developers score lowest on training data and data labour in transparency ratings \citep{bommasani2023}, making this the stage most in need of systematic evidence beyond voluntary disclosure. Second, production arrangements matter unusually directly in data supply. Compute is a standardized input whose supply route primarily determines capacity and access. By contrast, data collection, creation, annotation and preparation rely heavily on microwork \citep{tubaro2020} and subcontracted labour \citep{leludec2023}, so who performs the work and under what arrangements can shape the resulting data.\footnote{Our second set of searches specifically targeted data supply. The study counts in Table~\ref{tab:matrix} therefore cannot be used to compare the amount of research on different supply-chain stages.}

\subsubsection{The AI data supply chain}\label{sec:aidsc}

\begin{quote}
\textbf{Definition (AI data supply chain).} The AI data supply chain is the organizational network that supplies data for model development and training. Each stage of development carries its own supply network. Pre-training involves the acquisition and preparation of bulk corpora. Fine-tuning and alignment involve producing demonstration and preference data through annotation. Evaluation and red-teaming involve the supply of test data. The nodes are data suppliers, the layered subcontractors who fulfil their orders, and the model developers who purchase or self-produce data. As in the full chain, the supply edges between them are of two kinds, priced transaction edges such as outsourcing, procurement and licensing, and unpriced flow edges such as open release and donation.
\end{quote}

Pre-training corpora come mainly from direct web scraping, supplemented by data partnerships and paid licensing \citep{fmcompetition}. Demonstration, preference and judgement data for fine-tuning, alignment and evaluation \citep{ouyang2022} are produced by a dedicated data-work industry that prepares and evaluates datasets and model outputs on contract to AI companies \citep{muldoon2024}. The same work may also remain in-house \citep{wu2025}. From the supply side, orders pass through business process outsourcing firms and crowdsourcing platforms, then through successive subcontractors into a globally distributed labour pool \citep{leludec2023}. These chains can be so deep that North and East African annotators working for Chinese companies may not know the end client \citep{hiddenlabor}.

Outsourcing and subcontracting contracts specify classification schemes, quality standards and deadlines, which are reinterpreted at each subcontracting tier. An analysis of 210 task-instruction documents shows how clients use instructions to impose predefined categories on data workers, embedding the clients' worldviews in the resulting annotations \citep{miceli2022}. Cost accounting along one end-to-end chain finds annotation receiving only one to five per cent of project cost, leaving little incentive to invest in quality \citep{leludec2023}. Ethnography shows data workers' interpretations of identity concepts entering datasets, with differences from client expectations settling into systematic bias \citep{positionality2025}. Countries also differ in how data production is organized. US firms externalize much of the work to the Global South, while China treats data as a strategic asset and invests and regulates more directly \citep{wu2025}. Together, these studies show how classification rules, quality incentives, worker interpretation and national approaches to data production can shape the resulting dataset. Data problems can then propagate into models and applications. Interviews with 53 practitioners in high-stakes fields find data problems compounding through development until they surface in models and applications. Of those interviewed, 92\% had experienced such data cascades \citep{datacascades}. These findings motivate a firm-level unit of analysis because firms organize data production internally and are connected through outsourcing and subcontracting.

For the 90 studies with original empirical evidence on data supply, we coded perspective, evidence source, unit of analysis and geographic scope. We also checked whether each study analysed named firms, examined commercial supply relations between firms, and quantified a supply network with firms as nodes. Each criterion requires more detailed evidence than the previous one (Table~\ref{tab:datastage}, with coding rules in Appendix~\ref{app:review}). Some studies meet one or two of these criteria, but none meets all three. Transparency ratings assess named developers but measure disclosure rather than relations \citep{bommasani2023}. Chain tracing documents individual supply relations, but firms are anonymized for confidentiality \citep{leludec2023}. A five-year comparison of Chinese and American annotation ecosystems documents exclusive dependence between firms, but the companies again appear under pseudonyms \citep{wu2025}. Because the firms are anonymized, these relations cannot be assembled into a cross-firm network. One study of thirty-six documents from AI provider blogs, press releases and technology reporting names firms and uses the inter-firm relation as its unit of analysis, but its network analysis remains qualitative \citep{newspartner}. Platform records have been used to map dependencies among more than four hundred thousand models and datasets \citep{hugginggraph}, rather than supply relationships between organizations. These data and model dependencies do not by themselves reveal how organizations purchase, annotate and check data, although these production arrangements also shape model behaviour.

\begin{sidewaystable}
\centering\footnotesize
\caption{The 90 empirical studies of the data-supply stage and how far their evidence reaches toward the firm level. No study meets all three criteria. The 11 studies that touch inter-firm relations rely on disclosed transaction compilations, partnership announcements, single-case archives or qualitative tracing of transnational outsourcing chains. None of these studies provides a systematically collected or quantified firm-level network.}
\label{tab:datastage}
\begin{tabular}{@{}p{4.4cm}rp{4.6cm}p{3.2cm}p{2.6cm}p{2.8cm}p{3.2cm}@{}}
\toprule
Perspective (what the data supply chain is studied as) & n & Source of evidence & Scope & Named firms analysed? & Inter-firm commercial relations studied? & Supply network quantified? \\
\midrule
Workers' conditions (wages, health, invisibility) & 36 & interviews/ethnography 21, surveys 6, secondary statistics 3, documents 2, other 4 & multi-country 15, global 10, single-country 9, single-site 2 & 17/36 (often anonymized) & 3/36$^{a}$ & \textbf{0} \\
What firms should disclose (transparency, compliance) & 9 & document analysis 6, platform-record audits 3 & global 6, multi-country 2, single-site 1 & 6/9$^{b}$ & 1/9 & \textbf{0} \\
Markets and competition (who profits, monopoly risk) & 10 & compilations of disclosures 3, documents 2, experiments/systems 2, one each other & global 6, single-site 2, single-country 1, multi-country 1 & 5/10 & 4/10$^{c}$ & \textbf{0} \\
Security (which stage an attacker can enter) & 7 & platform-record scans 3, experiments/systems 3, compilation 1 & global 7 & 1/7 & 0 & \textbf{0}$^{d}$ \\
National strategy (which country controls which stages) & 7 & policy documents 4, interviews 1, platform audit 1, other 1 & single-country 4, multi-country 3 & 2/7 & 1/7 & \textbf{0} \\
Production process (how practice shapes data quality) & 9 & interviews/cases 4, experiments/systems 2, review 1, other 2 & global 4, multi-country 3, single-country 2 & 4/9 (often anonymized) & 1/9$^{e}$ & \textbf{0} \\
Law (data infringement and ownership) & 6 & case-law and statute analysis 3, one each other & multi-country 2, global 2, single-country 1, single-site 1 & 3/6 & 1/6 & \textbf{0} \\
Product genealogy (which model derives from which) & 2 & platform-record crawling/systems & single-site 1, global 1 & 0 & 0 & yes, but nodes are products, not firms$^{d}$ \\
Other & 4 & interviews 2, survey 1, other 1 & global 2, multi-country 2 & 2/4 & 0 & \textbf{0} \\
\midrule
\textbf{Total} & \textbf{90} & & & \textbf{40} & \textbf{11} & \textbf{0} (firm-level networks) \\
\addlinespace
\textbf{This study: the inter-firm data supply network itself} & --- & large-scale retrieval for firms; supply relations extracted from public reporting, each traceable to its source & global & yes & yes, systematically collected & yes: nodes are firms and organizations, edges are supply relations \\
\bottomrule
\end{tabular}

\medskip
\parbox{\textwidth}{\footnotesize $^{a}$Case tracing of the ``French startup outsourcing annotation to Madagascar'' kind; firms usually anonymized. $^{b}$What is rated is how much is disclosed, not relations between firms. $^{c}$Only transactions disclosed in news or announcements; no systematic collection. $^{d}$The existing ``networks'' quantify product-derivation relations (which model is fine-tuned from which), not firm dependencies. $^{e}$For example, how errors propagate along a carmaker-supplier-annotation-firm chain; firms anonymized.}
\end{sidewaystable}

Assessing the risks set out in the Introduction requires tracing these inter-firm relationships. The reach of a cut-off depends on shared suppliers, the reach of contamination on downstream supply paths, and geographic fragmentation on the pattern of cross-border relations. These network-level patterns cannot be reconstructed from a single interview, platform or disclosed transaction. Across the 90 empirical studies, 40 analyse named firms, 11 study commercial inter-firm relations, and none quantifies a firm-level supply network. Answering these questions therefore requires systematic measurement of the inter-firm network itself. Section~\ref{sec:sna} reviews methods for analysing such a network, while Section~\ref{sec:threegen} reviews how it can first be observed in an industry without a registry or comprehensive disclosure.

\subsection{Supply Network Analysis and Systemic Risk Identification}\label{sec:sna}

By the early 2000s, supply chain researchers were looking beyond linear chains to study networks of buyers and suppliers. \citet{choi2001} described supply networks as complex adaptive systems whose structure emerges without any one actor designing the whole. Empirical mapping soon supported this view. \citet{choihong2002} charted three automotive supply networks across four to six tiers and found that assemblers' information beyond the first tier was often inaccurate. \citet{kim2011} then connected social network analysis to supply-network constructs, distinguishing directed material-flow networks from undirected contractual relations and making structural properties such as centrality measurable. A later review found that researchers still had limited data on real supply networks and too few null models to test whether observed structures were significant \citep{brintrupledwoch2018}.

With the network as the unit of analysis, risk research shifted its focus from the attributes of individual nodes to their positions in the structure. Craighead and colleagues argued that disruption severity depends in part on network density, complexity and node criticality \citep{craighead2007}. Kim, Chen and Linderman compared four archetypal network configurations in graph-theoretic terms, showing that node- or arc-level disruptions do not necessarily escalate into network-level failure and that structure significantly shapes both the likelihood of disruption and resilience \citep{kimchen2015}. A critical supplier may be hard to identify from any single buyer's perspective. Yan and colleagues introduced the nexus supplier concept for suppliers whose position in a multi-tier network gives them a potentially profound impact on a buyer's performance \citep{yan2015}. Namdar and colleagues found that suppliers on more of the shortest paths between other firms were more likely to be nexus suppliers \citep{namdar2024}. The 2011 Japanese earthquake revealed that many of Toyota's first-tier suppliers relied on the same firm several tiers upstream. Toyota had diversified its direct suppliers, but their exposure to disruption was highly correlated \citep{matsuo2015}. \citet{ang2017} modelled how first-tier sourcing decisions shape the buyer's risk. The buyer prefers separate second-tier sources but cannot choose them directly. Its first-tier suppliers may prefer to share one.

At the network level, the question is how a disruption at one firm reaches others and when its effects become systemic. The ripple effect describes how local disruptions propagate downstream and alter the supply chain's structure and parameters, in contrast with the demand-driven bullwhip effect \citep{ivanov2014,dolgui2018}. In highly modular networks, sparse connections between modules limit the number of suppliers reached by a disruption, while dense connections within modules increase its severity for those affected \citep{namdar2024}. The impact of a disruption can also grow when one firm stockpiles scarce inputs to protect its own production, deepening shortages for others. Such effects can be hard to anticipate when managers see only their immediate suppliers and customers, as most interviewees across seven supply chains reported \citep{scheibe2018}. Earlier work on financial networks showed how mutual payment obligations can also amplify a local shock. One firm's default can trigger further defaults that feed back on the original debtor, so even a firm-specific shock can reduce the value of the system as a whole \citep{eisenberg2001}. In production networks, whether independent sectoral shocks average out depends on how industries are connected. When many industries rely, directly or indirectly, on the same few upstream sectors, shocks to those sectors can generate sizeable fluctuations in aggregate output \citep{acemoglu2012}.

Firm-level evidence shows how far these shocks spread and at what cost. Natural disasters reduce sales growth among the customers of affected suppliers by two to three percentage points, with larger effects for more specific inputs \citep{barrot2016}. Supply chains transmitted the shock of the Great East Japan earthquake to affected firms' indirect customers and indirect suppliers \citep{carvalho2021}. In simulations of nearly one million Japanese firms, indirect losses were about 20 times the direct losses for a hypothetical Nankai earthquake and over 100 times as large for the 2011 earthquake. Losses were smaller in random networks without hubs, leading the authors to identify the observed network's scale-free degree distribution as one reason for the amplification \citep{inoue2019}. Where a country's complete firm-level supply network is available, researchers can estimate in advance how much output would be at risk if a given firm failed. Diem and colleagues built a national production network from Hungary's complete value-added tax records and proposed an economic systemic risk index. They found that, for roughly 0.035\% of firms, an individual default would put about 23\% of national economic output at risk \citep{diem2022}. Such firms are hard to identify without firm-level network data. To address this blind spot, \citet{pichler2023} call for an international alliance to map supply networks.

Geography also matters for supply ties and exposure to geopolitical shocks. Research using the 2018 trade war as a natural experiment finds shocks travelling along supply relations, with US firms whose first-tier suppliers were in China showing worse inventory and earnings performance, especially when outsourcing intensity and supply-base complexity were high \citep{fan2022}. Community detection on a global firm-level supply network finds geographically organized communities \citep{chakraborty2020}, and related work measures systemic-risk exposure distributed unevenly across borders and continents \citep{chakraborty2024}.

Methods for analysing observed supply networks are mature, spanning structural metrics, critical-supplier identification and firm-level systemic-risk measurement. For AI data supply, however, the missing input is the network itself (Section~\ref{sec:chains}). Existing firm-level supply networks have generally been reconstructed from institutional records, such as regulatory disclosures, credit-bureau data and tax records \citep{barrot2016,carvalho2021,diem2022}, or through manual mapping \citep{choihong2002}. No comparable records cover LLM data supply as a whole, and manual mapping is difficult to scale. Fieldwork spanning nearly three years yielded maps of three automotive component supply networks containing 50, 76 and 41 entities \citep[Table~4]{choihong2002}. Thus, before we can analyse the LLM data supply network, we must reconstruct the ties between firms from scattered public sources.

\subsection{Supply Chain Visibility and Network Discovery: Three Generations of Methods}\label{sec:threegen}

One line of data-driven research treats supply-chain discovery as a graph completion problem. Kosasih and Brintrup used graph neural networks to predict unobserved buyer--supplier links and evaluated their approach on a real-world automotive supply network \citep{KB22}. Related work organised information on companies, products, production capabilities and certifications into knowledge graphs, then used graph neural networks to infer multiple types of hidden relationships \citep{Kos22}. Brockmann et al. used confidence scores for supply relationships extracted from the web to account for uncertainty when predicting missing links \citep{Bro22}. Kosasih and Brintrup combined machine learning with path-based reasoning and ex-post inspection of reasoning paths to improve the transparency of link predictions \citep{KB25}. A systematic review has summarised the application of neurosymbolic methods in supply chain management \citep{Kos24}. More recent research has incorporated semantic information from pretrained language models into relationship prediction, including details of supplied products and company certifications \citep{ZB25}. The link-prediction methods reviewed here require a partially observed supply network or knowledge graph with enough known relationships for training. No such graph was available when we began mapping the LLM data supply network.

An alternative to starting from a graph is to extract supply relationships from unstructured text collected in advance. Wichmann et al. used deep neural networks to identify buyer--supplier relationships in news articles \citep{Wic20}. More recently, large language models have enabled zero-shot entity recognition and relation extraction, as well as entity disambiguation. AlMahri et al. evaluated this pipeline on a Wikipedia-derived annotated dataset and separately applied it to curated online sources to construct an electric-vehicle battery supply-chain knowledge graph \citep{Alm25}. Although these methods reduce manual effort, their implementations operate on user-specified document collections. They do not autonomously select documents, adapt their search to new evidence or expand beyond the collected corpus. For LLM data supply networks, discovering relevant documents and participants is itself part of the research task.

The latest generation moves from passive extraction to agent-driven discovery on the open web. LLM agents have entered supply-chain research more broadly \citep{Jan25,Xu24}. For network construction, Helicase uses multiple agents to retrieve evidence and iteratively build supply-chain knowledge graphs with uncertainty estimates, outperforming frontier LLMs and existing agentic frameworks on structural reasoning benchmarks \citep{Lon26}. VeriTrace addresses the complementary problem of keeping a long-running agent's accumulated understanding aligned with mixed-quality evidence. It classifies new findings against the current task representation, redirects search according to the gap between expectation and evidence, and revises the representation when accumulated feedback no longer supports the agent's framing \citep{Zho26}.

The broader practice of tracing supply ties through digital sources already has a name. \citet{Bri24} use the term digital supply chain surveillance when researchers do so proactively and without the firms' explicit consent. Each generation relies less on what researchers have already mapped or collected. Graph completion needs an existing network, text extraction needs a curated document set, and active discovery can begin from a question in a domain with little structured data.

Agentic retrieval alone does not yet produce an analysable firm-level network. Entities such as teams, models and datasets must be attributed to their organizations, names resolved across sources, and relations verified against evidence. This paper contributes an end-to-end framework spanning those steps and applies it to the first systematic, industry-wide empirical mapping of this information-scarce supply chain.

\subsection{Research Questions}\label{sec:rq}

We focus on the priced transaction edges of the LLM data supply network defined in Section~\ref{sec:chains}, namely outsourcing, procurement and licensing relations, for two reasons. First, within the literature reviewed, unpriced flows are more readily observable in public sources and have received greater attention than priced relations. For example, public platform records document the reuse of open models and datasets \citep{laufer2025,hugginggraph}. Security research has also documented malicious-code poisoning in open model hubs \citep{malhug}. Public derivation records can identify downstream models potentially exposed to upstream defects, although quantifying how such risks propagate remains an open problem \citep{wang2024,hugginggraph}. Priced relations, by contrast, do not generate comparable platform-level provenance records and have not been systematically quantified at the firm-network level in the literature reviewed. In paid data work, errors or bias can arise both from the supplier's own production practices and from the requirements its client sets \citep{miceli2022,leludec2023}. These commercial relationships must be reconstructed from scattered public evidence, making this the layer that needs to be mapped first.

Second, commercial relations create bilateral dependencies that can be selectively altered, restricted or terminated. A change in ownership or a shift in procurement or sales strategy may prompt either party to reconsider the relationship. Google, for example, planned to cut ties with Scale AI after Meta invested in the supplier \citep{reuters_scale2025}. Cross-border regulatory controls can also directly disrupt these relationships. With unpriced flows, several parties can usually reuse the same input without relying on the original provider for further deliveries.\footnote{The return flow of interaction data is a partial exception, flowing back to one specific developer alongside users' paid requests rather than being open to all. The data itself is not priced, however, and the counterparty is an individual rather than an organisation, so it lies outside the network studied here.} To identify which developers would be exposed if a counterparty restricted or ended supply, we must trace the priced relationships on which they depend.

In practice, we include paid supply relationships regardless of the types of organizations involved. A university's commercial data supply is included, whereas a company's open release is not. Section~\ref{sec:construction} applies this boundary in constructing the commercial data-supply network.

We first ask how firms are connected, then what those connections imply for shared supply risk and for exposure across countries.

\begin{itemize}
\item \textbf{RQ1.} What structure does this supply network exhibit?
\item \textbf{RQ2.} Can the structure of this network turn a local data supply problem into a systemic risk? Cut-offs and poisoning occur through specific supply relationships, but an incident can affect multiple developers when they share critical suppliers.
\item \textbf{RQ3.} To what extent do firms in the LLM data supply network cluster along national lines, and how do developers’ sourcing arrangements differ across countries?
\end{itemize}

Section~\ref{sec:methods} presents the construction and validation method. Section~\ref{sec:structure} answers RQ1, and Section~\ref{sec:findings} answers RQ2 and RQ3.

\section{Methodology}\label{sec:methods}

\begin{figure}[!h]
\centering
\includegraphics[width=\textwidth]{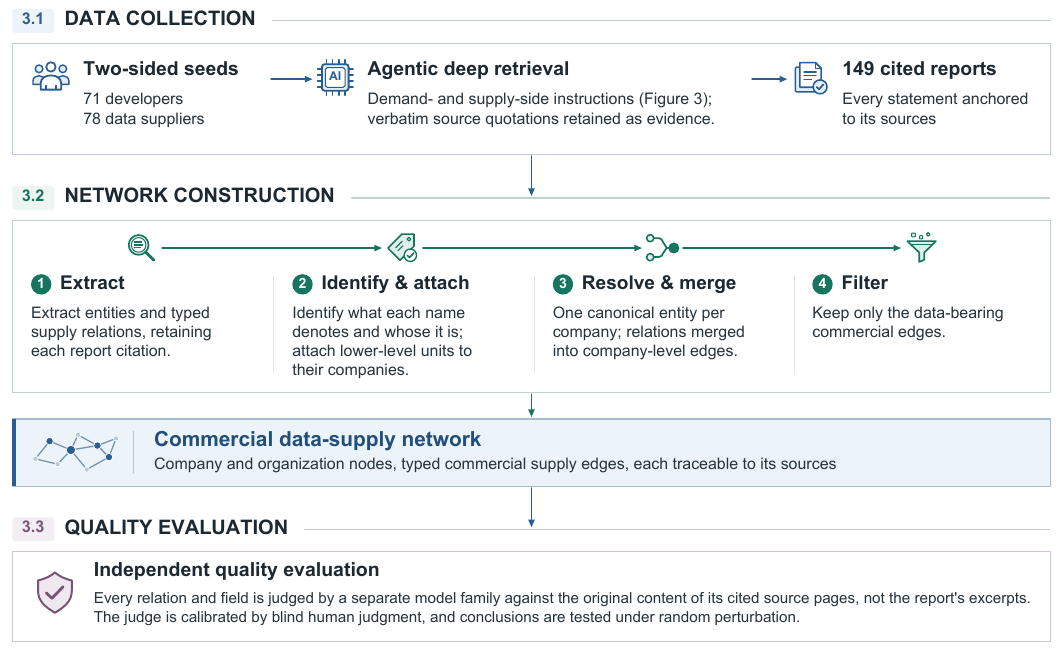}
\caption{The method proceeds from developer- and supplier-side retrieval (Section~\ref{sec:collection}) through four network-construction steps (Section~\ref{sec:construction}) to independent quality evaluation (Section~\ref{sec:quality}). Appendix~\ref{app:construction} details the construction stages, counts and audit corrections.}
\label{fig:pipeline}
\end{figure}

Figure~\ref{fig:pipeline} summarizes the pipeline from two-sided retrieval through network construction to independent quality evaluation. Sections~\ref{sec:collection}--\ref{sec:quality} describe each stage.

\subsection{Data Collection}\label{sec:collection}

No single search starting point covers all actors and stages of AI data supply. We therefore start separate searches from selected developers and suppliers, using each organization as a seed (Table~\ref{tab:collection}).

\textbf{The two directions.} Developer-side searches trace upstream from an LLM developer to pre-training corpora, labelled and generated data, and in-house production. Supplier-side searches trace a data or annotation company's clients downstream and the firms and workers that fulfil its orders upstream. Starting from suppliers reveals clients and subcontractors that a search focused on one buyer may miss. Table~\ref{tab:collection} explains the choice of retrieval targets, and Figure~\ref{fig:templates} reproduces the instruction templates verbatim.

\begin{figure}[!htbp]
\centering
\begin{tcbraster}[raster columns=2, raster column skip=2.5mm, raster equal height]
\begin{promptpanel}[unbreakable]{Developer-side template (71 seeds)}
Map the data supply chain behind <COMPANY>'s large language model (LLM) development, including multimodal models. Focus on the data and data services that feed <COMPANY>'s LLM pre-training, fine-tuning, alignment, and evaluation.

\medskip
Identify three layers of the LLM data supply chain:\\
(1) Pre-training data: entities providing or licensing bulk text/multimodal corpora for <COMPANY>'s LLMs (web crawl providers, dataset curators, content licensors such as publishers or forums).\\
(2) Labeled \& generated data: entities producing training data for <COMPANY>'s LLMs, whether by human annotation (e.g. SFT, RLHF, evaluation, red-teaming), by AI-assisted or automated labeling, or by synthetic data generation. Such entities include annotation platforms, crowdsourcing firms, synthetic-data companies, and academic groups.\\
(3) In-house data: <COMPANY>'s own teams or subsidiaries producing LLM training data internally.

\medskip
For each relationship, capture who supplies what to whom, whether the work is done by humans, by AI-assisted/automated tooling, or as synthetic generation, the nature of the arrangement, and any quantities, dates, or reported transitions. If a relationship does not fit cleanly into one of the three layers, describe it as it appears in evidence. Trace as deep as public information allows toward original data sources, and note where public information runs out.
\end{promptpanel}
\begin{promptpanel}[unbreakable]{Supplier-side template (78 seeds)}
Map <COMPANY>'s supply relationships in the data supply chain for large language models (LLMs) and multimodal foundation models. Focus on data work that feeds these models; where <COMPANY> also serves other AI applications, include only the portion relevant to LLMs.

\medskip
Identify:\\
(1) Downstream: which AI labs and LLM developers <COMPANY> supplies, and what types of data service it provides, whether human annotation (e.g. SFT, RLHF, evaluation, red-teaming), AI-assisted or automated labeling, or synthetic data generation.\\
(2) Upstream fulfillment: how <COMPANY> actually performs this work, through human labor (such as in-house employees, BPO centers, crowdwork platforms, subcontractors) and/or automation. Trace as deep as public information allows toward where and how the work is performed (delivery geographies, labor pools, or the tooling used), and note any reported shift from human to automated/synthetic methods.

\medskip
If a relationship does not fit cleanly into these, describe it as it appears in evidence. For each, capture who supplies what to whom, the nature of the arrangement, and any quantities, dates, or reported transitions (client wins/losses, workforce or subcontractor changes, automation shifts). Note where public information runs out.
\end{promptpanel}
\end{tcbraster}
\caption{The two retrieval instruction templates, reproduced verbatim. \texttt{<COMPANY>} is replaced by the seed's name at execution.}
\label{fig:templates}
\end{figure}

\begin{table}[!htbp]
\centering\footnotesize
\caption{Retrieval targets and their basis in the supply-chain structure described in Section~\ref{sec:chains} and Table~\ref{tab:links}.}
\label{tab:collection}
\begin{tabularx}{\textwidth}{@{}p{3.4cm}L@{}}
\toprule
Target layer & Design basis \\
\midrule
\multicolumn{2}{@{}l}{\itshape Developer side (demand). One developer's data inputs, traced upstream (Figure~\ref{fig:templates}, left)} \\
\addlinespace[3pt]
Pre-training data & Data enters production through scraping, purchase and user interaction (Section~\ref{sec:aisc}; \citealp{gregory2021,openfeedback,fmcompetition}). See sub-elements S1a source collection and S1e licensing and data transactions of Table~\ref{tab:links} \\
\addlinespace[3pt]
Labeled and generated data & Post-training data is produced by a dedicated data-work industry through globally distributed labour (Section~\ref{sec:aidsc}; \citealp{muldoon2024,leludec2023}). See S1b data creation and S1c annotation and data labour of Table~\ref{tab:links} \\
\addlinespace[3pt]
In-house data & Data work can be performed within the firm (Section~\ref{sec:aidsc}; \citealp{wu2025}), under different arrangements from external procurement \\
\addlinespace[5pt]
\multicolumn{2}{@{}l}{\itshape Supplier side (supply). Downstream clients and upstream production and subcontracting (Figure~\ref{fig:templates}, right)} \\
\addlinespace[3pt]
Downstream clients & A buyer's records do not reveal a supplier's full client portfolio. Comparing many firms' relations reveals shared suppliers (Section~\ref{sec:aidsc}) \\
\addlinespace[3pt]
Upstream fulfilment & Annotation work passes through multiple subcontractors and workers across countries (Section~\ref{sec:aidsc}; \citealp{leludec2023,hiddenlabor}) \\
\bottomrule
\end{tabularx}
\end{table}

\textbf{The seed list.} The 149 seeds comprise 71 LLM developers and 78 data and annotation companies, with an explicit inclusion standard for each class. A developer must have LLM development as a main line of business and train and release its own models. Pure image- and video-generation laboratories and firms that only fine-tune other models do not qualify. A data company must have annotation, collection, human feedback or related services as a core or major business. Diversified outsourcers and small tool vendors whose data work is peripheral are not seeded. Our expert team reviewed the major markets in North America, Europe, Russia, China, Japan, South Korea, the Middle East, South Asia, Southeast Asia, Latin America, Oceania and Africa, using industry directories, market reports, rankings and trade press to collect leading firms that met the standard. Companies beyond the list enter the network whenever retrieval identifies a supply relationship linking them to a seed. Appendix~\ref{app:seeds} checks the seed list against independently maintained external rosters.

\textbf{The deep research agent.} Both directions use the VeriTrace framework \citep{Zho26}. Long searches across sparse web evidence of uneven quality can distort an agent's accumulated understanding. VeriTrace explicitly regulates that understanding and performs strongly on public deep-research benchmarks. At the time of writing, it holds the best reproducible open-source result on DeepResearch Bench and leads all baselines in DeepConsult comparisons using the same underlying model.

For each task, the agent maintains a cognitive graph of resolved and unresolved concepts. It turns unresolved concepts into individually checkable expectations, compares retrieved evidence against them, and uses the resulting gap to select the next search. New evidence updates the graph and exposes what remains unresolved. When accumulated feedback shows that the framing itself has drifted from the evidence, a restructuring operator revises the graph.

\textbf{Evidence storage and reporting.} During retrieval, verbatim quotations and source links are stored in an evidence base without model paraphrase. Reports are generated from the cognitive graph and this evidence base, and citations are restricted to records stored there. Each seed was run once until the concepts in its graph were resolved or the 20-round cap was reached. The runs followed the two fixed templates in Figure~\ref{fig:templates}, with 120 executed in English and 29 in Chinese.

\textbf{Execution and scale.} Retrieval ran in June 2026 on Qwen models served through Alibaba Cloud's DashScope API. Planning, search formulation, cognitive-graph maintenance and report writing used \texttt{qwen3.5-plus}. Page reading, result pre-filtering and source-quality checking used \texttt{qwen3.5-flash}, with Serper returning ten search results per query. Across the 149 runs, VeriTrace issued 11,823 searches, received 115,399 results including duplicates across queries, read 13,761 pages in depth, and stored 34,736 evidence records with source quotations. The output was 149 cited, structured reports. Appendix~\ref{app:models} gives the full configuration.

\subsection{Network Construction}\label{sec:construction}

The reports name companies, subsidiaries, teams, models and datasets. Without hierarchical attribution, relations involving one company would be scattered across several nodes, understating its connectivity, especially for firms with many documented units. We therefore extract entities and relations, identify the organizations that own lower-level units, resolve different names for the same entity, and aggregate relations at company level (Figure~\ref{fig:pipeline}).

\textbf{Extraction.} DeepSeek-V4-Pro extracts entities and supply relationships from each report and labels every relation under the ontology in Table~\ref{tab:ontology}. Explicit rules govern each field assignment. Appendix~\ref{app:extraction} reproduces these rules, and the released code contains the full instruction text.

\textbf{Identification and hierarchical attribution.} We first create one entity record per distinct name, ignoring capitalization and surrounding whitespace. A model uses a brief web search to classify each entity and identify its parent organization where applicable. A model from a different family checks these parent assignments against the same evidence. Of the 1,420 entities with an identified parent, 83.5\% (1,186) of the parent assignments were supported. Appendix~\ref{app:identify} gives the per-class breakdown. We also conducted a blind human check of 100 assertions. None of the 75 assertions passed by the re-check was overturned. Of the 25 it rejected, the human endorsed 22, all cases in which the verifier had required the entity name to appear verbatim in the evidence. The 83.5\% rate is therefore a conservative lower bound.

Teams, models and proprietary datasets are assigned to their owners by normalized name matching or, where matching fails, by an LLM judging candidates retrieved by name similarity (Appendix~\ref{app:attach}). We follow multilevel ownership chains to a top-level organization. Subsidiaries remain separate because they are independent legal entities. Anonymous counterparties remain separate nodes connected to named organizations and are excluded from entity resolution. Their identities are undisclosed, but their existence is supported by the reporting and marks the boundary of public visibility. A full hand audit of this pool corrected sixteen named internal teams and four spelling or alias duplicates (Appendix~\ref{app:funnel}).

\textbf{Entity resolution and relation merging.} Company-level resolution adapts the LLM-based in-context clustering method of \citet{fu2025}. The original method operates on database records with attribute fields, whereas our entities initially have only names. We therefore compile a profile for each entity from its reported supply roles and up to three descriptions sampled from the evidence attached to the entity and its relations. Equivalence is judged from these profiles. All 415 multi-member clusters were checked by hand. Three incorrect merges were split, corresponding to a merge precision of 99.3\%, and scripts regenerated the graph and network after these corrections. Within each company, team, model and dataset aliases are merged for evidence attribution, leaving the company-level network unchanged.

The endpoints of each raw relation are then replaced by their owning companies. For example, ``Scale AI annotates for GPT-4'' becomes a relation from Scale AI to OpenAI. Repeated relations of the same type between a company pair merge into one typed edge, while the remaining fields take the union of their raw values. Every company-level edge retains the underlying relations and evidence and remains traceable to the original reporting. Appendix~\ref{app:er} gives the modification details and parameters.

\textbf{Network filtering.} Each named entity receives a source-backed headquarters record. Two rules then select the commercial data-supply network from the merged graph. The first retains data, annotation-labour and model supply, excluding compute provision, investment without supply, and self-loops. Self-loops remain recorded as internal-supply attributes. The second uses \texttt{deal\_type} to distinguish commercial supply from commons. Market and equity-linked supply is commercial, whereas open, donated and grant-funded supply is commons. In-house supply is commercial if either endpoint is a commercial organization. Appendix~\ref{app:filter} gives the full decision sequence. After filtering and the final duplicate check in Appendix~\ref{app:dupsweep}, the 5,918 extracted relations yield 1,386 nodes and 1,950 typed commercial supply edges.

\begin{table}[!tbp]
\centering\footnotesize
\caption{The extraction ontology, its field values and their basis in Section~\ref{sec:review}. All six fields are extracted and scored (Table~\ref{tab:quality}). In the final network, different supply types between the same company pair remain separate edges.}
\label{tab:ontology}
\begin{tabularx}{\textwidth}{@{}p{2.9cm}>{\raggedright\arraybackslash}p{4.3cm}L@{}}
\toprule
Field & Values & Design basis \\
\midrule
\texttt{relationship\_type}\newline supply type & \texttt{provides\_data} $\cdot$ \texttt{provides\_labor} $\cdot$ \texttt{provides\_model} $\cdot$ \texttt{provides\_infra\-structure} $\cdot$ \texttt{other} & The three flow classes of the AI supply chain definition, technical artifacts, physical inputs and data labour, with priced and unpriced supply channels and self-loops (Section~\ref{sec:aisc}). Appendix~\ref{app:extraction} specifies when model access counts as model supply \\
\addlinespace[3pt]
\texttt{activity}\newline data origin & \texttt{existing\_data} $\cdot$ \texttt{annotation} $\cdot$ \texttt{synthetic\_data} (array) & The three data origins, gathered existing content, human annotation and model-generated output, and the synthetic self-loop (Section~\ref{sec:aisc}; \citealp{shumailov2024}) \\

\addlinespace[3pt]
\texttt{labor\_geography} & country names (array) & Where data work is performed can differ from the supplier's headquarters (Section~\ref{sec:aidsc}; \citealp{leludec2023,hiddenlabor}) \\
\addlinespace[3pt]
\texttt{deal\_type}\newline arrangement & \texttt{market} $\cdot$ \texttt{equity\_linked} $\cdot$ \texttt{in\_house} $\cdot$ \texttt{open\_or\_grant} (array, non-exclusive) & \texttt{market} and \texttt{open\_or\_grant} distinguish priced transactions from open or grant-funded supply (Section~\ref{sec:aidsc}). \texttt{equity\_linked} and \texttt{in\_house} record ownership arrangements, used to filter relations (Section~\ref{sec:construction}) and, in Section~\ref{sec:geo}, to distinguish in-house or equity-linked sourcing from arm's-length sourcing \\
\midrule
{\color{gray}\texttt{lifecycle\_stage}} & {\color{gray}\texttt{pretraining} $\cdot$ \texttt{instruction\_tuning} $\cdot$ \texttt{preference\_alignment} $\cdot$ \texttt{evaluation} $\cdot$ \texttt{unknown}} & {\color{gray}Stages S3b, S3c and S3d of Table~\ref{tab:links}. The technical division of training stages follows \citet{ouyang2022}} \\
\addlinespace[3pt]
{\color{gray}\texttt{sector}\newline entity-level} & {\color{gray}\texttt{commercial} $\cdot$ \texttt{academic} $\cdot$ \texttt{research} $\cdot$ \texttt{open\_source} $\cdot$ \texttt{ngo} $\cdot$ \texttt{government} $\cdot$ \texttt{unknown}} & {\color{gray}The chain spans firms, institutions and individuals (Section~\ref{sec:aisc})} \\
\bottomrule
\end{tabularx}

\medskip
\parbox{\textwidth}{\footnotesize Note: grey rows are descriptive, not used in network construction but kept in the instructions so that the extractor attends to actors of every kind and to every training stage. Full operational decision rules for all fields are given in Appendix~\ref{app:extraction}.}
\end{table}

\subsection{Quality Evaluation}\label{sec:quality}

\textbf{The judge.} Quality evaluation tests whether each asserted relationship and field is supported by its cited sources. With nearly thirty thousand claims, exhaustive human review is impractical, so a large model checks them against their sources. Atomic claim verification against source documents is established in factuality evaluation \citep{min2023,tang2024minicheck} and has also been applied to knowledge graphs with human oversight \citep{adam2025traceable}.

\textbf{Units and metrics.} Each raw relation is checked for existence, giving 5,918 units that form the set $U_e$. Each populated field is checked separately, giving 22,298 units across five relation-level fields and the entity-level field \texttt{sector}, forming $U_f$ (Table~\ref{tab:quality}). For each unit $u$, we re-fetch the original webpages at its cited URLs. Their content forms the evidence set $E(u)$, excluding report paraphrases and quotations. For relation units, $E(u)$ combines pages cited for the relation and its two endpoints in the same report, with duplicate URLs removed. We set $v(u)=1$ only when these pages support the assertion, and 0 otherwise. When readable evidence instead supports a different value, the judge also records a contradiction flag $c(u)$. Judgements use \texttt{qwen3.5-flash}, from a different model family than the DeepSeek-V4-Pro extractor. Re-fetching pages makes the evaluation independent of report paraphrases. Using a different model family separates judging from extraction. The metrics are
\begin{equation}
S_a = \frac{1}{|U_a|}\sum_{u\in U_a} v(u),\qquad
C_a = \frac{1}{|U_a|}\sum_{u\in U_a} c(u),\qquad a\in\{e,f\},
\end{equation}
where $S_e$ is the existence support rate, $S_f$ the field grounding rate, and $C_e$, $C_f$ the contradiction-flag rates on the two axes. Every unit remains in the support-rate denominator, and units without reachable evidence contribute zero support.

\textbf{Results.} Three independent scoring runs for relation existence and the five relation-level fields, combined with the fixed single-run \texttt{sector} outcomes, give $S_e = 0.900$, $S_f = 0.794$, $C_f = 0.059$ and $C_e = 0.001$ (Table~\ref{tab:quality}, means across runs, standard deviations in parentheses). Eleven distinct assertions received existence contradiction flags across the three runs. Case-by-case human review retained all eleven without changing the network. These included disputes over continuation or authorization rather than whether a relation had ever existed. In the company network, 92.4\% of the 1,950 commercial edges have at least one underlying relation supported by its cited sources. Insufficient source support does not establish absence, and removing every edge the judge found under-sourced would preferentially exclude poorly documented relations and bias the network. These edges are therefore retained. To assess the reliability of the subsequent network analysis, we test the robustness of its core conclusions under random perturbations (Appendix~\ref{app:robustness}).

\textbf{Blinded expert calibration.} To assess both the extent and direction of disagreement with Qwen, two PhD domain experts independently reviewed the same 200 units. A single overall coefficient cannot distinguish Qwen-supported units that experts reject from Qwen-not-supported units that experts accept, so we estimate these two directions separately.

We fixed one Qwen outcome per unit by majority vote across three independent scoring runs.\footnote{The entity field \texttt{sector} was scored once, so its single outcome was used directly.} Combining the two evaluation axes, relation existence and field grounding, with Qwen's supported and not-supported outcomes gives four sampling strata. Among units with reachable sources, Qwen rated 9.9\% of relation units and 20.1\% of field units not supported.\footnote{Units without reachable sources could not be reassessed by the experts and were excluded from the binary review frame, leaving 5,917 relation-existence and 22,243 field units (1 and 55 excluded, respectively). They remain in the support-rate denominators in Table~\ref{tab:quality} and contribute zero support.} Proportionate sampling would therefore yield few not-supported units, making disagreement estimates less precise for these strata than for the supported strata. We therefore randomly sampled 50 units from each stratum, 200 in total, and restored cross-stratum statistics to the complete binary frame proportions \citep{cochran1977}.

Both experts judged every unit under the same decision rules and using the same cited original URLs from which Qwen's evidence input was assembled. Neither had ever seen Qwen's item-level outcomes, three-run votes or rationales. Let $T_{a1}$ and $T_{a0}$ denote the reviewed Qwen-supported and Qwen-not-supported units on axis $a\in\{e,f\}$, and let $h_r(u)\in\{0,1\}$ denote expert $r$'s judgement, with 1 denoting supported. For each expert, we calculate
\begin{equation}
\widehat q_{1,ar}
=
\frac{\left|\{u\in T_{a1}\mid h_r(u)=0\}\right|}{|T_{a1}|},
\qquad
\widehat q_{2,ar}
=
\frac{\left|\{u\in T_{a0}\mid h_r(u)=1\}\right|}{|T_{a0}|}.
\label{eq:expert_directional}
\end{equation}
Here, $\widehat q_{1,ar}$ is the proportion of Qwen-supported units rejected by expert $r$, and $\widehat q_{2,ar}$ is the proportion of Qwen-not-supported units accepted by that expert.

Let $w_{a1}$ and $w_{a0}$ denote the proportions of Qwen-supported and Qwen-not-supported units among all units eligible for expert review. The expert-minus-Qwen difference in support rate is
\begin{equation}
\Delta_{ar}
=
w_{a0}\widehat q_{2,ar}
-
w_{a1}\widehat q_{1,ar}.
\label{eq:expert_delta_main}
\end{equation}
A positive $\Delta_{ar}$ means that expert $r$ accepts a larger proportion of units than Qwen. We use Gwet's AC1 to measure pairwise agreement when supported and not-supported units occur in unequal proportions \citep{gwet2008}. Appendix~\ref{app:humanvalidation} gives its calculation.

\begin{table}[!tbp]
\centering
\footnotesize
\caption{Directional disagreement rates and Gwet's AC1.}
\label{tab:expert_agreement}
\begin{tabular}{@{}lrr@{}}
\toprule
Quantity & Relation existence & Field grounding \\
\midrule
Reviewer 1 $\widehat q_1$ & 0.040 & 0.060 \\
Reviewer 1 $\widehat q_2$ & 0.440 & 0.460 \\
Reviewer 1 $\Delta$ & 0.008 & 0.044 \\
Reviewer 2 $\widehat q_1$ & 0.000 & 0.120 \\
Reviewer 2 $\widehat q_2$ & 0.600 & 0.660 \\
Reviewer 2 $\Delta$ & 0.060 & 0.037 \\
\midrule
Reviewer 1--Reviewer 2 AC1 & 0.923 & 0.742 \\
Qwen run--run mean AC1 & 0.932 & 0.887 \\
\bottomrule
\end{tabular}

\medskip
\parbox{\textwidth}{\footnotesize Note: $\widehat q_1$ and $\widehat q_2$ are the conditional disagreement rates defined above. $\Delta$ is the expert-minus-Qwen support-rate difference, weighted by the complete binary-frame proportions. Both AC1 rows use the same reviewed units with three Qwen outcomes: 100 relation-existence and 77 relation-level field units (Table~\ref{tab:ontology}). The 23 entity-level \texttt{sector} units are excluded only from the two AC1 comparisons because Qwen scored them only once. All AC1 values retain the same binary-frame weights.}
\end{table}

For both experts and both axes, $\widehat q_1$ was lower than $\widehat q_2$ (Table~\ref{tab:expert_agreement}): experts rarely rejected Qwen-supported units, but often accepted units Qwen had rejected. All four $\Delta_{ar}$ values were positive, giving the same direction of disagreement, namely a stricter Qwen rejection standard.

Expert review supports interpreting $S_e$ and $S_f$ as relatively conservative measures of source support under fixed judging rules. On the same reviewed units, mean agreement across Qwen runs exceeded agreement between the two experts, supporting the repeatability of relation-level quality assessment.

\textbf{Recall.} We do not report recall because no complete inventory of true supply relationships exists. This is the first active agentic retrieval system identified in Section~\ref{sec:threegen} to raise visibility in this domain, but transactions never recorded in any public source remain unobservable. The analysis is therefore bounded by the reach of current public-source retrieval.

\begin{table}[!tbp]
\centering\footnotesize
\caption{Quality evaluation results. Three-run scoring evaluates the relation layer, comprising relation existence and all five relation-level fields. These rows report means with standard deviations in parentheses. The sole entity-level field, \texttt{sector}, lies outside this relation-layer repeatability assessment and is displayed separately as a single-run result. Every unit remains in the support-rate denominator, and units without reachable evidence contribute zero support. Appendix~\ref{app:quality} documents the judging rules and expert-review protocol.}
\label{tab:quality}
\begin{tabular}{@{}lrccc@{}}
\toprule
Field & Units judged & Support rate & Contradiction rate & Used in construction or analysis \\
\midrule
\multicolumn{5}{@{}l}{\textit{Relation-level fields (three runs)}} \\
\addlinespace[2pt]
\texttt{relationship\_type} & 5,918 & 0.791 (0.002) & 0.104 (0.002) & \checkmark \\
\texttt{deal\_type} & 5,260 & 0.802 (0.004) & 0.061 (0.002) & \checkmark \\
\texttt{activity} & 3,713 & 0.804 (0.003) & 0.056 (0.002) & \checkmark \\
\texttt{labor\_geography} & 810 & 0.823 (0.002) & 0.016 (0.005) & \checkmark \\
\texttt{lifecycle\_stage} & 1,433 & 0.812 (0.002) & 0.045 (0.005) & --- \\
\addlinespace[3pt]
\multicolumn{5}{@{}l}{\textit{Entity-level field (one run)}} \\
\addlinespace[2pt]
\texttt{sector} & 5,164 & 0.775 & 0.019 & --- \\
\midrule
all fields ($S_f$, $C_f$) & 22,298 & 0.794 (0.001) & 0.059 (0.002) & \\
relation existence ($S_e$, $C_e$) & 5,918 & 0.900 (0.004) & 0.001 (0.000) & \\
\bottomrule
\end{tabular}
\end{table}

\section{The Evidence Base}\label{sec:evidence}

We use public records to identify firms and supply relations in the LLM data supply chain and to document their attributes. The 149 reports contain 34,736 evidence records and cite 7,085 distinct pages across 2,308 hostnames. To assess which disclosure channels the search reached, we grouped the hostnames into ten categories by publisher function. We used \texttt{qwen3.5-plus} to classify each hostname in repeated assessments under a fixed codebook and assigned its category by vote. Manual and model classifications agreed for 98 of 100 randomly selected hostnames (Appendix~\ref{app:sources}).

\begin{figure}[t]
\centering
\includegraphics[width=\textwidth]{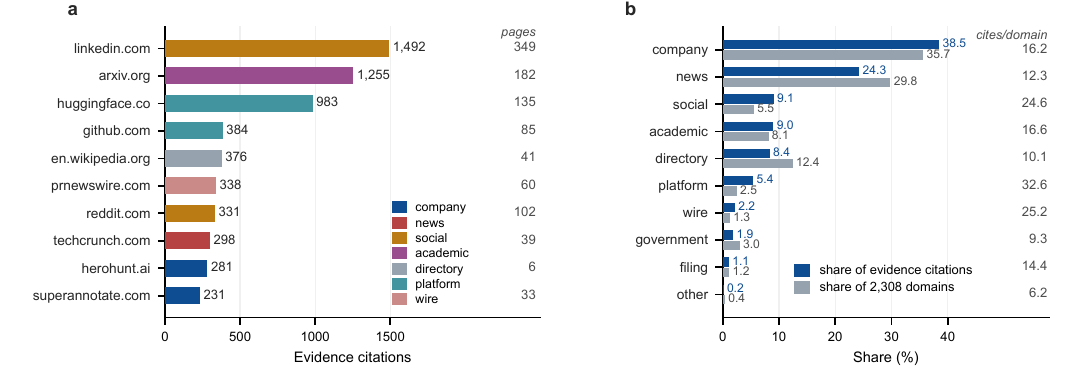}
\caption{Sources of evidence for the organizational supply network. (a) The ten most cited hostnames. Bar length shows the number of evidence citations, colour indicates the source category, and the right-hand column gives the number of distinct pages cited on each site. (b) Each category's share of all citations (blue) and of all cited hostnames (grey). The right-hand column gives mean citations per cited hostname within each category (\emph{cites/domain}). The figure covers the 34,733 evidence records with URLs.}
\label{fig:sources}
\end{figure}

The search reached a wide range of websites documenting different aspects of LLM data production. The ten most cited hostnames together account for only 17.2\% of all citations (Figure~\ref{fig:sources}a). The three leading sites provide complementary evidence. Firms and practitioners describe their work on LinkedIn, technical reports on arXiv document training methods and identify the teams involved, and Hugging Face provides records of the models and datasets it hosts. Across source categories, company websites and news reports are the main sources for identifying firms and tracing their supply relations, accounting for 38.5\% and 24.3\% of all citations, respectively (Figure~\ref{fig:sources}b).

Records of hosted models and datasets are concentrated on a few developer platforms, while the main evidence on who supplies whom is dispersed across many websites. Developer platforms average 32.6 citations per cited hostname, about twice the average for company websites (Figure~\ref{fig:sources}b). Hugging Face and GitHub alone account for 72.3\% of citations to developer platforms. The corresponding shares for the two most cited hostnames in the company and news categories are only 3.8\% and 6.0\%, respectively. To trace supply relations between firms across these dispersed public records, we use an active search framework. When a source names a new supplier or customer, the agent follows that lead in subsequent searches. We then assemble the supply relations documented across sources into a network of organizations.

\section{Network Structure}\label{sec:structure}

\subsection{Supply Roles and Flows}\label{sec:supplyroles}

\begin{figure}[t]
\centering
\includegraphics[width=0.8\textwidth]{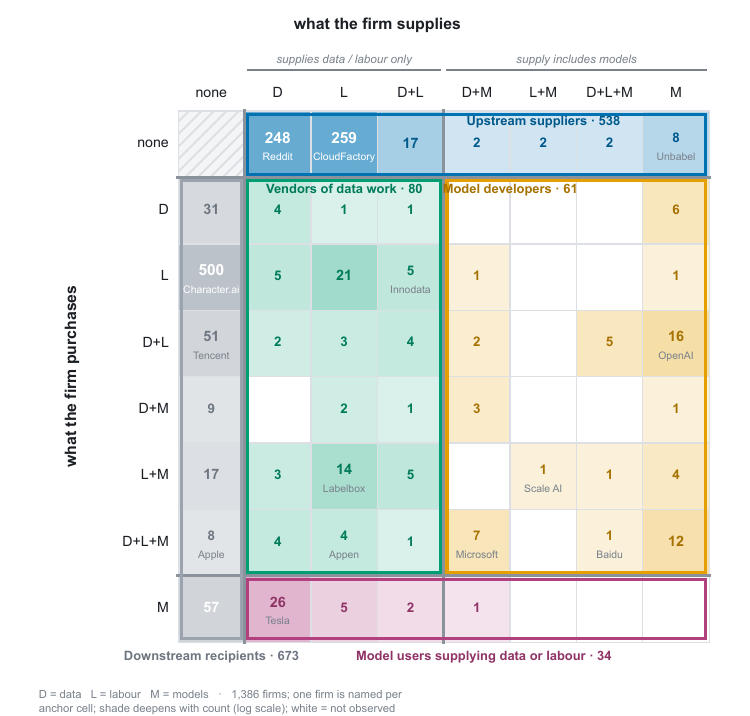}
\caption{Purchases and supplies of the 1,386 network nodes. Rows show what a node purchases and columns what it supplies across the eight combinations of data (D), labour (L) and models (M). Each cell gives the number of nodes with those purchases and supplies. Shading follows a logarithmic scale and white cells are unobserved combinations. Framed blocks mark the five supply roles, with representative entities labelled.}
\label{fig:signature}
\end{figure}

Firms with similar purchases can play different roles depending on what they supply. We classify each node by the data, labour and models it buys and supplies. The 1,386 nodes exhibit 49 of the 63 possible combinations (Figure~\ref{fig:signature}).\footnote{Each side has eight possibilities. The sixty-fourth combination, buying nothing and supplying nothing, cannot occur in a network of supply relations.} We group these combinations into five roles to trace how data, labour and models move between organizations.

Nodes with no recorded purchases form the upstream of the chain. Of these, 248 supply only data and 259 only labour, represented by content owners such as Reddit and service providers such as CloudFactory. Seventeen supply both, while another fourteen supply models without recorded purchases, including synthetic-data vendors that sell data generators.

\begin{figure}[t]
\centering
\includegraphics[width=\textwidth]{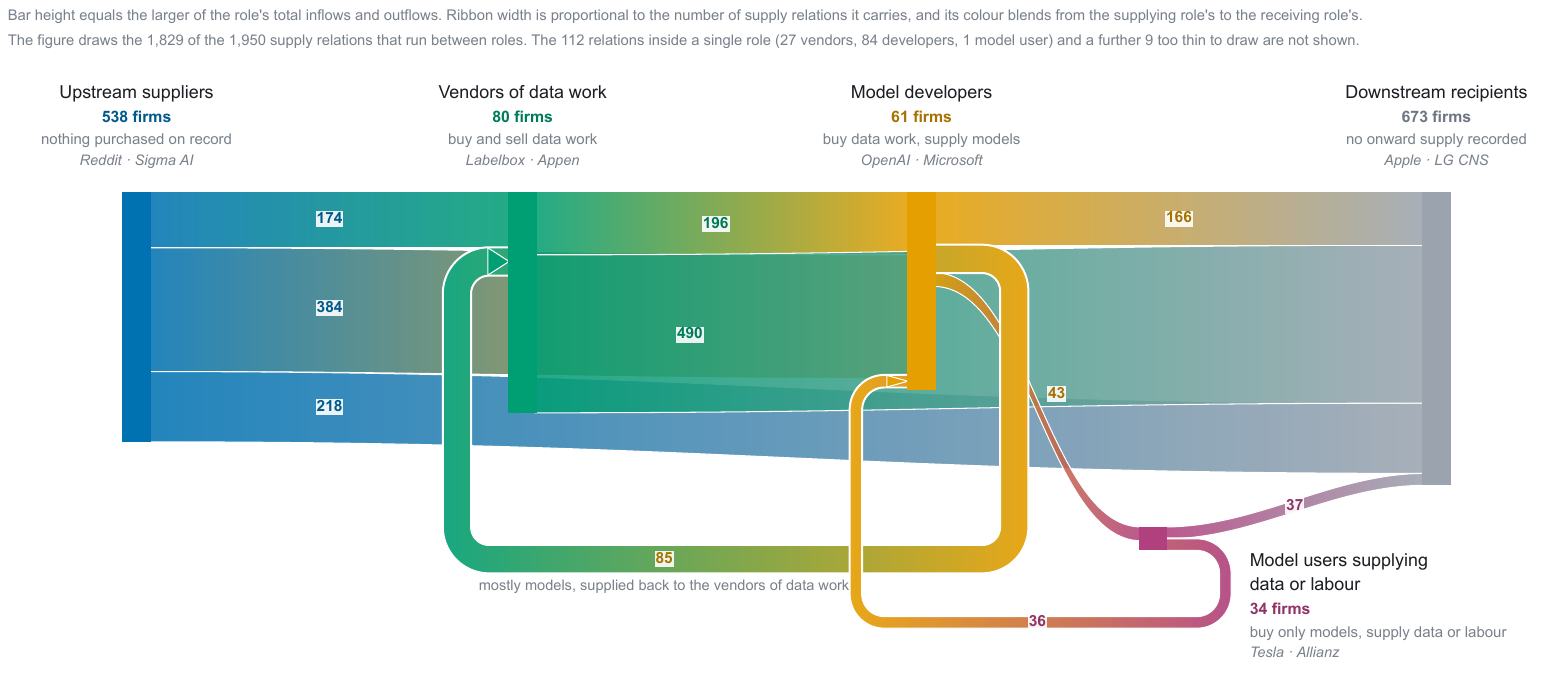}
\caption{Supply flows among the five roles. Ribbon width is proportional to the number of supply relations. There are 1,838 between-role relations among the 1,950 total, and omitted counts are noted in the panel header. The two return flows, from developers to vendors of data work and from model users back to developers, are routed below the main left-to-right stream.}
\label{fig:roleflow}
\end{figure}

Nodes that buy data or labour and resupply only data or labour are vendors of data work. They mediate between upstream suppliers and downstream users. Nodes that buy data or labour and supply models are model developers, and 30 of the 61 also buy models from other companies. Nodes that receive data, labour or models but have no recorded onward supply form the downstream tier. They build applications, tools and other products, but relations beyond the data-supply stage were outside the collection scope and therefore do not appear as outward edges. Apple, Character.ai and Walmart illustrate this class. Firms in the fifth group buy only models and supply data or labour (Figure~\ref{fig:roleflow}).

Figure~\ref{fig:roleflow} shows the flows among the five roles. Model developers have 384 direct supply relations with upstream suppliers, including 215 for data (for example, the Associated Press licensed part of its text archive to OpenAI). Vendors of data work supply developers through another 196 relations. We observe 174 relations from upstream suppliers to vendors. This smaller flow could reflect limited visibility into vendors’ upstream sourcing or work assigned directly to individuals. Platforms such as Labelbox and Scale AI also assign tasks directly to individuals through Alignerr and Remotasks, respectively. Such firm-to-individual microwork creates no inter-firm edge. \citep{leludec2023,tubaro2020}. Also, Vendors have significant direct relationships with downstream parties (490), followed by upstream suppliers (218) and developers (166).

In addition, we have observed two return flows run against the main direction. The first return flow comes from the fifth group, firms that buy only models and supply data or labour. Of the 36 relations from these model users back to developers, 28 carry data. Allianz, for example, supplied insurance data to Silo AI for a jointly developed model. When firms in this group serve downstream recipients, they mainly provide labour using models as tools (32 of 37 relations). The other five carry data or models. In the second return flow, 75 of the 85 relations from developers to vendors of data work carry models that vendors can offer in products or use for pre-annotation, synthetic data generation and evaluation.

\subsection{Network Overview}\label{sec:networkoverview}

\begin{figure}[!h]
\centering
\includegraphics[width=0.9\textwidth]{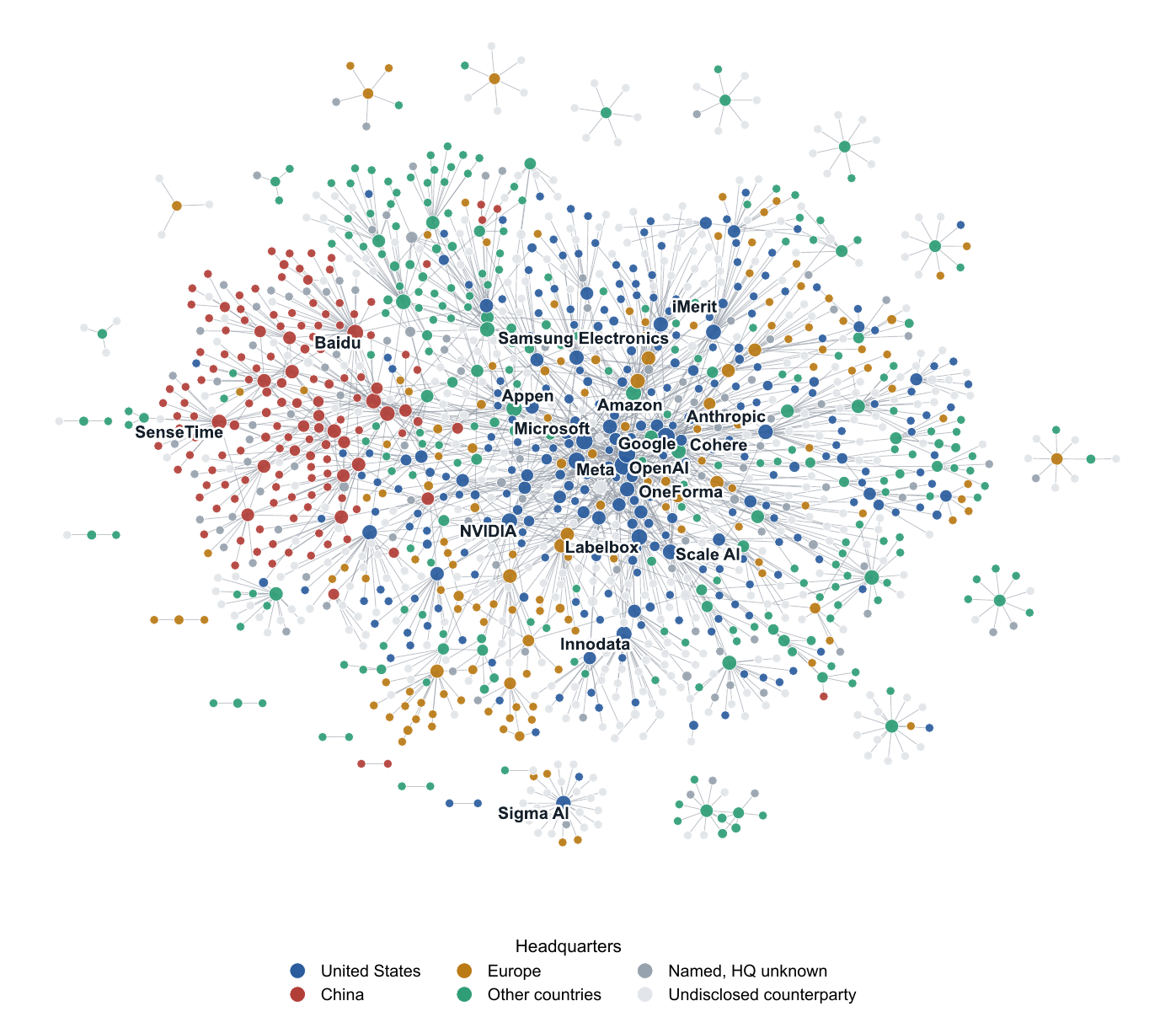}
\caption{The commercial data-supply network. Nodes are companies and organizations, sized by degree and coloured by headquarters region. Grey denotes named entities whose headquarters could not be determined, and light grey denotes anonymous counterparties retained as nodes. The most connected buyers and suppliers are labelled.}
\label{fig:map}
\end{figure}

Figure~\ref{fig:map} shows the full network. 1,229 nodes belong to the same weakly connected component, accounting for 89\% of the network. These supply relations provide paths along which upstream disruptions can reach downstream buyers. Among the 82 buyers with at least five direct suppliers, the median is eight direct suppliers. Tracing each buyer's supply relations one tier further upstream raises the median to 46 distinct suppliers across the two tiers. Microsoft has the most direct suppliers in the network (39) and reaches 181 suppliers within two hops. If several buyers' supply paths converge on the same supplier, an interruption in supply or data contamination during delivery could affect those buyers simultaneously, and the impact could spread further along multiple paths. Previously, evidence on LLM data supply relations was scattered across public records on individual firms, making it difficult to determine systematically which developers relied on the same suppliers, even in the first tier. This network provides a basis for identifying such potential risks. Section~\ref{sec:systemic} uses this firm-level network to compare the direct data and labour suppliers of important developers and to test whether the observed overlap remains greater than expected after accounting for each buyer's supplier count and each supplier's client count.

Headquarters colouring reveals regional clustering alongside substantial mixing. Chinese nodes gather around Baidu, Alibaba and SenseTime, while nodes from Europe and other regions form smaller local groups. The US-centred core remains internationally mixed. The map therefore suggests that national borders organize supply relations, but visual inspection cannot determine the strength or form of that organization. Section~\ref{sec:geo} tests it formally.

Public sources sometimes report outsourcing without naming the contractor. The network contains 469 supply relations (24.1\%) involving at least one unnamed counterparty, mainly in confidential procurement and deeper subcontracting chains. Removing these counterparties would systematically remove the least visible links, shorten documented subcontracting chains and understate how many upstream suppliers we can trace from named firms. We therefore retain them as anonymous nodes.

\subsection{Degree Distribution}\label{sec:degreedistribution}

\begin{figure}[t]
\centering
\includegraphics[width=0.58\textwidth]{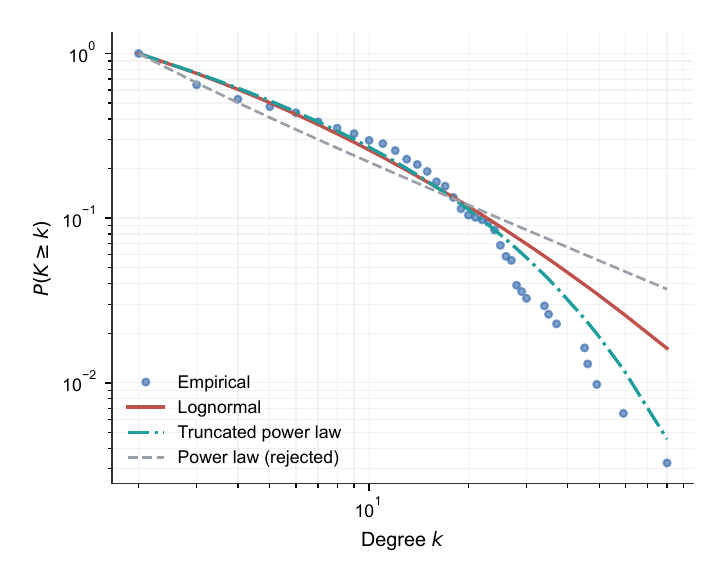}
\caption{Complementary cumulative degree distribution with maximum-likelihood fits. The pure power law fits better than the exponential but worse than the lognormal and truncated power law. The network is heavy-tailed but not scale-free.}
\label{fig:ccdf}
\end{figure}

The 5\% of nodes with the highest degree account for 43.1\% of total degree. To assess whether this concentration is consistent with a scale-free network, we compare a pure power law with three alternative degree distributions. Maximum-likelihood fits and likelihood-ratio tests (Figure~\ref{fig:ccdf}) favour the pure power law over the exponential ($R=32.26$, $p=0.026$).\footnote{$R$ is the log-likelihood ratio between the two candidate distributions, positive when the first fits better.} The pure power law is in turn outperformed by the lognormal ($R=-9.48$, $p=0.005$) and truncated power law ($R=-16.26$, $p<0.001$), indicating a tail that decays faster than a scale-free network predicts \citep{clauset2009,barabasi1999}. The network is therefore heavy-tailed but not scale-free. Conclusions about hub resilience or fragility derived specifically for scale-free networks cannot be imported, so the questions above must be tested against null models that account for this network's degree structure.

\section{Findings}\label{sec:findings}

\subsection{Systemic risk: shared suppliers among competing developers}\label{sec:systemic}

Access to training data gives frontier developers a key competitive advantage that rivals cannot easily match. The quality and mix of training data affect model performance \citep{meta2024llama3}, and demonstrations and preference judgements from annotators can help models follow instructions better \citep{ouyang2022}. Each developer therefore has reason to secure distinctive and stable sources of training data. Yet the high-quality data and annotation that frontier models need may be in the hands of only a few suppliers. If so, individual efforts to set themselves apart can leave competing developers dependent on the same suppliers.

In that situation, several competing developers may lose a source of data at once if a shared supplier stops delivering because of bankruptcy, a strike or sanctions. Even if deliveries continue, models trained by different developers on the same batch of data may learn the same misinformation if the data are poisoned, or develop similar blind spots and biases if the data have gaps or the annotations are biased \citep{alber2025,kandpal2023longtail,sap2019racialbias}. If other organisations then use these models or build new ones from them, the effects may extend beyond the original buyers to more models and applications \citep{hugginggraph}.

An individual buyer's purchasing records identify its own trading partners. Bringing several developers' purchasing links together shows which of their direct suppliers also serve their competitors. Section~\ref{sec:networkoverview} showed how far a buyer's supply relationships could be traced across two tiers. Here we focus on the first tier and ask whether the overlap in competing developers' data and labour suppliers is greater than we would expect from the number of suppliers each buyer uses and the number of clients each supplier serves. We first identify the important developers in this network and measure how many pairs of them each supplier connects. We then test for excess sharing against two null models. Finally, we estimate how far the effects of a supplier failure could spread through these shared links.

\subsubsection{Identifying important developers}

A developer's importance for shared-supplier risk depends on who supplies it and who uses its models. Training requires different kinds of data and annotation. The more direct suppliers a developer has, the more sources it can draw on for these inputs. The more downstream organisations use its models, the further an upstream problem could spread. We therefore treat developers as important buyers in this network when they draw on many external sources of training data and their models reach many organisations downstream. Degree centrality is a common starting point in supply network analysis \citep{kim2011,brintrup2017}. Here, data, labour and model links have different meanings. Combining them in one count would hide the distinctions used to identify supply roles in Section~\ref{sec:supplyroles}. We therefore measure developers' direct purchasing and the downstream reach of their models separately.

Model developers buy data and annotation for training and supply models for others to use. Let $G=(V,E)$ be the directed supply network. An edge $(j,i)$ means that $j$ supplies $i$, and its type records what is supplied. On the purchasing side, \citet[Table~1]{kim2011} use in-degree to measure how many suppliers a firm buys from directly. A firm with more direct suppliers has more sources of incoming materials to coordinate. In our network, direct suppliers include organisations that provide data and those hired to collect, produce or annotate it. Write $E_{\mathrm{data}}$ and $E_{\mathrm{labor}}$ for these two sets of supply links. We define

\begin{equation}
 b_i = \left|\left\{s : (s,i)\in E_{\mathrm{data}}\cup E_{\mathrm{labor}}\right\}\right|,
 \label{eq:sc61-buy}
\end{equation}

where $b_i$ is developer $i$'s purchasing in-degree. It counts the distinct organisations from which the developer buys data or labour directly. A supplier that provides both counts once. On the model side, we want to know how far a developer's models can reach. Direct out-degree counts only first-tier customers, who may in turn build models from the original and supply them to other organisations. To include those indirect users, we follow model-supply links further downstream. We use the unnormalised form of local reaching centrality, which counts the other organisations reachable along these paths \citep[eq.~1]{mones2013}. We define

\begin{equation}
 \rho_i = \left|\mathrm{Desc}_{G_{\mathrm{model}}}(i)\right|,
 \label{eq:sc61-reach}
\end{equation}

where $\rho_i$ is the model reach of developer $i$. The subgraph $G_{\mathrm{model}}$ contains only model-supply links, and $\mathrm{Desc}$ denotes the set of descendants of $i$ in that subgraph. Thus $\rho_i$ counts every other organisation reachable from $i$ along one or more model-supply links, with each organisation counted once. Appendix~\ref{app:robustness} gives the formal definition of this reachable set and the algorithm used to find it. We normalise purchasing in-degree from equation~\eqref{eq:sc61-buy} and model reach from equation~\eqref{eq:sc61-reach} as shown below, then multiply the two to obtain the developer index.

\begin{subequations}
\begin{align}
 \tilde b_i &= \frac{b_i}{\max_k b_k}, \qquad
 \tilde\rho_i = \frac{\ln(1+\rho_i)}{\ln(1+\max_k \rho_k)},
 \label{eq:sc61-normalise}\\
 D_i &= \frac{\tilde b_i\,\tilde\rho_i}{\max_k(\tilde b_k\,\tilde\rho_k)}
      \in [0,1].
 \label{eq:sc61-developer}
\end{align}
\end{subequations}

The product and the logarithm each serve a purpose. We multiply the two terms in equation~\eqref{eq:sc61-developer} to capture both the breadth of a developer's external data sources and the reach of its models. If either term is zero, the product is zero. Developers with positive scores therefore meet the definition in Section~\ref{sec:supplyroles} by buying data or labour and supplying models to others. In the observed network, 61 organisations have both kinds of links. Equation~\eqref{eq:sc61-normalise} first takes the logarithm of one plus model reach, then divides by the maximum of the transformed values. The aim is to keep a few developers from pulling far ahead in the overall score simply because their models reach an exceptionally large number of downstream organisations. With the logarithm, the wider a developer's reach, the less each additional downstream organisation adds to this term. The overall score can therefore still reflect how widely the developer sources data.

OpenAI ranks first by $D_i$ (1.00), followed by Anthropic (0.81), Meta (0.78), Google (0.70) and NVIDIA (0.41). Microsoft and Alibaba (0.28 each), Baidu (0.25), Cohere (0.21) and ByteDance (0.20) complete the top ten. We do not assume there is an agreed benchmark for this ranking. What stands out is that network structure alone places well-known frontier developers at the top. Six of the ten are headquartered in the United States and three in China.

The ranking does, however, depend on how a developer obtains its data. Because $D_i$ identifies developers through external data and labour purchases, it captures those that rely on outside suppliers. A capable developer that obtains most of its data through internal teams and research partnerships may score low because it has few external purchasing links. For this section, that is what the index is meant to capture. We identify important developers so that we can measure how much they share suppliers. If a developer has no identifiable external purchasing links, the network cannot show which suppliers it shares with its competitors. Section~\ref{sec:geo} examines how developers in different regions organise their data supply.

\subsubsection{Measuring direct supplier overlap}

Having identified the important developers, we can ask how closely each supplier ties them together. We want to know which direct data suppliers serve several important LLM developers. If two developers with wide downstream reach share a supplier, a disruption or a data quality problem at that supplier could affect both developers and their downstream users at the same time. We therefore weight each pair of developers that share a supplier by the importance of both buyers.

\citet[eq.~9]{acemoglu2012} study how a shock to one sector spreads through supply relationships between sectors. They consider two downstream sectors that both buy from a common supplier and themselves provide important inputs to other sectors. The authors weight each pair of buyers according to how much each depends on the common supplier and how much other sectors depend on each buyer. Summing the contributions of all common suppliers gives a measure for the whole network. Writing each pair of buyers just once gives the following equivalent form of their equation~(9).

\begin{equation}
 \tau_2(W)=2\sum_s
 \underbrace{\sum_{\substack{i<j\\ i,j\ne s}} w_{is}w_{js}\,d_i d_j}
            _{\text{contribution of sector pairs sharing }s}
 \label{eq:sc61-sectors}
\end{equation}

Here $w_{is}$ and $w_{js}$ are the shares of intermediate inputs that sectors $i$ and $j$, respectively, buy from supplier sector $s$. The weighted out-degrees $d_i$ and $d_j$ measure how much other sectors depend on the inputs that $i$ and $j$ supply. The original sum counts each pair in both orders, which accounts for the factor of two.

Our supplier overlap score $O_s$ corresponds to the sum marked by the brace in equation~\eqref{eq:sc61-sectors}. It gives the contribution of one common supplier $s$ to overlap across the network. Here $s$ is a direct supplier of data or labour, and $i$ and $j$ are developers. Public records identify who supplies whom, but they give us too little information to compare purchase shares. We therefore use recorded supply links in place of shares. We set $a_{is}$ to 1 if we observe $s$ supplying $i$ and to 0 otherwise. Where the original measure uses weighted out-degree to capture a buyer sector's downstream importance, we use the developer index $D_i$, which accounts for both upstream purchasing breadth and downstream model reach. Counting each pair of developers once gives the overlap score for supplier $s$.

\begin{equation}
 O_s=\sum_{i<j}
 \underbrace{a_{is}a_{js}}_{\text{do both buy from }s\text{?}}\,
 \underbrace{D_iD_j}_{\text{weight of this pair}}
 \label{eq:sc61-overlap}
\end{equation}

Let $B(s)$ be the buyers that receive data or labour from supplier $s$. We can calculate the score in equation~\eqref{eq:sc61-overlap} directly from this list of buyers.

\begin{subequations}
\begin{align}
 O_s &= \sum_{\substack{\{i,j\}\subseteq B(s)\\ i\ne j}} D_iD_j,
 \label{eq:sc61-pairs}\\
 O_s &= \frac{1}{2}\left[\left(\sum_{i\in B(s)}D_i\right)^2 -
                            \sum_{i\in B(s)}D_i^2\right], \qquad
 \hat O_s = \frac{O_s}{\max_t O_t}.
 \label{eq:sc61-identity}
\end{align}
\end{subequations}

The identity in equation~\eqref{eq:sc61-identity} makes the score easy to calculate. To report the ranking, we divide each supplier's raw score $O_s$ by the highest score to obtain the normalised score $\hat{O}_s$. The top supplier scores 1, and the other scores are fractions of that value. Because each pair carries weight $D_iD_j$, connecting two important developers counts far more than connecting two peripheral firms.

\begin{figure}[tbp]
\centering
\includegraphics[width=0.70\textwidth]{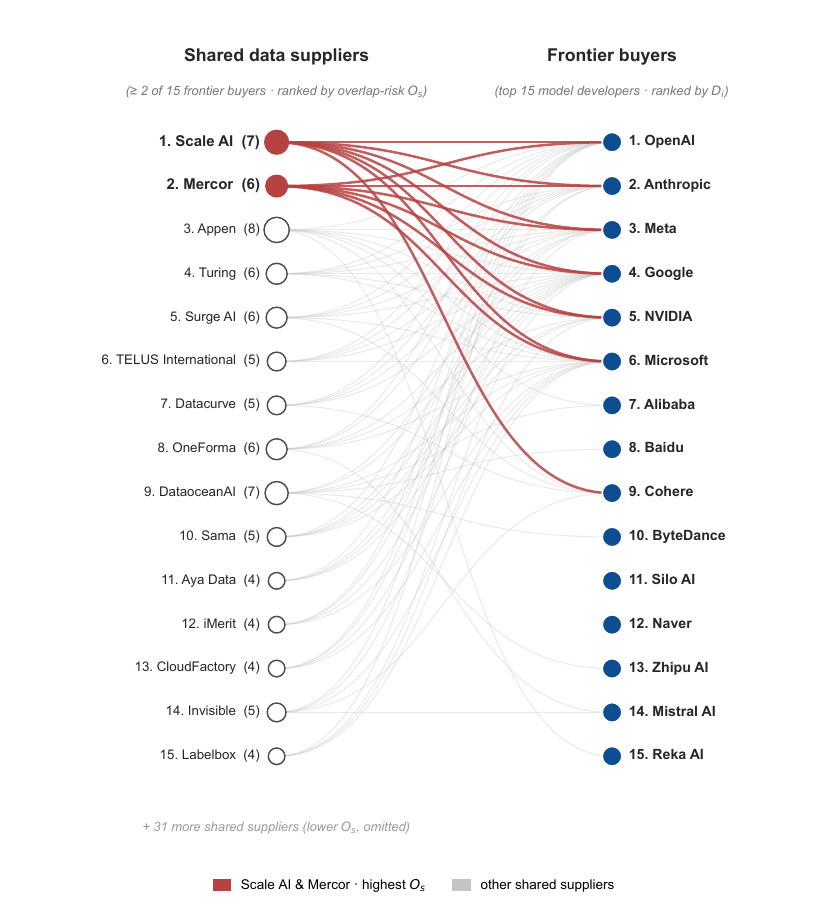}
\caption{Direct suppliers shared by important developers. The left column shows the 15 highest-ranked suppliers by $O_s$ among those providing data or labour to at least two of the top 15 developers by $D_i$. The other 31 shared suppliers are omitted. For each supplier, the number in parentheses gives the number of top-15 developers it serves, and node size increases with that number. The right column lists the top 15 developers in descending order of $D_i$. Links represent data or labour supply relationships. Red links show the developers served by Scale AI and by Mercor, the two highest-scoring suppliers.}
\label{fig:elite}
\end{figure}

Scale AI (1.00), Mercor (0.88), Appen (0.76), Turing (0.75), Surge AI (0.73) and TELUS International (0.66) lead this ranking. Network structure alone picks out these well-known providers of data work. Figure~\ref{fig:elite} shows the ranking as a bipartite graph. On the left are suppliers shared by at least two leading developers. On the right are the top 15 developers by $D_i$. The links show which competing developers buy from the same supplier.

\subsubsection{Testing whether partner counts explain the overlap}

When buyers use many suppliers or some suppliers serve many buyers, important developers can share suppliers even if trading partners are matched at random. We test whether sharing is greater than these partner counts would lead us to expect. We include every developer with a positive weight. Adding the unnormalised $O_s$ values across suppliers gives the network-wide overlap $\Omega$. This corresponds to $\tau_2(W)$, the network-wide measure that \citet{acemoglu2012} obtain by summing over all common suppliers, as shown in equation~\eqref{eq:sc61-sectors}.

\begin{equation}
 \Omega=\sum_s O_s.
 \label{eq:sc61-omega}
\end{equation}

We compare observed overlap with overlap in randomly rewired networks. We reassign only data and labour links and keep the model-supply links fixed. Each $D_i$ is calculated on the observed network and stays fixed during the test. Both null models preserve $b_i$, the number of distinct direct suppliers of $i$, and $\rho_i$ comes from the unchanged model-supply network. Recalculating $D_i$ after rewiring would therefore give the same value. All that changes in the formula is which buyers belong to each $B(s)$, the feature we want to test. For each null model, we generate many random networks and recalculate the same $\Omega$ in each to obtain a null distribution. We report a $z$ score and an empirical $p$ value.

\begin{equation}
 z=\frac{\Omega_{\mathrm{obs}}-\mu_{\mathrm{null}}}{\sigma_{\mathrm{null}}},
 \qquad p_{\mathrm{emp}}=\Pr(\Omega_{\mathrm{null}}\ge\Omega_{\mathrm{obs}}).
 \label{eq:sc61-test}
\end{equation}

The $z$ score gives the number of standard deviations by which the observed value differs from the null mean. We estimate the empirical $p$ value directly as the fraction of random networks whose overlap reaches or exceeds the observed value. The two null models place successively tighter constraints on partner counts.

\textbf{Null model A (degree propensity).} Each buyer keeps its number of direct suppliers. We draw suppliers at random, with weights proportional to the number of customers they actually serve. A supplier with more customers is more likely to be selected, and its customer count can vary around its observed level. In such a market, buyers making independent choices can easily choose the same supplier if it already serves many customers. This benchmark measures how much sharing that alone could produce.

\textbf{Null model B (degree preserving).} We keep each buyer's number of direct suppliers and each supplier's number of customers exactly as observed. We swap the partners on pairs of links, so only the specific buyer--supplier matches change \citep{maslov2002}. If buyers with many suppliers naturally tend to encounter suppliers with many customers, changing the identities of the trading partners while keeping their partner counts fixed should produce a similar level of sharing.

Observed overlap exceeds the level expected under both null models. The observed $\Omega$ is 91.2, compared with $70.0\pm7.0$ under model A (2,000 randomisations, $z=3.03$, empirical $p<0.01$) and $59.3\pm6.3$ under model B ($z=5.05$). None of the 1,000 randomisations under model B reached the observed value. Important developers rely on the same set of direct data and labour suppliers to a greater extent than either random benchmark predicts. Popular suppliers are more likely to be chosen by several buyers, and overlap is also more likely when buyers use many suppliers and suppliers serve many customers. These factors still fall short of explaining the observed level of sharing.

\begin{figure}[tbp]
\centering
\includegraphics[width=0.80\textwidth]{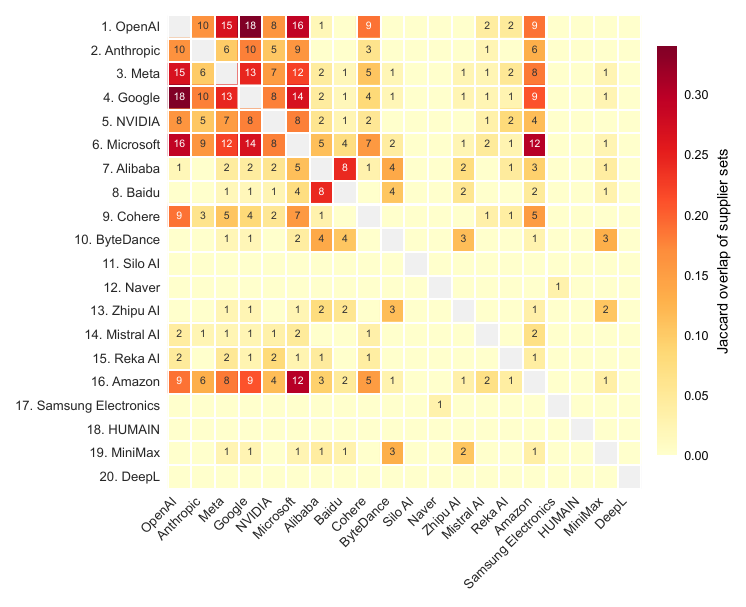}
\caption{Pairwise supplier overlap among the top 20 developers by $D_i$. Each cell gives the number of data and labour suppliers shared by two developers. Its colour shows their Jaccard overlap, the number of shared suppliers divided by the number of distinct suppliers used by either developer, $\frac{|S_i\cap S_j|}{|S_i\cup S_j|}$. The diagonal is left blank. Rows and columns are ordered by decreasing $D_i$.}
\label{fig:overlap}
\end{figure}

Figure~\ref{fig:overlap} shows pairwise supplier overlap among the top 20 developers by $D_i$. Two blocks stand out, one among the leading US developers and the other among the leading Chinese developers. Sharing is less common across the 40 pairs formed by the eight US and five Chinese developers. Sixteen of these pairs have no supplier in common, and most of the rest share just one. Overlap also differs within the two blocks. In the denser US block, OpenAI shares 18 suppliers with Google and 16 with Microsoft. Overlap is lower within the Chinese block, where the largest count is the eight suppliers shared by Alibaba and Baidu. The two blocks, the limited sharing between them and the difference in overlap within them all point to geography. Section~\ref{sec:geo} tests this geographic pattern and compares purchasing practices across regions.

There is, however, a practical question about using model B as a benchmark. If large suppliers accept only large clients, some random matches would be impossible in practice. Model B could then underestimate how much sharing to expect. To see whether such a size threshold could explain the result, we checked purchases from both sides. The ten suppliers with the highest $O_s$ serve 78 buyers, of which 59 (76\%) have $D_i<0.05$. Conversely, the top 15 developers use 214 suppliers. Of these, 155 (72\%) serve only one or two buyers in the entire network. Both the suppliers' customer lists and the developers' supplier lists thus show that buyers and suppliers of different sizes trade with one another. Taken with the two null models, these checks suggest that supplier popularity, the number of partners on each side and strict matching by size are each insufficient on their own to explain the concentration. One possibility is that few suppliers can meet frontier developers' requirements for scale, quality, compliance and expert annotation all at once. The records show the common dependence that results when developers buy from the same suppliers. Understanding their reasons for choosing those suppliers would require evidence on individual transactions.

\subsubsection{Two types of risk}

Having established this common dependence, we next ask how far a problem at a shared supplier could spread. We estimate how many recorded purchasing links a disruption would cut and how many organisations a data defect could reach along model-supply paths.

\begin{figure}[tbp]
\centering
\includegraphics[width=0.90\textwidth]{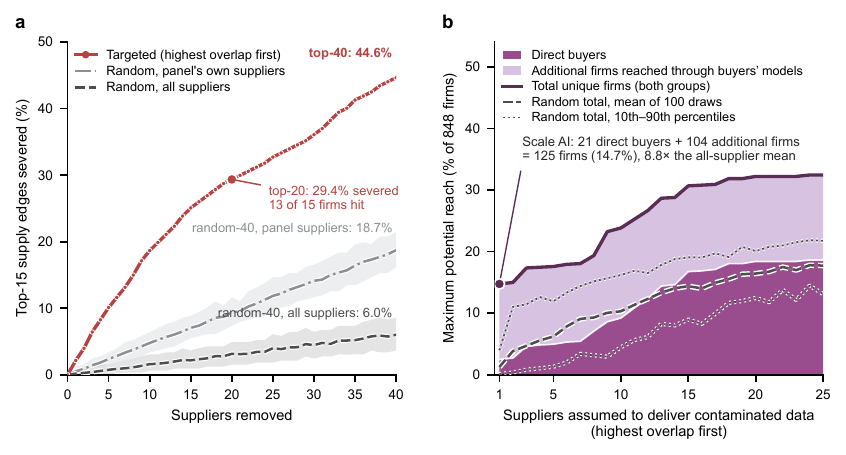}
\caption{Two risks of shared suppliers. (a) Supply disruption. The red line shows the cumulative share of the 327 data and labour purchasing links of the top 15 developers by $D_i$ that are cut as suppliers are removed in descending order of $O_s$. For the two random baselines, we draw suppliers from those serving the panel (light grey) or from all suppliers (dark grey). Each baseline is the mean of 200 draws, with shading from the 10th to the 90th percentile. (b) The panel assumes that the selected suppliers deliver data contaminated by poisoning or a shift in supplier practices. It shows an upper bound on potential reach. Along the horizontal axis, suppliers are added in descending order of $O_s$. Dark purple shows their direct buyers. Light purple shows additional organisations reached through those buyers' models. Each organisation counts once. Those reached both directly and through models count as direct buyers. The solid upper boundary shows the combined reach of the two groups as a share of the 848 organisations that receive supplies in the network. For an equal number of suppliers drawn at random, we add the direct buyers and the additional organisations reached through the buyers' models. The dashed grey line is the mean of this combined share over 100 draws. The dotted lines show the 10th and 90th percentiles. The $8.8$-fold comparison in the panel uses the mean reach of a single supplier, calculated over all 665 suppliers.}
\label{fig:risks}
\end{figure}

The first risk is disruption. If a widely shared supplier goes bankrupt, is acquired, comes under sanctions or faces a strike, several developers could lose a purchasing link at the same time. Even developers that buy from several sources can all be affected by a single disruption at a supplier they share. The top 15 developers by $D_i$ form our panel and together have 327 data and labour purchasing links. Removing the 20 suppliers with the highest $O_s$ cuts 29.4\% of those links and affects 13 of the 15 developers. Removing 40 cuts 44.6\%. By comparison, removing 40 suppliers at random from the whole network cuts only 6.0\% of the links. Even when the draw is confined to the 214 suppliers that serve the panel, removing 40 at random cuts only 18.7\% (Figure~\ref{fig:risks}(a)). The case of Meta's investment in Scale AI illustrates how several buyers can adjust their sourcing around the same event. After the investment was announced, Reuters reported that Google planned to move its business elsewhere. OpenAI said it had already begun scaling back its work with Scale AI before the announcement \citep{cnbc_split2025,techcrunch_openai2025}. Leading developers generally buy from several sources, and transaction volumes are unavailable. The estimates tell us how many recorded links the panel would lose and how many developers would be affected by each set of removals. Whether any developer's operations would come to a halt remains unknown.

The second risk is that contamination may spread through model supply. If a supplier delivers poisoned data, or if its annotation and purchasing practices drift over time, flawed data may continue to enter training. Buying from several sources can cushion a supply interruption, but contaminated data can still enter the training process. If a defect affects a buyer's model and persists when the model is reused downstream, its effects may spread further along model-supply links.

Scale AI, for example, directly serves 21 buyers. From those buyers we can trace model-supply links to another 104 organisations. Together the two groups contain 125 organisations\footnote{An organisation that is already a direct buyer counts only in the first group. An organisation reached by several paths also counts only once.}, or 14.7\% of the 848 organisations that receive supplies in the network. Applying the same rule to each of the 665 data and labour suppliers gives an average of 2.4 direct buyers and 11.9 additional organisations reached through the buyers' models, or 14.3 in total. Scale AI's potential reach is 8.8 times that mean. Combining the reach of the top 25 suppliers by $O_s$ and counting each organisation once gives 275 organisations, or 32.4\% of the 848 (Figure~\ref{fig:risks}(b)). These counts give an upper bound on how far contamination could spread through the network. How far it actually spreads depends on whether the defect is passed on or filtered out at each step, which the data cannot tell us.

\subsection{Geopolitical fragmentation}\label{sec:geo}

\subsubsection{How supply communities align with national borders}

The network map in Section~\ref{sec:structure} shows regional clusters, and the supplier-overlap heatmap in Section~\ref{sec:systemic} also suggests that developers group by country. How closely does the global commercial supply of LLM data follow national borders? Where firms cluster geographically, which supplies cross borders, and how do firms in different places organise the data and labour they need? We first identify communities from supply relationships and then examine where their members are headquartered.

To identify organisations with unusually close supply ties, we detect communities in the largest weakly connected component described in Section~\ref{sec:structure}, using only supply relationships to form the groups. Even under random matching, a supplier with many customers is more likely to be linked to a buyer that uses many suppliers. We therefore evaluate each partition using the directed modularity of \citet[eq.~3]{leichtnewman2008}. A partition scores higher when the number of within-community supply links exceeds what we would expect from each organisation's numbers of suppliers and customers. We then use the Leiden algorithm to search for a high-scoring partition \citep{traag2019}. The observed network has 33 communities, 16 of them with at least 30 members. The partition has modularity $Q=0.751$. To test this degree of clustering, we randomly reassign supply partners while preserving each organisation's numbers of suppliers and customers, then find the communities anew. Across 300 such networks, mean modularity was $0.642$ with a standard deviation of $0.004$. None reached the observed value. The numbers of suppliers and customers each organisation has therefore do not fully explain the concentration of supply links within the observed communities.

\begin{figure}[!htbp]
\centering
\includegraphics[width=\linewidth,height=.73\textheight,keepaspectratio]{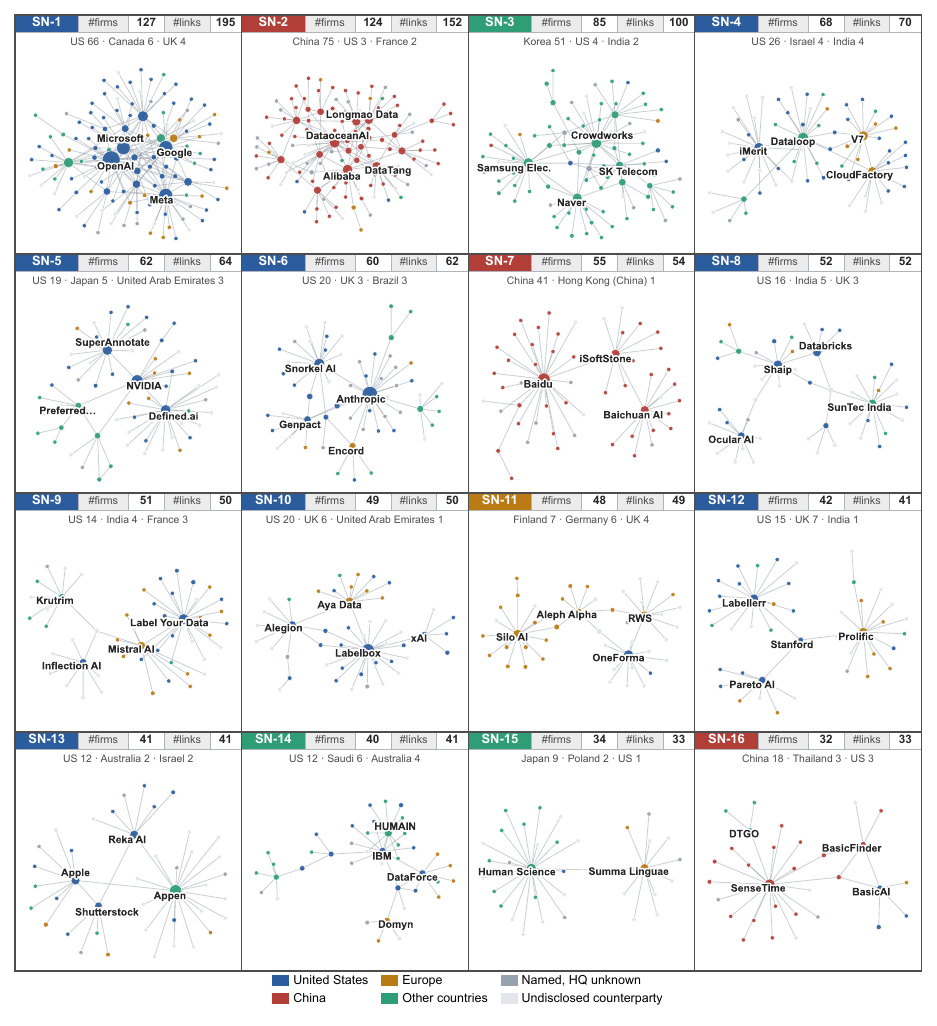}
\caption{Communities in the largest weakly connected component. For its 1,229 nodes, the Leiden algorithm identified 33 communities using Leicht--Newman directed modularity ($Q=0.751$). The 16 communities with at least 30 members are shown in order of size. Each panel labels organisations with many links within that community. Node colour indicates headquarters region. The panel header lists up to three headquarters countries or regions, ranked by the number of named members with known headquarters, and gives their counts.}
\label{fig:communities}
\end{figure}

How are these communities, identified solely from supply ties, distributed geographically? By headquarters, US firms predominate in the largest community, which has 127 members and centres on OpenAI, Google, Meta and Microsoft (Figure~\ref{fig:communities}, SN-1). Chinese firms predominate in the second largest, with 124 members centred on Alibaba, ByteDance and domestic data suppliers (SN-2).

South Korea follows the United States and China. The community centred on Crowdworks, Samsung Electronics, Naver and SK Telecom has 85 members. It ranks third overall and is the largest community centred on a single country outside the United States and China (SN-3). Japan also has a community centred on domestic firms, though it is smaller (SN-15). Other Japanese firms belong to a multinational supply community in which US firms predominate (SN-5). Organisations from Commonwealth countries, including Canada, the United Kingdom, India and Australia, and from the Middle East also participate in multinational communities formed around US firms (e.g.\ SN-4 and SN-13). These cross-border ties may reflect existing trade, technological cooperation and relations between the countries involved.

European firms also form a multinational supply community of their own. Among the communities shown, 108 named organisations have European headquarters, including those in the United Kingdom. Of these, 23 belong to the European community centred on Silo AI, RWS and Aleph Alpha (SN-11). A further 69 belong to communities in which the United States has the largest number of members. European organisations participate in different roles. For example, the German publisher Axel Springer supplies data to OpenAI, while the French developer Mistral AI supplies models to Microsoft.

\FloatBarrier

\subsubsection{Commercial supply channels between the United States and China}

The two largest communities centre on US and Chinese firms, respectively, and 11 of the 15 highest-ranked developers identified in Section~\ref{sec:systemic} are headquartered in these two countries. We therefore examine how many commercial supply links directly connect firms across the two countries and which inputs they carry.

We identify 616 supply links for which both endpoints are named organisations headquartered in either the United States or China. Of these, 583 (94.6\%) stay within one country and 33 (5.4\%) connect the two countries. There are 393 US domestic links and 190 Chinese domestic links. Seventeen run from the United States to China and 16 from China to the United States. Most of these recorded relationships thus stay within one country, with few direct links between US and Chinese organisations.

\begin{figure}[!htbp]
\centering
\includegraphics[width=\linewidth,height=.61\textheight,keepaspectratio]{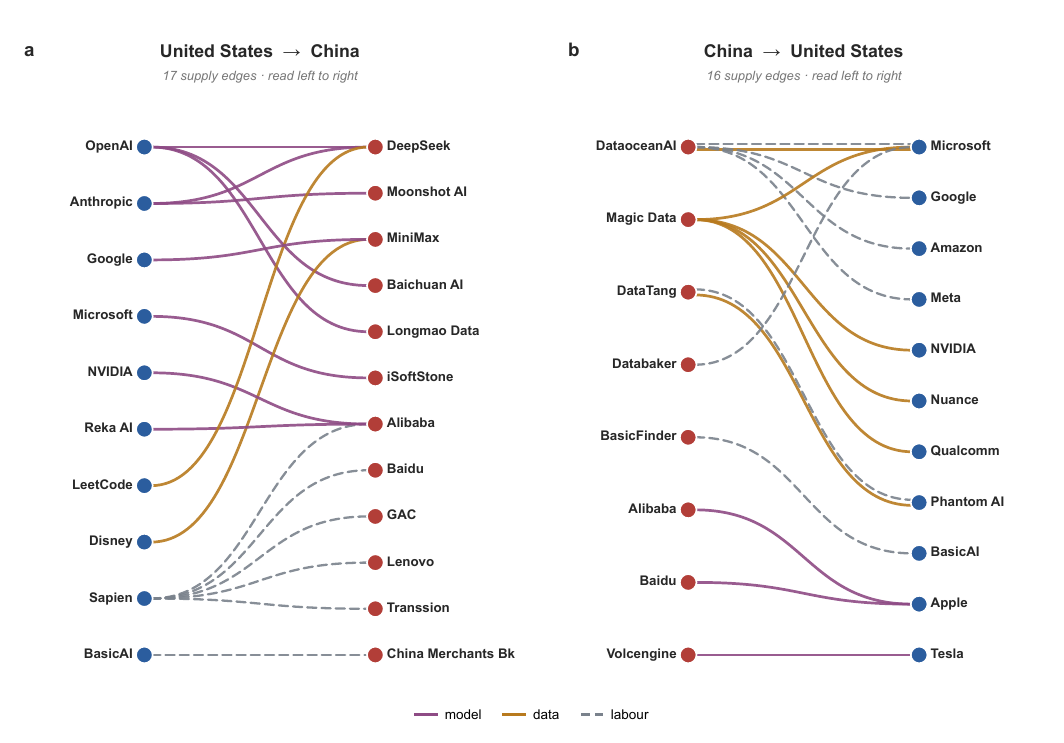}
\caption{The 33 cross-border supply links between named US and Chinese organisations. Panel (a) shows the 17 US-to-China links and panel (b) the 16 China-to-US links. In each panel, suppliers are on the left and buyers on the right. Node colour indicates headquarters country. Solid purple lines denote model supply, solid ochre lines data supply, and dashed grey lines labour supply.}
\label{fig:crosscamp}
\end{figure}

The 33 cross-border links are similar in number in each direction but carry different inputs (Figure~\ref{fig:crosscamp}). Of the 17 US-to-China links, nine provide access to models from six frontier developers, namely OpenAI, Anthropic, Google, Microsoft, NVIDIA and Reka. Seven of these links go directly to Chinese model developers. The other eight US-to-China links supply data or labour, and four of them also go to Chinese developers. Disney supplies data to MiniMax, and LeetCode supplies data to DeepSeek. Sapien supplies annotation labour to both Alibaba and Baidu. Thus, among the links from US firms directly to Chinese developers, model access is more common than data or annotation (seven links versus four).

In the other direction, 13 of the 16 links supply data or annotation from firms including DataoceanAI, Magic Data and DataTang to major US technology firms such as Microsoft, Google, Amazon, Meta and NVIDIA. On the remaining three links, Alibaba and Baidu each supply a model to Apple, and Volcengine supplies a model to Tesla. All three serve these US firms' products for the Chinese market, with the recipients using the models in applications.

Although the two directions have similar numbers of cross-border links, their buyers depend on different inputs. Where substitutes are scarce, control over access to models or over data and annotation services may give suppliers bargaining power through the ability to restrict supply \citep{farrellnewman2019}. If these channels were cut off entirely and remained so, firms in the two countries might come to rely on different data sources, production arrangements and upstream models. Over time, the resulting AI systems could diverge in their capabilities and intended applications.

\FloatBarrier

\subsubsection{How supply is organised within the two systems}

The two countries have few links to each other, and the way firms organise supply within each system also differs. In several multinational communities centred on US firms, companies cluster by function. OpenAI, Google, Meta and Microsoft belong to a core development community with Scale AI and Mercor. Anthropic is at the centre of another community. Defined.ai and SuperAnnotate cluster with their common customer NVIDIA around annotation tools. Dataloop, V7, CloudFactory and iMerit form a crowdsourcing and outsourcing community. Appen connects with Apple, Shutterstock and a range of news and publishing organisations in a data-services community. Each of these communities centres on US firms and connects to overseas suppliers and customers through its specialism.

As in the United States, a core development community has formed around major model developers in China. This community, the largest in China, brings together Alibaba, ByteDance and domestic data suppliers such as DataoceanAI, Longmao Data and DataTang. Across the main Chinese communities, however, specialised services such as annotation tools and crowdsourcing less often form separate communities of their own. Different activities more often come together in a star around a single developer, with membership more concentrated in the home country. Baidu, for example, draws on its own annotation bases in Shanxi and Taishan and its own content platforms, Tieba and Wenku. It also organises annotation through its crowdsourcing platform and contracted partners. More than half of the links within this 55-member community connect directly to Baidu. SenseTime is also at the centre of a smaller star-shaped community.

\subsubsection{Comparing sourcing arrangements and labour locations}

In Figure~\ref{fig:communities}, multinational communities specialising in particular services form around US developers, while some communities in mainland China cluster around a single developer, its platforms and its annotation bases. One possible explanation is that the two countries' policies and institutions encourage different sourcing strategies. When several developers operating under similar institutional conditions make similar choices, their supply communities may reflect those choices. We examine this explanation by comparing how common the two sourcing strategies are among developers in each country. We then extend the comparison to developers in other countries to examine how they organise supply.

\begin{figure}[!htbp]
\centering
\includegraphics[width=\linewidth,height=.7\textheight,keepaspectratio]{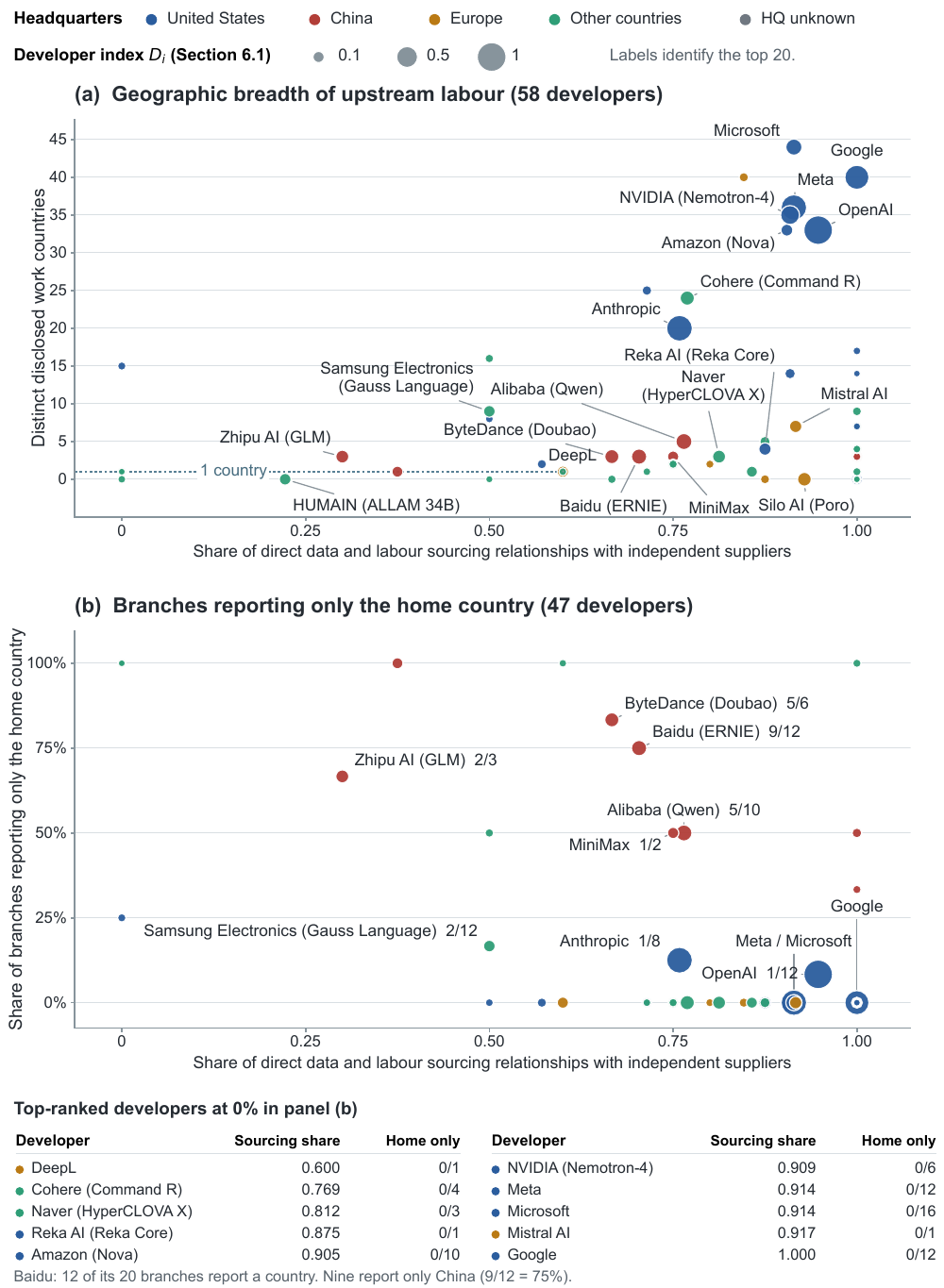}
\caption{Developer sourcing and upstream labour locations. Both panels use the independent sourcing share $M_i$ on the horizontal axis. The vertical axis shows (a) the number of distinct reported work countries $B_i$ or (b) the share of branches reporting only the headquarters country $R_i$, among branches with location data. Colours show headquarters region. Bubble size indicates $D_i$ (Section~\ref{sec:systemic}), which combines direct supplier count and downstream model reach. The top 20 are labelled, with selected representative models in parentheses. Of 61 developers, three lack a recorded deal type for every direct purchase, leaving 58 in (a). Eleven of these have no reported work country and appear at zero.}
\label{fig:strategy}
\end{figure}

For each developer, we first calculate the share of its direct data and labour sourcing relationships that involve independent suppliers. This share measures its reliance on suppliers outside its in-house or equity-linked operations. We then trace each developer's labour supply relationships upstream to identify where the work takes place and determine, among channels with location data, how many report work only in the developer's home country and how many report work abroad. Figure~\ref{fig:strategy} compares the developers identified in Section~\ref{sec:systemic}. Both panels use the \emph{share of sourcing relationships with independent suppliers} on the horizontal axis. The vertical axes show the \emph{geographic breadth of upstream labour} in Figure~\ref{fig:strategy}(a) and the \emph{share of labour branches reporting work only in the home country} in Figure~\ref{fig:strategy}(b).

\paragraph{Share of sourcing relationships with independent suppliers.}
The common horizontal axis in Figure~\ref{fig:strategy} measures the proportion of a developer's direct data and labour purchasing relationships with suppliers outside its in-house or equity-linked operations. The 61 developers have 639 direct data or labour purchasing relationships. For 595 (93\%), the \texttt{deal\_type} field identifies the sourcing arrangement. For developer $i$, let $A_i$ be the set of direct relationships with a known deal type and $A_i^{\mathrm{aff}}$ the subset marked in-house (\texttt{in\_house}) or equity-linked (\texttt{equity\_linked}). Each relationship counts once. Subtracting the in-house or equity-linked share from one gives the independent sourcing share
\begin{equation}
 M_i = 1-\frac{|A_i^{\mathrm{aff}}|}{|A_i|}.
 \label{eq:sc62-independent}
\end{equation}

\paragraph{Geographic breadth of upstream labour.}
\citet{antras2017globalsourcing} describe the geographic scope of firms' international sourcing by counting the countries from which they import inputs. We use the same counting principle for labour, recording the different countries explicitly identified as workplaces in upstream labour relationships. We identify the relationships that supply labour directly or indirectly to the developer and combine their reported work countries into one list. Each country counts once, however many suppliers or tiers mention it.

Starting from the developer, we trace two types of relationship upstream. The first has \texttt{relationship\_type} recorded as \texttt{provides\_labor}. The second has type \texttt{provides\_data} and includes annotation (\texttt{annotation}) in its \texttt{activity} field. Write $j\rightsquigarrow i$ if supplier $j$ can supply labour to developer $i$ directly or through other organisations. The upstream set $U_i$ contains the developer and all its direct and indirect labour suppliers.
\begin{equation}
 U_i=\{i\}\cup\{j\mid j\rightsquigarrow i\}.
 \label{eq:sc62-upstream}
\end{equation}
Let $E^L$ be the set of labour relationships in the network, and let $s(e)$ and $t(e)$ denote the supplier and recipient of relationship $e$. The set $E_i^L$ contains all labour relationships for which both the supplier and the recipient belong to $U_i$.
\[
 E_i^L=\{e\in E^L\mid s(e)\in U_i,\; t(e)\in U_i\}.
\]
For each $e\in E_i^L$, let $C_e$ be the set of countries explicitly named in the \texttt{labor\_geography} field.\footnote{We standardise country names before counting. Broad labels such as Global, Europe, European Union, Eastern Europe, Latin America, South Asia and West Africa do not count as individual countries.} The geographic breadth $B_i$ of developer $i$'s upstream labour network is the number of distinct countries in the union of these sets.
\begin{equation}
 B_i=\left|\bigcup_{e\in E_i^L} C_e\right|.
 \label{eq:sc62-breadth}
\end{equation}

\paragraph{Share of labour branches reporting work only in the home country.}
Figure~\ref{fig:strategy}(a) pools the reported work countries across the upstream network. A foreign country counts once whether it appears in one sourcing channel or in many. Country counts therefore show how many places the labour network reaches, but leave open whether work abroad is confined to a few channels or is widespread across them. We treat each direct labour relationship and the upstream relationships feeding it as one branch and trace the work locations of each branch separately. Among branches reporting at least one work country, $R_i$ is the share for which the only reported country is the developer's headquarters country. The lower this share, the larger the proportion of these channels with work reported abroad.

Let $E_i^{\mathrm{dir}}$ denote the subset of upstream labour relationships in which developer $i$ is the direct recipient.
\[
 E_i^{\mathrm{dir}}=\{e\in E_i^L\mid \text{the recipient of }e\text{ is }i\}.
\]
For each direct relationship $e$, let $s$ be its supplier. We combine the countries $C_e$ reported on that relationship with those reported on the supplier's own upstream labour relationships. In equation~\eqref{eq:sc62-branch}, $\mathcal A_{s\mid i}$ denotes all labour relationships traced upstream from $s$ without passing back through the focal developer $i$. The resulting set of countries for branch $e$ is
\begin{equation}
 S_e=C_e\cup\bigcup_{a\in\mathcal A_{s\mid i}} C_a.
 \label{eq:sc62-branch}
\end{equation}
Let $h_i$ be the country where developer $i$ is headquartered.\footnote{Headquarters and work locations are compared at the country level. SenseTime, headquartered in Hong Kong, China, is assigned to China. Developers with unknown headquarters are shown in grey in Figure~\ref{fig:strategy}.} Dividing the number of branches that report only $h_i$ by the number that report at least one work country gives
\begin{equation}
 R_i=
 \frac{\left|\{e\in E_i^{\mathrm{dir}}\mid S_e=\{h_i\}\}\right|}
      {\left|\{e\in E_i^{\mathrm{dir}}\mid S_e\ne\varnothing\}\right|}.
 \label{eq:sc62-home}
\end{equation}

In Figure~\ref{fig:strategy}(a), major US developers including Google, OpenAI, Meta, Microsoft and NVIDIA cluster at the far right. For each of these developers, independent suppliers account for more than 90\% of direct purchasing relationships with a known deal type. Anthropic lies further left at 76\%. Among the developers in Figure~\ref{fig:strategy}(b), the median independent sourcing share is 91\% for the 16 US developers and 75\% for the nine in mainland China. Thus mainland Chinese developers retain a larger share of direct sourcing within in-house or equity-linked arrangements.

Microsoft, Google, Meta, NVIDIA and OpenAI are also near the top of Figure~\ref{fig:strategy}(a), while mainland Chinese developers cluster near the bottom. The median number of upstream work countries is 18.5 for these 16 US developers and three for the nine in mainland China. In Figure~\ref{fig:strategy}(b), 13 of the 16 US developers lie on the zero line because every one of their labour branches with location data can be traced abroad. For seven of the nine mainland Chinese developers, the records show that on at least half of each developer's branches with location data, all traceable workplaces are in China.

\FloatBarrier

\begin{figure}[!htbp]
\centering
\includegraphics[width=\linewidth,height=.49\textheight,keepaspectratio]{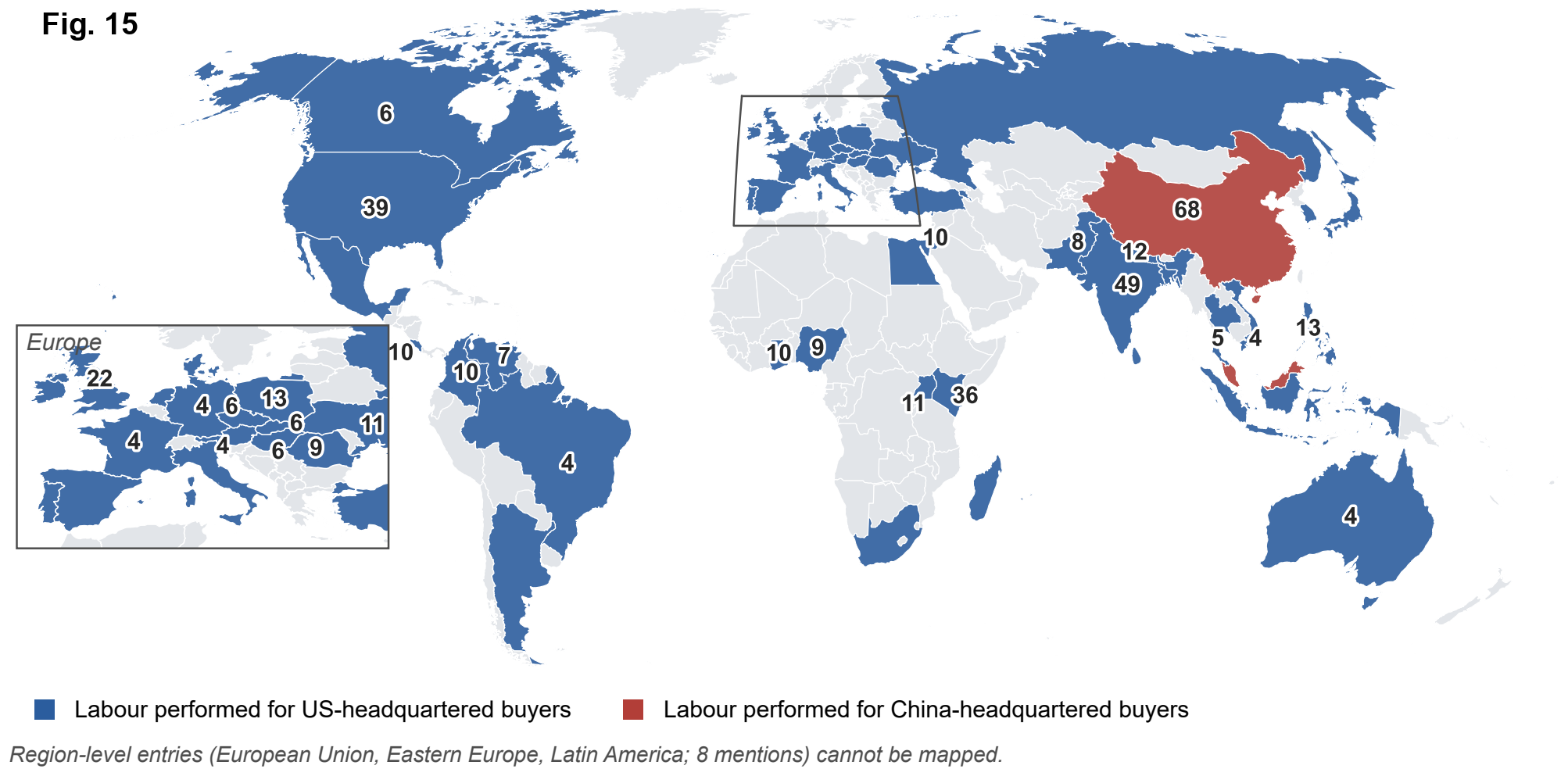}
\caption{Reported work locations in the direct labour relationships of US and mainland Chinese buyers. Each relationship contributes one mention to each country it names. Blue indicates US buyers and red mainland Chinese buyers. Where both groups mention a country, its colour indicates the group with more mentions. Countries mentioned at least four times are labelled. A further eight mentions refer only to regions and cannot be assigned to a country on the map.}
\label{fig:sc62-workplaces}
\end{figure}

To provide a clear illustration of the geographical reach of labour supply for buyers in the US and mainland China, Figure~\ref{fig:sc62-workplaces} counts mentions of each work location across the direct labour relationships of \emph{all} buyers headquartered there. A relationship mentioning a location counts once for that location. The mainland Chinese buyers' records contain 71 location mentions. Of these, 68 refer to China and only three to locations abroad. US buyers' records name 50 countries and three regions. India is mentioned 49 times, more often than the United States itself (39), and Kenya is mentioned 36 times.

\FloatBarrier

The US and mainland Chinese sourcing patterns offer points of reference for developers elsewhere. Ten of Canadian developer Cohere's 13 purchasing relationships with a known deal type are with independent suppliers, and all four branches with location data involve work abroad. This resembles the cross-border market sourcing common among US developers. For Japan's NTT Corporation, all three direct purchasing relationships with a known deal type are in-house or equity-linked, and its only labour branch with a reported location names Japan alone. This more closely resembles the domestic arrangements observed among mainland Chinese developers. Mixed sourcing is common among South Korean developers. Six of the eight source data or labour both from independent suppliers and through in-house or equity-linked organisations. All nine of Samsung Electronics' in-house labour branches involve work abroad, while its two branches through independent suppliers SelectStar and TEXTNET report work only in South Korea.

Taken together, the differences in sourcing arrangements and work locations among US and mainland Chinese developers are consistent with the different community structures in Figure~\ref{fig:communities}. In the United States, firms organise commercial annotation largely through market contracts. Developers can obtain training material in different languages from overseas content providers, as OpenAI did through its agreements with \emph{Le Monde} and Prisa Media for French- and Spanish-language news content \citep{openai2024lemondeprisa}. They can also contract out annotation to specialists that organise teams where labour costs are lower. When several developers buy these inputs on global markets, suppliers of annotation tools, crowdsourcing services and data services can each use their expertise to serve several buyers. This helps explain why multinational communities cluster by function in Figure~\ref{fig:communities}. In China, local government support for establishing annotation bases jointly with companies helps developers organise production domestically. When a developer uses its own platforms and bases to allocate tasks to domestic annotation teams and suppliers, multiple links can converge on that developer, as in the star around Baidu.

Our results for named firms, drawn from the network structure and the associated sourcing and work-location fields reconstructed from public records, agree with the findings of \citet{wu2025} from fieldwork at multiple sites in China (the study used pseudonyms for the sites and some participating firms). They likewise found that Chinese firms more often organise annotation domestically, relying on company-operated bases or long-term local teams, and seldom outsource annotation to other countries in the Global South.

\section{Discussion}\label{sec:discussion}

Sections~\ref{sec:systemic} and~\ref{sec:geo} examined shared dependence among competing developers and the geography of their supply relationships. Developers share suppliers in both the US and Chinese systems, but they organise procurement differently. Developers in mainland China have a higher proportion of in-house or equity-linked sourcing relationships. Many of their traceable labour branches report work only within China. US developers rely more on independent suppliers, and several branches of their labour supply networks extend abroad. These differences shape how regulators can address the risks of shared dependence. We first consider why shared dependence on first-tier suppliers has been difficult to see (Section~\ref{sec:discussion-firsttier}), then examine the industrial strategies that may help explain how the two countries organise supply (Section~\ref{sec:discussion-organization}) and where oversight can begin in each system (Section~\ref{sec:discussion-governance}). Finally, we consider the few cross-border supply relationships connecting the two systems and their long-term implications (Section~\ref{sec:discussion-interface}).

\subsection{Shared dependence in the first tier}\label{sec:discussion-firsttier}

Supply network researchers have long traced supply relationships through successive tiers to uncover shared dependencies. Only after the 2011 earthquake did Toyota discover that several of its first-tier suppliers depended on the same chip supplier further upstream. Despite sourcing from several firms, Toyota remained exposed to a disruption at that one supplier \citep{matsuo2015}, as discussed in Section~\ref{sec:sna}. The term \emph{nexus supplier} describes a firm that can exert considerable influence from a position outside any one buyer's field of view \citep{yan2015}. Empirical studies have also found that buyers' knowledge of their supply networks declines sharply beyond the first tier \citep{choihong2002,scheibe2018}. The lesson from this work is that suppliers on which several firms depend often remain hidden in the deeper tiers. Identifying the risk therefore requires tracing supply further upstream.

In LLM data supply, shared dependence is evident even in the first tier, where it should be easiest to see. To our knowledge, no previous large-scale study at the firm level has identified which important developers share direct suppliers of data or labour. This gap suggests that efforts to make the AI data supply chain visible are still at an early stage. In this emerging industry, supply relationships are documented across many public sources, with no central record to consult. This poses a difficulty for existing methods of digital supply chain surveillance (DSCS). Graph completion requires an existing network, while extracting relationships from text requires knowing in advance which documents to examine. Mapping an entire industry through firm-by-firm interviews is also time-consuming. In the automotive industry, for example, fieldwork by \citet{choihong2002} spanned nearly three years to map the centre-console supply networks for three vehicle models. Timely detection of structural risks such as competing developers' dependence on the same suppliers therefore requires active network discovery of the kind proposed here. Researchers must be able to follow a new lead quickly, identify the trading partners involved and connect supply relationships documented in different sources.

We have considered why this supplier overlap was difficult to detect. Turning to the developers' own purchasing decisions, why do competitors choose the same first-tier suppliers? One possibility is that few suppliers can meet the demands of frontier model development and each developer has only a partial view of its competitors' purchasing arrangements. Even when each developer independently chooses the supplier best suited to its needs, several may choose the same one. Another possibility is that leading developers already know about their shared dependence through market research or other channels. A few suppliers may control a critical data resource or a specialised technology, and one firm may even hold exclusive access to a particular resource. Developers may therefore continue buying from the same supplier to secure these inputs even when they recognise the concentration risk.

\subsection{National strategies behind US and Chinese approaches to data supply}\label{sec:discussion-organization}

Why do annotation tool providers, crowdsourcing platforms and contractors on the US side form cross-border communities around their respective areas of expertise, while some supply communities in mainland China cluster around a single developer and its annotation centres?

The comparison of the US and Chinese annotation industries by \citet{wu2025} offers one explanation. The US government focused its protective investment on chips and computing capacity and largely left data annotation to the market. Developers could therefore engage specialist contractors to assign work to teams overseas. China, in turn, treated data as an area of comparative advantage. Direct government investment and joint management of annotation centres with firms made it easier for developers to organise production in-house or in inland cities. Over time, these arrangements may have shaped the division of labour and the way firms cluster in the supply network today.

Similar patterns appear in other strategic industries. In the US semiconductor industry, a vertical division of labour emerged between fabless chip designers and foundries \citep{langlois1999}. China's wind and solar industries expanded through state-supported manufacturing systems \citep{helveston2019,nahm2021}. These precedents suggest that the sourcing differences observed in Section~\ref{sec:geo} may reflect longer-standing patterns of industrial organisation in the two countries. Large-scale government protection followed once the United States identified semiconductors as a strategic chokepoint \citep{luo2023}. Data annotation has yet to receive the same strategic priority in the United States, which helps explain why the market still plays the leading role in organising it.

\subsection{Regulatory priorities under the two forms of supply organisation}\label{sec:discussion-governance}

Consider the oversight of risks from shared suppliers. If a shared supplier stops delivering, regulators need to know which developers are affected at the same time. If a batch of data is defective, they need to trace where the problem arose and who else received the same batch. Data production takes place inside firms, beyond direct observation by outsiders. Tracing the affected buyers and the destination of the data requires linking supply relationships to production and delivery records.

How supply is organised determines how many steps separate the contractor from the team doing the work. In China, many traceable labour branches report work only within the country. Regulators can follow the work from the developer that organises production to the centre that carries it out. On the US side, procurement is concentrated among a small number of contractors, but the work may be spread across countries through several tiers of subcontracting. To establish where a problem arose, regulatory requirements must reach across borders through those contracts and be put into practice by the teams doing the work.

Where production is organised domestically in a star-shaped community, oversight can begin with the developer at its centre. National authorities could set common requirements for the production records that developers and annotation centres keep. Local regulators could then visit centres in their jurisdictions and check task assignments against delivery records to establish who did the annotation, which version of the guidelines they followed and which tasks were subcontracted to whom. Food safety, industrial safety and environmental protection have long used similar approaches where the quality of an outcome is difficult to observe directly \citep{coglianese2003,ayres1992}. Independent domestic suppliers could likewise be required to pass on these records with the data they deliver. Measures of supplier importance derived from the network could help regulators decide which suppliers to inspect first.

Where work is outsourced internationally, regulators can begin with domestic developers and their main contractors, then follow the branches of their labour supply networks to workplaces abroad. Financial regulators already use indicators to identify systemically important banks \citep{bcbs2013}. For data supply, the supplier overlap score $O_s$ offers a way to identify candidates for similar scrutiny. The 20 suppliers ranked highest by $O_s$ in Section~\ref{sec:systemic} directly supplied 13 of the top 15 developers. Inspecting these suppliers first would allow regulators to examine the channels through which several developers face a common risk.

Finding the domestic annotation provider that signed the contract with the developer, however, tells regulators only who took the order. If the work is subcontracted abroad, regulators must trace the subcontracting chain to the team that did the work before they can verify whether the developer's record-keeping and quality requirements were met. Germany's Supply Chain Due Diligence Act and the EU's 2024 Corporate Sustainability Due Diligence Directive both link contractual assurances to verification in human rights and environmental due diligence \citep{lksg2021,csddd2024}. The supply network gives regulators a place to begin. Contractors serving several developers can be prioritised for spot checks. Where records show that work was subcontracted but do not name the recipient, inspectors can start with the last named contractor, follow its subcontracting records to the team that did the work and check on site whether it followed the agreed requirements.

Other countries can draw on these two approaches to decide whom to regulate and what to inspect, taking account of how firms organise procurement and where the work takes place.

\subsection{Cross-border supply ties between the two systems}\label{sec:discussion-interface}

Few direct commercial supply ties between US and Chinese firms are visible, and the inputs flowing in the two directions differ. Some Chinese developers obtain US models directly for their own model development, while Chinese suppliers primarily provide data and annotation to major US technology firms. If restrictions affect a cross-border input, identifying the first buyers at risk requires knowing whether they are losing access to models or to data and annotation, and whether they can find alternative sources.

These ties have been vulnerable to trade tensions. During the US--China trade war, transaction values for US--China buyer--supplier pairs fell relative to buyers' transactions with other foreign suppliers \citep{fan2024}.

If the few supply channels connecting the two systems narrow further, the data, models and specialist services on which US and Chinese developers draw may grow increasingly different over time. This divergence in supply may eventually be reflected in AI capabilities and in the industrial ecosystems that develop around the models. Whether the two systems diverge further or draw closer again, the network provides a baseline against which future changes in supply can be tracked.

\section{Limitations and Future Work}\label{sec:limitations}

\textbf{Public visibility and gaps in the network.} We reconstructed the supply network from public information, so some relationships and their details may remain undisclosed. The main findings about the overall structure of the network held when we randomly removed links or reversed their direction. A robust overall pattern, however, does not guarantee a complete record of any one firm's purchases. Studies of an individual firm's dependencies, or analyses that combine incompletely reported fields such as deal type and work location, will need to supplement the network with company interviews, field research, industry expertise and commercial or private databases to identify missing ties and check existing records against several sources.

\textbf{Supply relationships and economic dependence.} Public sources rarely disclose transaction values, quantities supplied, the share of a buyer's purchases accounted for by each supplier, or the time and cost of switching suppliers. We can therefore identify developers directly exposed to a disruption at the same supplier, but it is difficult to estimate how long deliveries would be delayed or how large the economic loss would be. A practical way to investigate these effects is to work with firms that can share contract or operational records in confidence. Where detailed records are unavailable, interviews or surveys could ask procurement staff to estimate ranges for each supplier's share of purchases and the time needed to replace it. Linking this information to the supply network would allow researchers to estimate the economic impact of a disruption on different developers.

\textbf{Potential reach and actual spread of contamination.} Our analysis identifies the relationships through which defective data could affect developers and organisations further downstream. Those ties alone cannot establish whether a given batch entered a training run, whether a defect materially affected a model, or whether downstream filtering, evaluation or retraining interrupted its spread. Future work could use evidence of actual dataset use, links between models and their derivatives, and records of how defects were remedied to estimate the probability of transmission along individual relationships. Simulations could then compare how the effects of a supplier disruption, data contamination or a geopolitical shock spread through the network.

\textbf{Critical upstream suppliers and regulatory priorities.} We identified direct suppliers of data and labour shared by multiple developers. Critical suppliers may also lie further upstream. As \citet{yan2015} argue, a supplier can affect a buyer through its position in a multi-tier network even when the two firms do not trade directly. \citet{namdar2024} found that the more often a supplier lies on the shortest supply paths between other firms, the more likely it is to be such a critical node. Future work could trace developers' upstream networks to identify these suppliers. This raises a practical question for regulators. What is the smallest set of organisations they would need to monitor or audit to cover a given share of critical supply paths or systemic risk exposure?

\textbf{Scope, time and network layers.} This study focuses on commercial relationships in LLM data supply. Computing capacity, semiconductors, open-weight model releases and model deployment each involve other supply or distribution relationships. We conducted our search in June 2026, so the network captures the supply structure visible at that point in a rapidly changing industry. Repeated mapping could show which purchasing relationships are newly disclosed, which persist and how developers' shared dependencies change over time. The same framework for rapid network construction could also be used to extend or build networks for computing capacity, semiconductors, model distribution and deployment. Linking these networks to data supply could reveal bottlenecks that become visible only when several stages of production are considered together.

\section{Conclusion}\label{sec:conclusion}

This study reconstructs LLM data-supply relationships scattered across public reporting, corporate disclosure and technical records as a measurable, source-traceable inter-organizational network. After defining the AI supply chain and its data-supply segment through a systematic scoping review, we combine two-sided agentic retrieval with ontology-based extraction, hierarchical attribution, entity resolution and independent source verification. The resulting commercial network contains 1,386 nodes and 1,950 typed supply relations, allowing dependencies otherwise visible only as isolated transactions or from individual-firm perspectives to be analysed as a system.

Two structural findings emerge. First, leading developers share a small core of direct data and labour suppliers. This overlap is greater than expected given how many suppliers each buyer uses and how many customers each supplier serves. In the network observed here, this shared dependence is already present in the direct supply tier rather than only in the deeper tiers emphasized by conventional supply-network research. A disruption at a shared supplier can affect several competing developers at once. If poisoning or shifts in annotation practices introduce defects into training data, those defects may spread further when affected models are reused downstream. Second, community detection without geographic labels identifies supply systems closely aligned with national borders. The United States and China anchor opposite ends of a sourcing spectrum, with one relying more on transnational arm's-length contracting and the other more on domestic in-house or equity-linked sourcing. Observable commercial links between the two systems are relatively limited and carry different kinds of supply in the two directions.

These findings show that systemic risk in AI data supply is shaped jointly by shared dependence and the organization of supply. Shared dependence determines which developers are exposed to the same supply nodes, while organization changes where that exposure is concentrated and how far governance can reach. Linking disclosures across firms reveals common dependencies that individual procurement records can miss. Even developers that buy from several suppliers can remain exposed to the same disruption. Effective oversight therefore requires persistent network-level visibility. The network provides a baseline for measuring supplier concentration, systemic exposure and geopolitical fragmentation. Reapplying the same framework as new evidence becomes available would allow changes in all three to be tracked over time.

\FloatBarrier
\bibliographystyle{apalike}
\bibliography{references}

@article{alber2025,
  doi = {10.1038/s41591-024-03445-1},
  author  = {Alber, Daniel Alexander and others},
  title   = {Medical large language models are vulnerable to data-poisoning attacks},
  journal = {Nature Medicine},
  volume  = {31},
  number  = {2},
  pages   = {618--626},
  year    = {2025}
}

@misc{bommasani2023,
  doi = {10.48550/arXiv.2310.12941},
  author = {Bommasani, Rishi and Klyman, Kevin and Longpre, Shayne and Kapoor, Sayash and Maslej, Nestor and Xiong, Betty and Zhang, Daniel and Liang, Percy},
  title  = {The Foundation Model Transparency Index},
  year   = {2023},
  note   = {arXiv:2310.12941; the October 2023 edition, assessing 10 developers}
}

@article{cina2023,
  doi = {10.1145/3585385},
  author  = {Cin{\`a}, Antonio Emanuele and others},
  title   = {Wild Patterns Reloaded: A Survey of Machine Learning Security against Training Data Poisoning},
  journal = {ACM Computing Surveys},
  volume  = {55},
  number  = {13s},
  pages   = {1--39},
  year    = {2023},
  note    = {Article 294; arXiv:2205.01992}
}

@article{eisenberg2001,
  doi = {10.1287/mnsc.47.2.236.9835},
  author  = {Eisenberg, Larry and Noe, Thomas H.},
  title   = {Systemic Risk in Financial Systems},
  journal = {Management Science},
  volume  = {47},
  number  = {2},
  pages   = {236--249},
  year    = {2001}
}

@inproceedings{gao2023,
  doi = {10.18653/v1/2023.emnlp-main.398},
  author    = {Gao, Tianyu and Yen, Howard and Yu, Jiatong and Chen, Danqi},
  title     = {Enabling Large Language Models to Generate Text with Citations},
  booktitle = {Proceedings of the 2023 Conference on Empirical Methods in Natural Language Processing},
  year      = {2023},
  note      = {arXiv:2305.14627}
}

@article{korinek2025,
  doi = {10.1093/epolic/eiae057},
  author  = {Korinek, Anton and Vipra, Jai},
  title   = {Concentrating Intelligence: Scaling and Market Structure in Artificial Intelligence},
  journal = {Economic Policy},
  volume  = {40},
  number  = {121},
  pages   = {225--256},
  year    = {2025}
}

@misc{laufer2025,
  author = {Laufer, Benjamin and Oderinwale, Hamidah and Kleinberg, Jon},
  title  = {Anatomy of a Machine Learning Ecosystem: 2 Million Models on {Hugging Face}},
  year   = {2025},
  note   = {arXiv:2508.06811}
}

@article{leludec2023,
  doi = {10.1177/20539517231188723},
  author  = {Le Ludec, Cl{\'e}ment and Cornet, Maxime and Casilli, Antonio A.},
  title   = {The Problem with Annotation: Human Labour and Outsourcing between {France} and {Madagascar}},
  journal = {Big Data \& Society},
  volume  = {10},
  number  = {2},
  year    = {2023}
}

@article{farrellnewman2019,
  author  = {Farrell, Henry and Newman, Abraham L.},
  title   = {Weaponized Interdependence: How Global Economic Networks Shape State Coercion},
  journal = {International Security},
  volume  = {44},
  number  = {1},
  pages   = {42--79},
  year    = {2019},
  doi     = {10.1162/isec_a_00351}
}

@article{leichtnewman2008,
  doi = {10.1103/PhysRevLett.100.118703},
  author  = {Leicht, E. A. and Newman, M. E. J.},
  title   = {Community Structure in Directed Networks},
  journal = {Physical Review Letters},
  volume  = {100},
  number  = {11},
  pages   = {118703},
  year    = {2008}
}

@article{traag2019,
  author  = {Traag, V. A. and Waltman, L. and van Eck, N. J.},
  title   = {From {Louvain} to {Leiden}: guaranteeing well-connected communities},
  journal = {Scientific Reports},
  volume  = {9},
  pages   = {5233},
  year    = {2019},
  doi     = {10.1038/s41598-019-41695-z}
}

@article{longpre2024a,
  doi = {10.1038/s42256-024-00878-8},
  author  = {Longpre, Shayne and others},
  title   = {A Large-Scale Audit of Dataset Licensing and Attribution in {AI}},
  journal = {Nature Machine Intelligence},
  volume  = {6},
  pages   = {975--987},
  year    = {2024}
}

@article{miceli2022,
  doi = {10.1145/3555561},
  author  = {Miceli, Milagros and Posada, Julian},
  title   = {The Data-Production Dispositif},
  journal = {Proceedings of the ACM on Human-Computer Interaction},
  volume  = {6},
  number  = {CSCW2},
  year    = {2022},
  note    = {Article 460}
}

@article{muldoon2024,
  doi = {10.1177/20539517241232632},
  author  = {Muldoon, James and Cant, Callum and Wu, Boxi and Graham, Mark},
  title   = {A Typology of Artificial Intelligence Data Work},
  journal = {Big Data \& Society},
  volume  = {11},
  number  = {1},
  year    = {2024}
}

@inproceedings{min2023,
  doi = {10.18653/v1/2023.emnlp-main.741},
  author    = {Min, Sewon and Krishna, Kalpesh and Lyu, Xinxi and Lewis, Mike and Yih, Wen-tau and Koh, Pang Wei and Iyyer, Mohit and Zettlemoyer, Luke and Hajishirzi, Hannaneh},
  title     = {{FActScore}: Fine-grained Atomic Evaluation of Factual Precision in Long Form Text Generation},
  booktitle = {Proceedings of the 2023 Conference on Empirical Methods in Natural Language Processing},
  year      = {2023},
  note      = {arXiv:2305.14251}
}

@article{shumailov2024,
  doi = {10.1038/s41586-024-07566-y},
  author  = {Shumailov, Ilia and Shumaylov, Zakhar and Zhao, Yiren and Papernot, Nicolas and Anderson, Ross and Gal, Yarin},
  title   = {{AI} models collapse when trained on recursively generated data},
  journal = {Nature},
  volume  = {631},
  pages   = {755--759},
  year    = {2024}
}

@inproceedings{wan2023,
  author    = {Wan, Alexander and Wallace, Eric and Shen, Sheng and Klein, Dan},
  title     = {Poisoning Language Models During Instruction Tuning},
  booktitle = {Proceedings of the 40th International Conference on Machine Learning (ICML)},
  series    = {PMLR},
  volume    = {202},
  pages     = {35413--35425},
  year      = {2023}
}

@article{widder2023,
  doi = {10.1177/20539517231177620},
  author  = {Widder, David Gray and Nafus, Dawn},
  title   = {Dislocated Accountabilities in the ``{AI} Supply Chain'': Modularity and Developers' Notions of Responsibility},
  journal = {Big Data \& Society},
  volume  = {10},
  number  = {1},
  year    = {2023}
}

@article{wu2025,
  author  = {Wu, Tongyu and Muldoon, James and Xia, Bingqing},
  title   = {Global Data Empires: Analysing Artificial Intelligence Data Annotation in {China} and the {USA}},
  journal = {Big Data \& Society},
  volume  = {12},
  number  = {2},
  year    = {2025},
  doi     = {10.1177/20539517251340600}
}

@article{yan2015,
  doi = {10.1111/jscm.12070},
  author  = {Yan, Tingting and Choi, Thomas Y. and Kim, Yusoon and Yang, Yang},
  title   = {A Theory of the Nexus Supplier: A Critical Supplier from a Network Perspective},
  journal = {Journal of Supply Chain Management},
  volume  = {51},
  number  = {1},
  pages   = {52--66},
  year    = {2015}
}

@article{wang2024,
  doi     = {10.1145/3708531},
  author  = {Wang, S. and Zhao, Y. and Hou, X. and Wang, H.},
  title   = {Large Language Model Supply Chain: A Research Agenda},
  journal = {ACM Transactions on Software Engineering and Methodology},
  volume  = {34},
  number  = {5},
  pages   = {1--46},
  year    = {2025},
  note    = {arXiv:2404.12736}
}

@inproceedings{cobbe2023,
  doi = {10.1145/3593013.3594073},
  author    = {Cobbe, J. and Veale, M. and Singh, J.},
  title     = {Understanding Accountability in Algorithmic Supply Chains},
  booktitle = {Proceedings of the 2023 ACM Conference on Fairness, Accountability, and Transparency (FAccT)},
  pages     = {1186--1197},
  year      = {2023}
}

@misc{cnbc_split2025,
  author       = {{Reuters}},
  title        = {Google, {Scale} {AI}'s largest customer, plans split after {Meta} deal, sources say},
  year         = {2025},
  note         = {Reuters wire story, 13 June 2025; republished by CNBC, 14 June 2025},
  howpublished = {\url{https://www.cnbc.com/2025/06/14/google-scale-ais-largest-customer-plans-split-after-meta-deal.html}}
}

@misc{techcrunch_openai2025,
  author       = {{TechCrunch}},
  title        = {{OpenAI} drops {Scale} {AI} as a data provider following {Meta} deal},
  year         = {2025},
  note         = {18 June 2025},
  howpublished = {\url{https://techcrunch.com/2025/06/18/openai-drops-scale-ai-as-a-data-provider-following-meta-deal/}}
}

@article{Bri24,
  doi = {10.1080/00207543.2023.2270719},
  author  = {Brintrup, Alexandra and Kosasih, Edward and Schaffer, Philipp and Zheng, Ge and Demirel, Guven and MacCarthy, Bart L.},
  title   = {Digital supply chain surveillance using artificial intelligence: Definitions, opportunities and risks},
  journal = {International Journal of Production Research},
  year    = {2024},
  volume  = {62},
  number  = {13},
  pages   = {4674--4695},
}

@article{Alm25,
  doi = {10.1080/00207543.2025.2575841},
  author  = {AlMahri, Sara and Xu, Liming and Brintrup, Alexandra},
  title   = {Enhancing supply chain visibility with knowledge graphs and large language models},
  journal = {International Journal of Production Research},
  year    = {2026},
  volume  = {64},
  number  = {6},
  pages   = {2178--2209},
}

@article{ZB25,
  doi = {10.1080/00207543.2025.2543964},
  author  = {Zheng, Ge and Brintrup, Alexandra},
  title   = {Enhancing supply chain visibility with generative {AI}: An exploratory case study on relationship prediction in knowledge graphs},
  journal = {International Journal of Production Research},
  year    = {2025},
  pages   = {1--23},
  note    = {Published online},
}

@article{KB22,
  doi = {10.1080/00207543.2021.1956697},
  author  = {Kosasih, Edward Elson and Brintrup, Alexandra},
  title   = {A machine learning approach for predicting hidden links in supply chain with graph neural networks},
  journal = {International Journal of Production Research},
  year    = {2022},
  volume  = {60},
  number  = {17},
  pages   = {5380--5393},
}

@article{KB25,
  doi = {10.1080/00207543.2024.2399713},
  author  = {Kosasih, Edward Elson and Brintrup, Alexandra},
  title   = {Towards trustworthy {AI} for link prediction in supply chain knowledge graph: A neurosymbolic reasoning approach},
  journal = {International Journal of Production Research},
  year    = {2025},
  volume  = {63},
  number  = {6},
  pages   = {2268--2290},
}

@article{Kos22,
  doi = {10.1080/00207543.2022.2100841},
  author  = {Kosasih, Edward Elson and Margaroli, Fabrizio and Gelli, Simone and Aziz, Ajmal and Wildgoose, Nick and Brintrup, Alexandra},
  title   = {Towards knowledge graph reasoning for supply chain risk management using graph neural networks},
  journal = {International Journal of Production Research},
  year    = {2024},
  volume  = {62},
  number  = {15},
  pages   = {5596--5612},
}

@article{Kos24,
  doi = {10.1080/00207543.2023.2281663},
  author  = {Kosasih, Edward Elson and Papadakis, Emmanuel and Baryannis, George and Brintrup, Alexandra},
  title   = {A review of explainable artificial intelligence in supply chain management using neurosymbolic approaches},
  journal = {International Journal of Production Research},
  year    = {2024},
  volume  = {62},
  number  = {4},
  pages   = {1510--1540},
}

@article{Wic20,
  doi = {10.1080/00207543.2020.1720925},
  author  = {Wichmann, Pascal and Brintrup, Alexandra and Baker, Simon and Woodall, Philip and McFarlane, Duncan},
  title   = {Extracting supply chain maps from news articles using deep neural networks},
  journal = {International Journal of Production Research},
  year    = {2020},
  volume  = {58},
  number  = {17},
  pages   = {5320--5336},
}

@article{Jan25,
  doi = {10.1080/00207543.2025.2604311},
  author  = {Jannelli, Valeria and Schoepf, Stefan and Bickel, Matthias and Netland, Torbj{\o}rn and Brintrup, Alexandra},
  title   = {Agentic {LLMs} in the supply chain: Towards autonomous multi-agent consensus-seeking},
  journal = {International Journal of Production Research},
  year    = {2025},
  pages   = {1--31},
  note    = {Published online},
}

@article{Xu24,
  doi = {10.1016/j.ifacol.2024.09.200},
  author    = {Xu, Liming and Almahri, Sara and Mak, Stephen and Brintrup, Alexandra},
  title     = {Multi-agent systems and foundation models enable autonomous supply chains: Opportunities and challenges},
  journal   = {IFAC-PapersOnLine},
  year      = {2024},
  volume    = {58},
  number    = {19},
  pages     = {795--800},
}

@unpublished{Lon26,
  author = {Long, Yunbo and Zhao, Haolang and Zheng, Ge and Brintrup, Alexandra},
  title  = {Helicase: Uncertainty-guided supply chain knowledge graph construction with autonomous multi-agent {LLMs}},
  year   = {2026},
  note   = {Under review; arXiv:2605.26835},
}

@unpublished{Zho26,
  author = {Zhao, Haolang and Long, Yunbo and Beckenbauer, Lukas and Brintrup, Alexandra},
  title  = {{VeriTrace}: Evolving mental models for deep research agents},
  year   = {2026},
  note   = {Under review; arXiv:2605.26081},
}

@article{fmcompetition,
  doi = {10.1080/17441056.2026.2641378},
  author  = {Manganelli, Antonio},
  title   = {Foundation models and generative {AI} applications: what competitive concerns?},
  journal = {European Competition Journal},
  year    = {2026},
  volume  = {22},
  number  = {1},
  pages   = {264--288},
}

@article{openfeedback,
  doi = {10.1038/s42256-025-01038-2},
  author  = {Don-Yehiya, Shachar and Burtenshaw, Ben and Fernandez Astudillo, Ramon and Osborne, Cailean and Jaiswal, Mimansa and Kuo, Tzu-Sheng and Zhao, Wenting and Shenfeld, Idan and Peng, Andi and Yurochkin, Mikhail and Kasirzadeh, Atoosa and Huang, Yangsibo and Hashimoto, Tatsunori and Jernite, Yacine and Vila-Suero, Daniel and Abend, Omri and Ding, Jennifer and Hooker, Sara and Kirk, Hannah Rose and Choshen, Leshem},
  title   = {The future of open human feedback},
  journal = {Nature Machine Intelligence},
  year    = {2025},
  volume  = {7},
  number  = {6},
  pages   = {825--835},
}

@article{brintrup2017,
  doi     = {10.1109/JSYST.2015.2425137},
  author  = {Brintrup, Alexandra and Wang, Yu and Tiwari, Ashutosh},
  title   = {Supply Networks as Complex Systems: A Network-Science-Based Characterization},
  journal = {IEEE Systems Journal},
  volume  = {11},
  number  = {4},
  pages   = {2170--2181},
  year    = {2017}
}

@article{choi2001, title={Supply networks and complex adaptive systems: control versus emergence}, volume={19}, ISSN={1873-1317}, url={http://dx.doi.org/10.1016/S0272-6963(00)00068-1}, DOI={10.1016/s0272-6963(00)00068-1}, number={3}, journal={Journal of Operations Management}, publisher={Wiley}, author={Choi, Thomas Y and Dooley, Kevin J and Rungtusanatham, Manus}, year={2001}, month=Mar, pages={351--366} }

@article{choihong2002, title={Unveiling the structure of supply networks: case studies in {Honda}, {Acura}, and {DaimlerChrysler}}, volume={20}, ISSN={1873-1317}, url={http://dx.doi.org/10.1016/S0272-6963(02)00025-6}, DOI={10.1016/s0272-6963(02)00025-6}, number={5}, journal={Journal of Operations Management}, publisher={Wiley}, author={Choi, Thomas Y and Hong, Yunsook}, year={2002}, month=Apr, pages={469--493} }

@article{kim2011, title={Structural investigation of supply networks: A social network analysis approach}, volume={29}, ISSN={1873-1317}, url={http://dx.doi.org/10.1016/j.jom.2010.11.001}, DOI={10.1016/j.jom.2010.11.001}, number={3}, journal={Journal of Operations Management}, publisher={Wiley}, author={Kim, Yusoon and Choi, Thomas Y. and Yan, Tingting and Dooley, Kevin}, year={2011}, month=Nov, pages={194--211} }

@article{brintrupledwoch2018, title={Supply network science: Emergence of a new perspective on a classical field}, volume={28}, ISSN={1089-7682}, url={http://dx.doi.org/10.1063/1.5010766}, DOI={10.1063/1.5010766}, number={3}, journal={Chaos: An Interdisciplinary Journal of Nonlinear Science}, publisher={AIP Publishing}, author={Brintrup, Alexandra and Ledwoch, Anna}, year={2018}, month=Mar }

@article{maslov2002, title={Specificity and stability in topology of protein networks}, volume={296}, ISSN={1095-9203}, url={http://dx.doi.org/10.1126/science.1065103}, DOI={10.1126/science.1065103}, number={5569}, journal={Science}, publisher={American Association for the Advancement of Science}, author={Maslov, Sergei and Sneppen, Kim}, year={2002}, month=May, pages={910--913} }

@article{craighead2007, title={The Severity of Supply Chain Disruptions: Design Characteristics and Mitigation Capabilities}, volume={38}, ISSN={1540-5915}, url={http://dx.doi.org/10.1111/j.1540-5915.2007.00151.x}, DOI={10.1111/j.1540-5915.2007.00151.x}, number={1}, journal={Decision Sciences}, publisher={Wiley}, author={Craighead, Christopher W. and Blackhurst, Jennifer and Rungtusanatham, M. Johnny and Handfield, Robert B.}, year={2007}, month=Feb, pages={131--156} }

@article{kimchen2015, title={Supply network disruption and resilience: A network structural perspective}, volume={33-34}, ISSN={1873-1317}, url={http://dx.doi.org/10.1016/j.jom.2014.10.006}, DOI={10.1016/j.jom.2014.10.006}, number={1}, journal={Journal of Operations Management}, publisher={Wiley}, author={Kim, Yusoon and Chen, Yi-Su and Linderman, Kevin}, year={2015}, month=Oct, pages={43--59} }

@article{ang2017, title={Disruption Risk and Optimal Sourcing in Multitier Supply Networks}, volume={63}, ISSN={1526-5501}, url={http://dx.doi.org/10.1287/mnsc.2016.2471}, DOI={10.1287/mnsc.2016.2471}, number={8}, journal={Management Science}, publisher={Institute for Operations Research and the Management Sciences (INFORMS)}, author={Ang, Erjie and Iancu, Dan A. and Swinney, Robert}, year={2017}, month=Aug, pages={2397--2419} }

@article{namdar2024, title={Cascading disruptions: Impact of modularity and nexus supplier predictions}, volume={60}, ISSN={1745-493X}, url={http://dx.doi.org/10.1111/jscm.12326}, DOI={10.1111/jscm.12326}, number={3}, journal={Journal of Supply Chain Management}, publisher={Wiley}, author={Namdar, Jafar and Blackhurst, Jennifer and Zhao, Kang and Song, Suyong}, year={2024}, month=jun, pages={18--38} }

@article{ivanov2014, title={The Ripple effect in supply chains: trade-off `efficiency-flexibility-resilience' in disruption management}, volume={52}, ISSN={1366-588X}, url={http://dx.doi.org/10.1080/00207543.2013.858836}, DOI={10.1080/00207543.2013.858836}, number={7}, journal={International Journal of Production Research}, publisher={Informa UK Limited}, author={Ivanov, Dmitry and Sokolov, Boris and Dolgui, Alexandre}, year={2014}, month=Nov, pages={2154--2172} }

@article{dolgui2018, title={Ripple effect in the supply chain: an analysis and recent literature}, volume={56}, ISSN={1366-588X}, url={http://dx.doi.org/10.1080/00207543.2017.1387680}, DOI={10.1080/00207543.2017.1387680}, number={1-2}, journal={International Journal of Production Research}, publisher={Informa UK Limited}, author={Dolgui, Alexandre and Ivanov, Dmitry and Sokolov, Boris}, year={2018}, month=Oct, pages={414--430} }

@article{scheibe2018, title={Supply chain disruption propagation: a systemic risk and normal accident theory perspective}, volume={56}, ISSN={1366-588X}, url={http://dx.doi.org/10.1080/00207543.2017.1355123}, DOI={10.1080/00207543.2017.1355123}, number={1-2}, journal={International Journal of Production Research}, publisher={Informa UK Limited}, author={Scheibe, Kevin P. and Blackhurst, Jennifer}, year={2018}, month=jul, pages={43--59} }

@article{acemoglu2012, title={The Network Origins of Aggregate Fluctuations}, author={Acemoglu, Daron and Carvalho, Vasco M. and Ozdaglar, Asuman and Tahbaz-Salehi, Alireza}, volume={80}, ISSN={0012-9682}, url={http://dx.doi.org/10.3982/ECTA9623}, DOI={10.3982/ecta9623}, number={5}, journal={Econometrica}, publisher={The Econometric Society}, year={2012}, pages={1977--2016} }

@article{barrot2016, title={Input Specificity and the Propagation of Idiosyncratic Shocks in Production Networks}, volume={131}, ISSN={1531-4650}, url={http://dx.doi.org/10.1093/qje/qjw018}, DOI={10.1093/qje/qjw018}, number={3}, journal={The Quarterly Journal of Economics}, publisher={Oxford University Press (OUP)}, author={Barrot, Jean-No{\"e}l and Sauvagnat, Julien}, year={2016}, month=May, pages={1543--1592} }

@article{carvalho2021, title={Supply Chain Disruptions: Evidence from the Great East {Japan} Earthquake}, volume={136}, ISSN={1531-4650}, url={http://dx.doi.org/10.1093/qje/qjaa044}, DOI={10.1093/qje/qjaa044}, number={2}, journal={The Quarterly Journal of Economics}, publisher={Oxford University Press (OUP)}, author={Carvalho, Vasco M and Nirei, Makoto and Saito, Yukiko U and Tahbaz-Salehi, Alireza}, year={2021}, month=Dec, pages={1255--1321} }

@article{inoue2019, title={Firm-level propagation of shocks through supply-chain networks}, volume={2}, ISSN={2398-9629}, url={http://dx.doi.org/10.1038/s41893-019-0351-x}, DOI={10.1038/s41893-019-0351-x}, number={9}, journal={Nature Sustainability}, publisher={Springer Science and Business Media LLC}, author={Inoue, Hiroyasu and Todo, Yasuyuki}, year={2019}, month=Aug, pages={841--847} }

@article{diem2022, title={Quantifying firm-level economic systemic risk from nation-wide supply networks}, volume={12}, ISSN={2045-2322}, url={http://dx.doi.org/10.1038/s41598-022-11522-z}, DOI={10.1038/s41598-022-11522-z}, number={1}, journal={Scientific Reports}, publisher={Springer Science and Business Media LLC}, author={Diem, Christian and Borsos, Andr{\'a}s and Reisch, Tobias and Kert{\'e}sz, J{\'a}nos and Thurner, Stefan}, year={2022}, month=May }

@article{pichler2023, title={Building an alliance to map global supply networks}, volume={382}, ISSN={1095-9203}, url={http://dx.doi.org/10.1126/science.adi7521}, DOI={10.1126/science.adi7521}, number={6668}, journal={Science}, publisher={American Association for the Advancement of Science (AAAS)}, author={Pichler, Anton and Diem, Christian and Brintrup, Alexandra and Lafond, Fran{\c c}ois and Magerman, Glenn and Buiten, Gert and Choi, Thomas Y. and Carvalho, Vasco M. and Farmer, J. Doyne and Thurner, Stefan}, year={2023}, month=Oct, pages={270--272} }

@article{fan2022, title={Impact of the U.S.--{China} trade war on the operating performance of U.S. firms: The role of outsourcing and supply base complexity}, volume={68}, ISSN={1873-1317}, url={http://dx.doi.org/10.1002/joom.1225}, DOI={10.1002/joom.1225}, number={8}, journal={Journal of Operations Management}, publisher={Wiley}, author={Fan, Di and Zhou, Yi and Yeung, Andy C. L. and Lo, Chris K. Y. and Tang, Christopher}, year={2022}, month=Oct, pages={928--962} }

@article{fan2024, title={Locking in overseas buyers amid geopolitical conflicts}, volume={70}, ISSN={1873-1317}, url={http://dx.doi.org/10.1002/joom.1316}, DOI={10.1002/joom.1316}, journal={Journal of Operations Management}, publisher={Wiley}, author={Fan, Di and Ma, Pengcheng and Cui, Lin and Yiu, Daphne W.}, year={2024}, pages={756--792} }

@article{chakraborty2020, title={Testing ``efficient supply chain propositions'' using topological characterization of the global supply chain network}, volume={15}, ISSN={1932-6203}, url={http://dx.doi.org/10.1371/journal.pone.0239669}, DOI={10.1371/journal.pone.0239669}, number={10}, journal={PLOS ONE}, publisher={Public Library of Science (PLoS)}, author={Chakraborty, Abhijit and Ikeda, Yuichi}, editor={Cherifi, Hocine}, year={2020}, month=Oct, pages={e0239669} }

@article{chakraborty2024, title={Inequality in economic shock exposures across the global firm-level supply network}, volume={15}, ISSN={2041-1723}, url={http://dx.doi.org/10.1038/s41467-024-46126-w}, DOI={10.1038/s41467-024-46126-w}, number={1}, journal={Nature Communications}, publisher={Springer Science and Business Media LLC}, author={Chakraborty, Abhijit and Reisch, Tobias and Diem, Christian and Astudillo-Est{\'e}vez, Pablo and Thurner, Stefan}, year={2024}, month=Apr }

@article{Bro22, title={Supply Chain Link Prediction on Uncertain Knowledge Graph}, volume={24}, ISSN={1931-0153}, url={http://dx.doi.org/10.1145/3575637.3575655}, DOI={10.1145/3575637.3575655}, number={2}, journal={ACM SIGKDD Explorations Newsletter}, publisher={Association for Computing Machinery (ACM)}, author={Brockmann, Nils and Elson Kosasih, Edward and Brintrup, Alexandra}, year={2022}, month=Nov, pages={124--130} }

@inproceedings{hacker2023, series={FAccT '23}, title={Regulating {ChatGPT} and other Large Generative {AI} Models}, url={http://dx.doi.org/10.1145/3593013.3594067}, DOI={10.1145/3593013.3594067}, booktitle={2023 ACM Conference on Fairness Accountability and Transparency}, publisher={ACM}, author={Hacker, Philipp and Engel, Andreas and Mauer, Marco}, year={2023}, month=jun, pages={1112--1123}, collection={FAccT '23} }

@article{tubaro2020, title={The trainer, the verifier, the imitator: Three ways in which human platform workers support artificial intelligence}, volume={7}, ISSN={2053-9517}, url={http://dx.doi.org/10.1177/2053951720919776}, DOI={10.1177/2053951720919776}, number={1}, journal={Big Data \& Society}, publisher={SAGE Publications}, author={Tubaro, Paola and Casilli, Antonio A and Coville, Marion}, year={2020}, month=Jan, pages={205395172091977} }

@inproceedings{lee2024, series={CSLAW '24}, title={Talkin' 'Bout {AI} Generation: Copyright and the Generative-{AI} Supply Chain (The Short Version)}, url={http://dx.doi.org/10.1145/3614407.3643696}, DOI={10.1145/3614407.3643696}, booktitle={Proceedings of the Symposium on Computer Science and Law}, publisher={ACM}, author={Lee, Katherine and Cooper, A. Feder and Grimmelmann, James}, year={2024}, month=Mar, pages={48--63}, collection={CSLAW '24} }

@article{oneearth, title={Artificial intelligence and the climate emergency: Opportunities, challenges, and recommendations}, volume={4}, ISSN={2590-3322}, url={http://dx.doi.org/10.1016/j.oneear.2021.05.018}, DOI={10.1016/j.oneear.2021.05.018}, number={6}, journal={One Earth}, publisher={Elsevier BV}, author={Taddeo, Mariarosaria and Tsamados, Andreas and Cowls, Josh and Floridi, Luciano}, year={2021}, month=jun, pages={776--779} }

@inproceedings{hugginggraph, series={CIKM '25}, title={{HuggingGraph}: Understanding the Supply Chain of {LLM} Ecosystem}, url={http://dx.doi.org/10.1145/3746252.3761510}, DOI={10.1145/3746252.3761510}, booktitle={Proceedings of the 34th ACM International Conference on Information and Knowledge Management}, publisher={ACM}, author={Rahman, Mohammad Shahedur and Gao, Peng and Ji, Yuede}, year={2025}, month=Nov, pages={5997--6005}, collection={CIKM '25} }

@article{aicommunity, title={The {AI} community building the future? A quantitative analysis of development activity on {Hugging Face} Hub}, volume={7}, ISSN={2432-2725}, url={http://dx.doi.org/10.1007/s42001-024-00300-8}, DOI={10.1007/s42001-024-00300-8}, number={2}, journal={Journal of Computational Social Science}, publisher={Springer Science and Business Media LLC}, author={Osborne, Cailean and Ding, Jennifer and Kirk, Hannah Rose}, year={2024}, month=jun, pages={2067--2105} }

@inproceedings{trustdyn, series={CHI '25}, title={Unpacking Trust Dynamics in the {LLM} Supply Chain: An Empirical Exploration to Foster Trustworthy {LLM} Production \& Use}, url={http://dx.doi.org/10.1145/3706598.3713787}, DOI={10.1145/3706598.3713787}, booktitle={Proceedings of the 2025 CHI Conference on Human Factors in Computing Systems}, publisher={ACM}, author={Balayn, Agathe and Yurrita, Mireia and Rancourt, Fanny and Casati, Fabio and Gadiraju, Ujwal}, year={2025}, month=Apr, pages={1--20}, collection={CHI '25} }

@article{hiddenlabor, title={Hidden Labor in {Chinese}-Contracted {AI} Training: Data Annotation Workers in Cross-Border Outsourcing Networks}, ISSN={2059-4372}, url={http://dx.doi.org/10.1177/20594364261469825}, DOI={10.1177/20594364261469825}, journal={Global Media and China}, publisher={SAGE Publications}, author={Yousefi, Mahdi}, year={2026}, month=jul }

@article{positionality2025, title={How Data Workers Shape Datasets: The Role of Positionality in Data Collection and Annotation for Computer Vision}, volume={9}, ISSN={2573-0142}, url={http://dx.doi.org/10.1145/3757481}, DOI={10.1145/3757481}, number={7}, journal={Proceedings of the ACM on Human-Computer Interaction}, publisher={Association for Computing Machinery (ACM)}, author={Scheuerman, Morgan Klaus and Woodruff, Allison and Brubaker, Jed R.}, year={2025}, month=Oct, pages={1--42} }

@article{sccapitalism, title={The supply chain capitalism of {AI}: a call to (re)think algorithmic harms and resistance through environmental lens}, volume={28}, ISSN={1468-4462}, url={http://dx.doi.org/10.1080/1369118x.2024.2420021}, DOI={10.1080/1369118x.2024.2420021}, number={12}, journal={Information, Communication \& Society}, publisher={Informa UK Limited}, author={Valdivia, Ana}, year={2025}, pages={2118--2134} }

@article{gregory2021, title={The Role of Artificial Intelligence and Data Network Effects for Creating User Value}, volume={46}, ISSN={1930-3807}, url={http://dx.doi.org/10.5465/amr.2019.0178}, DOI={10.5465/amr.2019.0178}, number={3}, journal={Academy of Management Review}, publisher={Academy of Management}, author={Gregory, Robert Wayne and Henfridsson, Ola and Kaganer, Evgeny and Kyriakou, Harris}, year={2021}, month=jul, pages={534--551} }

@article{redteam, title={Red-Teaming for Generative {AI}: Silver Bullet or Security Theater?}, volume={7}, ISSN={3065-8365}, url={http://dx.doi.org/10.1609/aies.v7i1.31647}, DOI={10.1609/aies.v7i1.31647}, journal={Proceedings of the AAAI/ACM Conference on AI, Ethics, and Society}, publisher={Association for the Advancement of Artificial Intelligence (AAAI)}, author={Feffer, Michael and Sinha, Anusha and Deng, Wesley H. and Lipton, Zachary C. and Heidari, Hoda}, year={2024}, month=Oct, pages={421--437} }

@inproceedings{malhug, series={ASE '24}, title={Models Are Codes: Towards Measuring Malicious Code Poisoning Attacks on Pre-trained Model Hubs}, url={http://dx.doi.org/10.1145/3691620.3695271}, DOI={10.1145/3691620.3695271}, booktitle={Proceedings of the 39th IEEE/ACM International Conference on Automated Software Engineering}, publisher={ACM}, author={Zhao, Jian and Wang, Shenao and Zhao, Yanjie and Hou, Xinyi and Wang, Kailong and Gao, Peiming and Zhang, Yuanchao and Wei, Chen and Wang, Haoyu}, year={2024}, month=Oct, pages={2087--2098}, collection={ASE '24} }

@inproceedings{outofcontext, series={CHI '23}, title={Out of Context: Investigating the Bias and Fairness Concerns of ``Artificial Intelligence as a Service''}, url={http://dx.doi.org/10.1145/3544548.3581463}, DOI={10.1145/3544548.3581463}, booktitle={Proceedings of the 2023 CHI Conference on Human Factors in Computing Systems}, publisher={ACM}, author={Lewicki, Kornel and Lee, Michelle Seng Ah and Cobbe, Jennifer and Singh, Jatinder}, year={2023}, month=Apr, pages={1--17}, collection={CHI '23} }

@inproceedings{datacascades, series={CHI '21}, title={``Everyone wants to do the model work, not the data work'': Data Cascades in High-Stakes {AI}}, url={http://dx.doi.org/10.1145/3411764.3445518}, DOI={10.1145/3411764.3445518}, booktitle={Proceedings of the 2021 CHI Conference on Human Factors in Computing Systems}, publisher={ACM}, author={Sambasivan, Nithya and Kapania, Shivani and Highfill, Hannah and Akrong, Diana and Paritosh, Praveen and Aroyo, Lora M}, year={2021}, month=May, pages={1--15}, collection={CHI '21} }

@article{mentzer2001, title={DEFINING SUPPLY CHAIN MANAGEMENT}, volume={22}, ISSN={2158-1592}, url={http://dx.doi.org/10.1002/j.2158-1592.2001.tb00001.x}, DOI={10.1002/j.2158-1592.2001.tb00001.x}, number={2}, journal={Journal of Business Logistics}, publisher={Wiley}, author={Mentzer, John T. and DeWitt, William and Keebler, James S. and Min, Soonhong and Nix, Nancy W. and Smith, Carlo D. and Zacharia, Zach G.}, year={2001}, month=sep, pages={1--25} }

@inbook{newspartner, title={Entangled Sustainabilities: News Media Partnerships and Generative {AI} Market Power}, ISBN={9783032097484}, ISSN={2948-2380}, url={http://dx.doi.org/10.1007/978-3-032-09748-4_11}, DOI={10.1007/978-3-032-09748-4_11}, booktitle={AI Infrastructures and Sustainability}, publisher={Springer Nature Switzerland}, author={Mollen, Anne}, year={2026}, pages={235--257} }

@techreport{wtr2025,
  author      = {{World Trade Organization}},
  title       = {World Trade Report 2025},
  institution = {World Trade Organization},
  year        = {2025},
}

@article{tricco2018,
  author  = {Tricco, Andrea C. and Lillie, Erin and Zarin, Wasifa and O'Brien, Kelly K. and Colquhoun, Heather and Levac, Danielle and Moher, David and Peters, Micah D. J. and Horsley, Tanya and Weeks, Laura and Hempel, Susanne and others},
  title   = {{PRISMA} extension for scoping reviews ({PRISMA-ScR}): checklist and explanation},
  journal = {Annals of Internal Medicine},
  volume  = {169},
  number  = {7},
  pages   = {467--473},
  year    = {2018},
  doi     = {10.7326/M18-0850}
}

@article{page2021,
  author  = {Page, Matthew J. and McKenzie, Joanne E. and Bossuyt, Patrick M. and Boutron, Isabelle and Hoffmann, Tammy C. and Mulrow, Cynthia D. and Shamseer, Larissa and Tetzlaff, Jennifer M. and Akl, Elie A. and Brennan, Sue E. and others},
  title   = {The {PRISMA} 2020 statement: an updated guideline for reporting systematic reviews},
  journal = {BMJ},
  volume  = {372},
  pages   = {n71},
  year    = {2021},
  doi     = {10.1136/bmj.n71}
}

@article{fu2025, title={In-context Clustering-based Entity Resolution with Large Language Models: A Design Space Exploration}, author={Fu, Jiajie and Tang, Haitong and Khan, Arijit and Mehrotra, Sharad and Ke, Xiangyu and Gao, Yunjun}, journal={Proceedings of the ACM on Management of Data}, volume={3}, number={4}, pages={1--28}, year={2025}, publisher={ACM}, DOI={10.1145/3749170} }

@article{christophides2021, title={An Overview of End-to-End Entity Resolution for Big Data}, author={Christophides, Vassilis and Efthymiou, Vasilis and Palpanas, Themis and Papadakis, George and Stefanidis, Kostas}, journal={ACM Computing Surveys}, volume={53}, number={6}, pages={1--42}, year={2021}, publisher={ACM}, DOI={10.1145/3418896} }

@inproceedings{ouyang2022, title={Training language models to follow instructions with human feedback}, author={Ouyang, Long and Wu, Jeff and Jiang, Xu and Almeida, Diogo and Wainwright, Carroll L. and Mishkin, Pamela and Zhang, Chong and Agarwal, Sandhini and Slama, Katarina and Ray, Alex and others}, booktitle={Advances in Neural Information Processing Systems}, volume={35}, pages={27730--27744}, year={2022} }

@inproceedings{tang2024minicheck,
  doi = {10.18653/v1/2024.emnlp-main.499}, title={{MiniCheck}: Efficient Fact-Checking of {LLMs} on Grounding Documents}, author={Tang, Liyan and Laban, Philippe and Durrett, Greg}, booktitle={Proceedings of the 2024 Conference on Empirical Methods in Natural Language Processing}, year={2024}, publisher={Association for Computational Linguistics}, url={https://aclanthology.org/2024.emnlp-main.499} }

@article{adam2025traceable, title={Traceable {LLM}-based validation of statements in knowledge graphs}, author={Adam, Daniel and Kliegr, Tom\'a\v{s}}, journal={Information Processing \& Management}, volume={62}, number={4}, pages={104128}, year={2025}, publisher={Elsevier}, DOI={10.1016/j.ipm.2025.104128} }

@article{barabasi1999, title={Emergence of Scaling in Random Networks}, volume={286}, url={http://dx.doi.org/10.1126/science.286.5439.509}, DOI={10.1126/science.286.5439.509}, number={5439}, journal={Science}, publisher={American Association for the Advancement of Science (AAAS)}, author={Barab\'{a}si, Albert-L\'{a}szl\'{o} and Albert, R\'{e}ka}, year={1999}, month=Oct, pages={509--512} }

@article{clauset2009, title={Power-Law Distributions in Empirical Data}, volume={51}, url={http://dx.doi.org/10.1137/070710111}, DOI={10.1137/070710111}, number={4}, journal={SIAM Review}, publisher={Society for Industrial and Applied Mathematics (SIAM)}, author={Clauset, Aaron and Shalizi, Cosma Rohilla and Newman, M. E. J.}, year={2009}, month=Nov, pages={661--703} }

@article{bommasani2024fmti,
  author  = {Bommasani, Rishi and Klyman, Kevin and Kapoor, Sayash and Longpre, Shayne and Xiong, Betty and Maslej, Nestor and Liang, Percy},
  title   = {The 2024 Foundation Model Transparency Index},
  journal = {Transactions on Machine Learning Research},
  volume  = {2025},
  year    = {2025},
  issn    = {2835-8856},
  url     = {https://openreview.net/forum?id=38cwP8xVxD},
  note    = {arXiv:2407.12929; assesses 14 developers, six months after the 2023 edition}
}

@article{muldoon2023,
  doi = {10.1007/s13347-023-00687-8},
  author  = {Muldoon, James and Wu, Boxi A.},
  title   = {Artificial Intelligence in the Colonial Matrix of Power},
  journal = {Philosophy \& Technology},
  volume  = {36},
  number  = {4},
  year    = {2023}
}

@article{hopkins2025,
  doi = {10.1609/aies.v8i2.36628},
  author  = {Hopkins, Aspen and Cen, Sarah H. and Struckman, Isabella and Ilyas, Andrew and Videgaray, Luis and Madry, Aleksander},
  title   = {{AI} Supply Chains: An Emerging Ecosystem of {AI} Actors, Products, and Services},
  journal = {Proceedings of the AAAI/ACM Conference on AI, Ethics, and Society},
  volume  = {8},
  number  = {2},
  pages   = {1266--1277},
  year    = {2025}
}

@misc{epochmodels,
  author       = {{Epoch AI}},
  title        = {Data on {AI} Models},
  year         = {2026},
  howpublished = {\url{https://epoch.ai/data/ai-models}},
  note         = {Online resource; snapshot of 1 August 2026}
}

@techreport{everest2024,
  author      = {{Everest Group}},
  title       = {Data Annotation and Labeling ({DAL}) Solutions for {AI}/{ML} {PEAK} {Matrix} Assessment 2024},
  institution = {Everest Group},
  number      = {EGR-2024-71-R-6348},
  month       = feb,
  year        = {2024},
  note        = {Analysts: Vishal Gupta, Arpit Mehra, Naga Koundinya and Ravi Varun}
}

@misc{fmf2026,
  author       = {{Frontier Model Forum}},
  title        = {Membership},
  year         = {2026},
  howpublished = {\url{https://www.frontiermodelforum.org/membership/}},
  note         = {Accessed 13 August 2026}
}

@misc{priem2022,
  doi = {10.48550/arXiv.2205.01833},
  author = {Priem, Jason and Piwowar, Heather and Orr, Richard},
  title  = {{OpenAlex}: A fully-open index of scholarly works, authors, venues, institutions, and concepts},
  year   = {2022},
  note   = {arXiv:2205.01833}
}

@misc{lksg2021,
  author = {{Deutscher Bundestag}},
  title = {Gesetz {\"u}ber die unternehmerischen Sorgfaltspflichten zur Vermeidung von Menschenrechtsverletzungen in Lieferketten (Lieferkettensorgfaltspflichtengesetz)},
  year = {2021},
  howpublished = {\url{https://www.gesetze-im-internet.de/lksg/BJNR295910021.html}},
  note = {BGBl.\ I S.\ 2959; in force 1 January 2023}
}

@misc{csddd2024,
  author = {{European Parliament and Council of the European Union}},
  title = {Directive ({EU}) 2024/1760 on corporate sustainability due diligence},
  year = {2024},
  howpublished = {\url{https://eur-lex.europa.eu/eli/dir/2024/1760/oj}},
  note = {OJ L, 2024/1760}
}

@techreport{bcbs2013,
  author = {{Basel Committee on Banking Supervision}},
  title = {Global systemically important banks: updated assessment methodology and the higher loss absorbency requirement},
  institution = {Bank for International Settlements},
  year = {2013},
  month = jul,
  note = {\url{https://www.bis.org/publ/bcbs255.htm}}
}

@book{ayres1992, title={Responsive Regulation: Transcending the Deregulation Debate}, ISBN={9780197733912}, url={http://dx.doi.org/10.1093/oso/9780195070705.001.0001}, DOI={10.1093/oso/9780195070705.001.0001}, publisher={Oxford University Press}, address={New York}, author={Ayres, Ian and Braithwaite, John}, year={1992} }

@article{helveston2019, title={China's key role in scaling low-carbon energy technologies}, volume={366}, ISSN={1095-9203}, url={http://dx.doi.org/10.1126/science.aaz1014}, DOI={10.1126/science.aaz1014}, number={6467}, journal={Science}, publisher={American Association for the Advancement of Science (AAAS)}, author={Helveston, John and Nahm, Jonas}, year={2019}, month=nov, pages={794--796} }

@book{nahm2021, title={Collaborative Advantage: Forging Green Industries in the New Global Economy}, ISBN={9780197555361}, url={http://dx.doi.org/10.1093/oso/9780197555361.001.0001}, DOI={10.1093/oso/9780197555361.001.0001}, publisher={Oxford University Press}, address={New York}, author={Nahm, Jonas}, year={2021} }

@article{luo2023, title={The rise of techno-geopolitical uncertainty: Implications of the United States {CHIPS} and Science Act}, volume={54}, ISSN={1478-6990}, url={http://dx.doi.org/10.1057/s41267-023-00620-3}, DOI={10.1057/s41267-023-00620-3}, number={8}, journal={Journal of International Business Studies}, publisher={Springer Science and Business Media LLC}, author={Luo, Yadong and Van Assche, Ari}, year={2023}, month=apr, pages={1423--1440} }

@article{matsuo2015, title={Implications of the Tohoku earthquake for Toyota's coordination mechanism: Supply chain disruption of automotive semiconductors}, volume={161}, ISSN={0925-5273}, url={http://dx.doi.org/10.1016/j.ijpe.2014.07.010}, DOI={10.1016/j.ijpe.2014.07.010}, journal={International Journal of Production Economics}, publisher={Elsevier BV}, author={Matsuo, Hirofumi}, year={2015}, month=mar, pages={217--227} }

@article{coglianese2003, title={Management-Based Regulation: Prescribing Private Management to Achieve Public Goals}, volume={37}, ISSN={1540-5893}, url={http://dx.doi.org/10.1046/j.0023-9216.2003.03703001.x}, DOI={10.1046/j.0023-9216.2003.03703001.x}, number={4}, journal={Law \& Society Review}, author={Coglianese, Cary and Lazer, David}, year={2003}, month=dec, pages={691--730} }

@book{cochran1977,
  author    = {Cochran, William G.},
  title     = {Sampling Techniques},
  edition   = {3},
  publisher = {John Wiley \& Sons},
  address   = {New York},
  year      = {1977},
  isbn      = {9780471162407}
}

@article{gwet2008,
  doi     = {10.1348/000711006x126600},
  author  = {Gwet, Kilem Li},
  title   = {Computing Inter-Rater Reliability and Its Variance in the Presence of High Agreement},
  journal = {British Journal of Mathematical and Statistical Psychology},
  volume  = {61},
  number  = {1},
  pages   = {29--48},
  year    = {2008}
}

@incollection{langlois1999,
  author    = {Langlois, Richard N. and Steinmueller, W. Edward},
  title     = {The Evolution of Competitive Advantage in the Worldwide Semiconductor Industry, 1947--1996},
  booktitle = {Sources of Industrial Leadership: Studies of Seven Industries},
  editor    = {Mowery, David C. and Nelson, Richard R.},
  publisher = {Cambridge University Press},
  address   = {Cambridge},
  year      = {1999},
  pages     = {19--78},
  doi       = {10.1017/CBO9781139175128.002},
}

@techreport{chatterji2025,
  author        = {Chatterji, Aaron and Cunningham, Thomas and Deming, David and Hitzig, Zoe and Ong, Christopher and Shan, Carl Yan and Wadman, Kevin},
  title         = {How People Use {ChatGPT}},
  institution   = {National Bureau of Economic Research},
  type          = {NBER Working Paper},
  number        = {34255},
  year          = {2025},
  month         = {September},
  doi           = {10.3386/w34255},
  url           = {https://www.nber.org/papers/w34255}
}

@misc{ons2026bics,
  author        = {{Office for National Statistics}},
  title         = {Business insights and impact on the {UK} economy: 8 October 2026},
  year          = {2026},
  month         = {October},
  date          = {2026-10-08},
  url           = {https://www.ons.gov.uk/businessindustryandtrade/business/businessservices/bulletins/businessinsightsandimpactontheukeconomy/8october2026},
  howpublished  = {\url{https://www.ons.gov.uk/businessindustryandtrade/business/businessservices/bulletins/businessinsightsandimpactontheukeconomy/8october2026}},
  urldate       = {2026-11-09},
  note          = {Accessed 9 November 2026}
}

@misc{meta2024llama3,
  author        = {Grattafiori, Aaron and others},
  title         = {The {Llama 3} Herd of Models},
  year          = {2024},
  howpublished  = {arXiv:2407.21783},
  eprint        = {2407.21783},
  archivePrefix = {arXiv},
  primaryClass  = {cs.AI},
  doi           = {10.48550/arXiv.2407.21783},
  url           = {https://arxiv.org/abs/2407.21783}
}

@misc{openai2024ft,
  author        = {{OpenAI}},
  title         = {We're bringing the {Financial Times}' world-class journalism to {ChatGPT}},
  year          = {2024},
  month         = {April},
  date          = {2024-04-29},
  url           = {https://openai.com/index/content-partnership-with-financial-times/},
  howpublished  = {\url{https://openai.com/index/content-partnership-with-financial-times/}},
  urldate       = {2026-11-09},
  note          = {Accessed 9 November 2026}
}

@misc{scale2025meta,
  author        = {{Scale AI}},
  title         = {{Scale AI} Announces Next Phase of Company's Evolution},
  year          = {2025},
  month         = {June},
  date          = {2025-06-12},
  url           = {https://scale.com/blog/scale-ai-announces-next-phase-of-company-evolution},
  howpublished  = {\url{https://scale.com/blog/scale-ai-announces-next-phase-of-company-evolution}},
  urldate       = {2026-11-09},
  note          = {Accessed 9 November 2026}
}

@misc{reuters_scale2025,
  author        = {Tong, Anna and Cai, Kenrick and Hu, Krystal},
  title         = {{Google}, {Scale AI}'s largest customer, plans split after {Meta} deal, sources say},
  year          = {2025},
  month         = {June},
  date          = {2025-06-13},
  publisher     = {Reuters},
  url           = {https://www.reuters.com/business/google-scale-ais-largest-customer-plans-split-after-meta-deal-sources-say-2025-06-13/},
  howpublished  = {\url{https://www.reuters.com/business/google-scale-ais-largest-customer-plans-split-after-meta-deal-sources-say-2025-06-13/}},
  urldate       = {2026-11-09},
  note          = {Accessed 9 November 2026}
}

@article{zhao2026survey,
  author        = {Zhao, Wayne Xin and Zhou, Kun and Li, Junyi and Tang, Tianyi and Dong, Zican and Hou, Yupeng and Zhang, Beichen and Min, Yingqian and Zhang, Junjie and Liu, Peiyu and Wang, Xiaolei and Du, Yifan and Yang, Chen and Chen, Yushuo and Chen, Zhipeng and Jiang, Jinhao and Ren, Ruiyang and Li, Yifan and Tang, Xinyu and Liu, Zikang and Hu, Yiwen and Nie, Jian-Yun and Wen, Ji-Rong},
  title         = {A Survey of Large Language Models},
  journal       = {Frontiers of Computer Science},
  year          = {2026},
  volume        = {20},
  number        = {12},
  pages         = {2012627},
  doi           = {10.1007/s11704-026-60308-3},
  url           = {https://link.springer.com/article/10.1007/s11704-026-60308-3}
}

@inproceedings{lai2025posttraining,
  author        = {Lai, Hanyu and Liu, Xiao and Gao, Junjie and Cheng, Jiale and Qi, Zehan and Xu, Yifan and Yao, Shuntian and Zhang, Dan and Du, Jinhua and Hou, Zhenyu and Lv, Xin and Huang, Minlie and Dong, Yuxiao and Tang, Jie},
  title         = {A Survey of Post-Training Scaling in Large Language Models},
  booktitle     = {Proceedings of the 63rd Annual Meeting of the Association for Computational Linguistics (Volume 1: Long Papers)},
  year          = {2025},
  month         = {July},
  address       = {Vienna, Austria},
  publisher     = {Association for Computational Linguistics},
  pages         = {2771--2791},
  doi           = {10.18653/v1/2025.acl-long.140},
  url           = {https://aclanthology.org/2025.acl-long.140/}
}

@misc{openai2025sycophancy,
  author        = {{OpenAI}},
  title         = {Expanding on what we missed with sycophancy},
  year          = {2025},
  month         = {May},
  date          = {2025-05-02},
  url           = {https://openai.com/index/expanding-on-sycophancy/},
  howpublished  = {\url{https://openai.com/index/expanding-on-sycophancy/}},
  urldate       = {2026-11-09},
  note          = {Accessed 9 November 2026}
}

@misc{anthropic2025restrictions,
  author        = {{Anthropic}},
  title         = {Updating restrictions of sales to unsupported regions},
  year          = {2025},
  month         = {September},
  date          = {2025-09-04},
  url           = {https://www.anthropic.com/news/updating-restrictions-of-sales-to-unsupported-regions},
  howpublished  = {\url{https://www.anthropic.com/news/updating-restrictions-of-sales-to-unsupported-regions}},
  urldate       = {2026-11-09},
  note          = {Accessed 9 November 2026}
}

@article{mones2013,
  author  = {Mones, Enys},
  title   = {Hierarchy in directed random networks},
  journal = {Physical Review E},
  volume  = {87},
  number  = {2},
  pages   = {022817},
  year    = {2013},
  doi     = {10.1103/PhysRevE.87.022817},
  url     = {https://doi.org/10.1103/PhysRevE.87.022817}
}

@inproceedings{kandpal2023longtail,
  author    = {Kandpal, Nikhil and Deng, Haikang and Roberts, Adam and Wallace, Eric and Raffel, Colin},
  title     = {Large Language Models Struggle to Learn Long-Tail Knowledge},
  booktitle = {Proceedings of the 40th International Conference on Machine Learning},
  series    = {Proceedings of Machine Learning Research},
  volume    = {202},
  pages     = {15696--15707},
  publisher = {PMLR},
  year      = {2023},
  url       = {https://proceedings.mlr.press/v202/kandpal23a.html}
}

@inproceedings{sap2019racialbias,
  author    = {Sap, Maarten and Card, Dallas and Gabriel, Saadia and Choi, Yejin and Smith, Noah A.},
  title     = {The Risk of Racial Bias in Hate Speech Detection},
  booktitle = {Proceedings of the 57th Annual Meeting of the Association for Computational Linguistics},
  pages     = {1668--1678},
  publisher = {Association for Computational Linguistics},
  year      = {2019},
  doi       = {10.18653/v1/P19-1163},
  url       = {https://aclanthology.org/P19-1163/}
}

@article{antras2017globalsourcing,
  author  = {Antr{\`a}s, Pol and Fort, Teresa C. and Tintelnot, Felix},
  title   = {The Margins of Global Sourcing: Theory and Evidence from {US} Firms},
  journal = {American Economic Review},
  year    = {2017},
  volume  = {107},
  number  = {9},
  pages   = {2514--2564},
  doi     = {10.1257/aer.20141685},
  url     = {https://doi.org/10.1257/aer.20141685}
}

@misc{openai2024lemondeprisa,
  author       = {{OpenAI}},
  title        = {Global news partnerships: {Le Monde} and {Prisa Media}},
  year         = {2024},
  month        = mar,
  day          = {13},
  howpublished = {\url{https://openai.com/index/global-news-partnerships-le-monde-and-prisa-media/}},
  url          = {https://openai.com/index/global-news-partnerships-le-monde-and-prisa-media/}
}

\FloatBarrier
\appendix
\numberwithin{table}{section}
\numberwithin{figure}{section}
\renewcommand{\thetable}{\thesection\arabic{table}}
\renewcommand{\thefigure}{\thesection\arabic{figure}}
\setcounter{table}{0}
\setcounter{figure}{0}

\section{Systematic Review Protocol and Records}\label{app:review}

This appendix documents the systematic scoping review behind the corpus statistics in Section~\ref{sec:chains}. Every number can be re-derived from the released per-work records. These comprise five screening tables covering deduplication, venue legitimacy, title-abstract screening, reports not retrieved and full-text eligibility. Four further tables record framework works, framework elements, stage-by-evidence coding and the data-stage review. Every judgment is accompanied by verbatim quotations from the coded work.

\subsection{Search and identification}\label{app:search}

OpenAlex \citep{priem2022}, Scopus and Web of Science were searched in two rounds in July 2026. Table~\ref{tab:queries} gives all 37 queries, the database-specific search fields and syntax, and the corresponding hit counts. These details allow the search to be reproduced in full (PRISMA-ScR item~8). The first round used 22 chain phrases covering AI, LLM and foundation-model supply chains, value chains, data supply chains, ecosystems and variants. Because the review samples research that adopts a chain framing, this vocabulary defines the sampling frame for that literature. The same round tested 12 network phrases. They returned 37 records across the three databases, each of which was checked individually. All were generic supply-chain modelling studies or coincidental matches of word forms, with no genuine hit in the AI-supply sense. This result supports the observation in Section~\ref{sec:chains} that the literature speaks of chains rather than networks. The second round used three concept-combination queries. They paired structural methods with AI-industry terms, mapping and dependency terms with AI-supply terms, and supply-relation terms with data-work terms. The last vocabulary was revised against known benchmark works to improve recall. These queries capture structural studies that do not use chain terminology and deliberately extend coverage of the data-supply stage, in line with the paper's empirical scope. Together, the four search routes cover chain, network, structural-analysis and supply-relation terminology. The note to Table~\ref{tab:queries} records the query forms that were tried and abandoned, together with the reasons.

The two rounds identified 4,437 records, comprising 3,209 from OpenAlex, 914 from Scopus and 314 from Web of Science. Deduplication removed 2,206 records. These included 1,596 duplicate hits within and across databases, 104 overlaps between the two rounds and 506 multiple versions of the same work, such as a preprint and its published version. Multiple versions were collapsed into one canonical record, leaving 2,231 unique works.

\begin{table}[!htbp]
\centering\footnotesize
\renewcommand{\arraystretch}{0.92}
\caption{Search queries and per-database hits from July 2026. OpenAlex used \texttt{title\_and\_abstract.search}, Scopus used \texttt{TITLE-ABS-KEY(...)}, and Web of Science (WoS) used \texttt{TS=(...)}. No limits were applied by year, language or document type. Counts are raw database returns, with duplicates across queries and databases removed during deduplication (Appendix~\ref{app:search}). A dash marks a query that was not run separately in that database.}
\label{tab:queries}
\begin{tabular}{@{}p{8.6cm}rrr@{}}
\toprule
Query & OpenAlex & Scopus & WoS \\
\midrule
\multicolumn{4}{@{}l}{\itshape Panel A. Chain phrases (22 queries, 15 July 2026)} \\
\texttt{"AI supply chain"} & 304 & 138 & 46 \\
\texttt{"AI supply chains"} & 304 & --- & --- \\
\texttt{"algorithmic supply chain"} & 27 & 12 & 1 \\
\texttt{"algorithmic supply chains"} & 27 & --- & --- \\
\texttt{"AI value chain"} & 158 & 82 & 14 \\
\texttt{"AI value chains"} & 158 & --- & --- \\
\texttt{"machine learning supply chain"} & 33 & 28 & 3 \\
\texttt{"foundation model ecosystem"} & 13 & 8 & 2 \\
\texttt{"AI production network"} & 1 & 2 & 0 \\
\texttt{"data supply chain"} & 316 & 344 & 74 \\
\texttt{"LLM supply chain"} & 41 & 11 & 7 \\
\texttt{"large language model supply chain"} & 8 & 2 & 1 \\
\texttt{"foundation model supply chain"} & 5 & 2 & 2 \\
\texttt{"supply chain of AI"} & 382 & 3 & 3 \\
\texttt{"supply chains of artificial intelligence"} & 149 & 1 & 1 \\
\texttt{"AI value stack"} & 6 & 0 & 0 \\
\texttt{"LLM ecosystem"} & 170 & 28 & 13 \\
\texttt{"generative AI ecosystem"} & 45 & 11 & 3 \\
\texttt{"AI software supply chain"} & 3 & 1 & 0 \\
\texttt{"software supply chain of AI"} & 3 & 0 & 0 \\
\texttt{"AIGC value chain"} & 1 & 1 & 1 \\
\texttt{"GPAI value chain"} & 1 & 2 & 1 \\
\midrule
\multicolumn{4}{@{}l}{\itshape Panel B. Network phrases (12 queries, 20 July 2026, 37 hits in total, each checked, see Appendix~\ref{app:search})} \\
\texttt{"AI supply network"} & 0 & 0 & 0 \\
\texttt{"AI supply networks"} & 0 & 0 & 0 \\
\texttt{"artificial intelligence supply network"} & 0 & 0 & 0 \\
\texttt{"LLM supply network"} & 0 & 0 & 0 \\
\texttt{"large language model supply network"} & 0 & 0 & 0 \\
\texttt{"foundation model supply network"} & 0 & 0 & 0 \\
\texttt{"data supply network"} & 2 & 3 & 0 \\
\texttt{"model supply network"} & 18 & 4 & 1 \\
\texttt{"AI supplier network"} & 0 & 0 & 0 \\
\texttt{"data supplier network"} & 0 & 0 & 0 \\
\texttt{"AI value network"} & 0 & 0 & 0 \\
\texttt{"supply network of AI"} & 9 & 0 & 0 \\
\midrule
\multicolumn{4}{@{}l}{\itshape Panel C. Concept combinations (3 queries, 20 July 2026)} \\
\texttt{("network analysis" OR "network structure" OR "centrality" OR "graph analysis") AND ("AI industry" OR "AI ecosystem" OR "AI sector" OR "AI firms" OR "artificial intelligence industry" OR "AI companies")} & 433 & 38 & 20 \\
\texttt{("mapping" OR "dependency" OR "dependencies" OR "supply relations") AND ("AI supply" OR "data supply" OR "AI data")} & 437 & 130 & 85 \\
\texttt{("supplier" OR "vendor" OR "outsourcing" OR "subcontract") AND ("data annotation" OR "data labeling" OR "data labelling" OR "annotation industry" OR "data work" OR "data workers" OR "crowdwork" OR "microwork" OR "micro-work")} & 155 & 63 & 36 \\
\bottomrule
\end{tabular}

\medskip
\parbox{\textwidth}{\footnotesize Note: four query forms were tried and abandoned, with reasons registered in the search-strategy record. (1) Combining network terms with training-data terms ($\sim$1,280 in Scopus) returned mainly neural-network methods papers across many fields. (2) Combining supply-network terms with generic AI terms ($\sim$720) returned mainly studies applying AI to supply-chain management. (3) Inter-firm terms with AI and data ($\sim$85), dominated by studies of AI's impact on traditional supply chains. (4) A broad version of the third concept query including training-data terms ($\sim$1,237), dominated by machine learning papers mentioning procurement in passing.}
\end{table}
\FloatBarrier

\subsection{Screening}

Screening proceeded through venue-legitimacy checking, title-abstract screening and full-text eligibility review. Tables~\ref{tab:venue}--\ref{tab:eligibility} give the complete criteria, while the accompanying records provide a verdict and reason for every work.

\textbf{Venue legitimacy.} Before content screening, the 2,231 deduplicated works were checked against published lists of predatory journals, hijacked journals and unreviewed repositories. Table~\ref{tab:venue} gives the rules, including the policy that one version on a legitimate venue retains the whole work. This stage removed 288 works. We then reproduced the check end to end against its written policy and adjudicated the eight discrepancies before analysis.

\begin{table}[!htbp]
\centering\footnotesize
\caption{Venue-legitimacy rules for the 288 per-work verdicts in the stage-1 record. The pinned sources are the Beall's List archive, snapshotted on 16 July 2026 with 1,515 journals and 1,342 publishers, and the Retraction Watch Hijacked Journal Checker, released on 9 July and snapshotted on 16 July 2026 with 455 hijacked-original ISSN pairs. The preprint whitelist contains arXiv, SSRN, the OSF family, TechRxiv, bioRxiv/medRxiv and Research Square. The greylist contains Zenodo, preprints.org, Authorea and Qeios. ISSN denotes International Standard Serial Number and DOI denotes digital object identifier. Judgments use deterministic list comparisons and bibliographic-field checks, without indexing or ranking signals.}
\label{tab:venue}
\begin{tabularx}{\textwidth}{@{}lLl@{}}
\toprule
Rule & Criterion & Action \\
\midrule
G1 & Venue matches a Beall's journal entry (normalized full-name match), or contains a Beall's publisher name (whole-phrase match, with purely generic publisher names skipped) & Exclude \\
G2 & Venue matches a Retraction Watch hijacked-journal name, and the record's ISSN and DOI registrant differ from the original journal's registration & Exclude \\
G3 & Venue is an unreviewed repository or greylist preprint platform outside the whitelist & Exclude or downgrade \\
G3b & Repository identified by DOI registration prefix (for example 10.5281 Zenodo, 10.6084 Figshare, 10.13140 ResearchGate as grey, and 10.48550 arXiv, 10.2139 SSRN as white). We check DOI prefixes because venue names may be recorded incorrectly & Exclude on grey prefix \\
G4 & DOI registrant is inconsistent with the self-declared publisher & Refer to manual review \\
Legitimate-version rule & Any version of the work sits on a legitimate venue, a whitelisted preprint server, or a Scopus/WoS-indexed source & Retain the whole work \\
False-positive release & List match contradicted by the official DOI registrant record (over-broad list entry) & Release \\
Contested publishers & Contested inclusions on Beall's List (large mainstream open-access publishers) & Flag and downgrade, do not exclude \\
\bottomrule
\end{tabularx}

\medskip
\parbox{\textwidth}{\footnotesize Note: a work is removed only if every known version of it sits on an excluded venue. The automated rules produce candidate lists only. Every exclusion was individually confirmed with a recorded reason.}
\end{table}
\FloatBarrier

\textbf{Title-abstract screening.} The remaining 1,943 works were screened against the seven exclusion categories in Table~\ref{tab:screen}. This excluded 1,343 works, each with a category code and a one-sentence reason quoting its evidence. To avoid excluding relevant work, we sent any study that might concern AI production or supply to full-text review. The excluded set was then blind re-screened independently. Residual disagreements were adjudicated case by case, and the resulting decisions are reflected in the reported counts.

\begin{table}[!htbp]
\centering\footnotesize
\caption{Title-abstract screening for the 1,343 per-work verdicts in the stage-2 record. Exclusion requires positive evidence that AI appears only as a tool, an artifact being refined, a topic or a product under test, rather than as the object whose production and supply is studied. Every exclusion carries a category code and a one-sentence reason quoting its evidence. A work proceeds to full-text review if it contains any indication of production-side actors, supply relations or chain governance. Matching the search vocabulary is not required for a work to proceed. Records with uncertain relevance also proceed to full-text review. This stage makes no judgment about quality, venue or importance.}
\label{tab:screen}
\begin{tabularx}{\textwidth}{@{}lLr@{}}
\toprule
Exclusion category & Criterion & n \\
\midrule
AI for supply chain management & AI or machine-learning methods applied to logistics, inventory, demand forecasting, routing, procurement or Industry 4.0, including blockchain-plus-supply-chain combinations. AI applied to someone else's chain, not AI's own chain & 527 \\
Out of scope & Other topics with no substantive connection to the production and supply of AI. A one-sentence reason is required & 458 \\
Pure algorithmic contribution & Architectures, benchmarks or training methods, with no attention to the actors producing AI & 134 \\
Enterprise data engineering & ``Data supply chain'' meaning intra-firm data pipelines or analytics operations. Data-themed works pass only if the title or abstract states explicitly that the data serves AI or machine-learning production (training data, model inputs) & 109 \\
Generic AI ethics and policy & AI and society at large, with no substantive connection to the production and supply chain & 76 \\
Not research & Book indexes, tables of contents, conference front matter, errata and similar non-research items & 24 \\
Dataset or tool release only & Releases a dataset or tool without analysing the actors or supply relations behind it & 15 \\
\bottomrule
\end{tabularx}
\end{table}
\FloatBarrier

\textbf{Full-text eligibility.} Of the 600 works passing title-abstract screening, 37 could not be obtained in full text. Eighteen were unlocatable and 19 were paywalled, and all are reported under PRISMA as reports not retrieved. None of their titles or abstracts indicated a quantified network of inter-firm supply relations. The remaining 563 works were assessed against the overarching test and the four inclusion criteria in Table~\ref{tab:eligibility}. Each was reviewed twice independently, and 222 were excluded. The final corpus comprises 341 works.

\begin{table}[!htbp]
\centering\footnotesize
\caption{Full-text eligibility for the 600 per-work verdicts in the stage-3 record. The overarching test, fixed in writing before review, asks whether a work adds knowledge of the AI supply chain itself. Decisions follow the research question and substantive contribution rather than vocabulary. A passing mention of chain terms or use of a chain merely as a lens on another object does not qualify, while addressing additional questions does not disqualify a work. Supply includes unpriced flows such as open-source release, sharing and derivation as well as commercial transactions. Reviews are eligible.}
\label{tab:eligibility}
\begin{tabularx}{\textwidth}{@{}lL@{}}
\toprule
Inclusion criterion (any one admits, and several may apply) & Adjudication question \\
\midrule
(i) Conceptual framework & Does the work propose or analyse a concept or framework of the AI supply chain, value chain or algorithmic supply chain, or decompose the chain into stages? \\
(ii) Stage-level evidence & Does the work study a supply stage empirically, examining it as supply to AI? These stages cover content and data creation, data acquisition (scraping, licensing, transactions), and processing and preparation. They also cover annotation and human-feedback labour (crowdwork and outsourcing firms), synthetic data, and the organization of model development. Other stages include model release, reuse, fine-tuning and distillation, as well as compute, chips and cloud. The review also covers the deployment and composition of AI services. \\
(iii) Chain properties & Does the work take the chain or a stage as its object and examine market structure, concentration, geographic distribution, labour conditions, accountability, transparency, environmental footprint, or risk and vulnerability? Characterizing the distribution of chain-level risk qualifies, even via large-scale measurement with purpose-built tools. A specific attack or defence with no chain-level risk finding does not \\
(iv) Supply relations and governance & Does the work study the allocation of responsibility or the contractual and licensing relations among chain actors, or how regulation acts on them along the chain? \\
\midrule
Decision rules & \\
\midrule
Exclusion & A work matching no criterion is excluded, with a per-work record of what it actually studies \\
Uncertain cases & At title-abstract screening, records with uncertain relevance proceed to full-text review. At full-text review, a work is included only if it meets at least one inclusion criterion. \\
Non-research genres & Policy reports, research proposals and teaching materials excluded \\
Full text not retrieved & Reported separately as reports not retrieved, not counted as excluded \\
\bottomrule
\end{tabularx}

\end{table}
\FloatBarrier

\subsection{Coding}\label{app:coding}

Coding proceeded in three layers. Every work was reviewed twice independently at each layer, and every judgment was recorded with verbatim quotations from the coded work. Coverage required substantive discussion through a dedicated section or recurring analytical attention. Passing mentions did not count.

\textbf{Framework synthesis.} We identified 132 corpus works that propose an explicit chain decomposition and excerpted their terms and definitions verbatim. These records were used to synthesize the six-stage coding framework and its 22 sub-elements, listed in Table~\ref{tab:links}. Using this fixed framework, we then reviewed all 132 works in full and recorded which stages and sub-elements each covered (Table~\ref{tab:crosswalk}). Governance, security, capital, geopolitics and talent recur as cross-cutting themes rather than stages, so the framework does not create separate stages for them. The last column of Table~\ref{tab:crosswalk} records the terms used by each framework.

\begin{table}[!htbp]
\centering\footnotesize
\caption{The six stages of the AI production framework and their 22 sub-elements.}
\label{tab:links}
\begin{tabularx}{\textwidth}{@{}p{2.6cm}lp{3.4cm}L@{}}
\toprule
Stage & Code & Sub-element & Definition \\
\midrule
S1 Data supply & a & Source collection & Acquiring, collecting or scraping data \\
 & b & Data creation & Original content production that supplies AI data (including creators) and synthetic data generation \\
 & c & Annotation and data labour & Labelling, crowdwork, content moderation, and the workers who do data work \\
 & d & Preparation and cleaning & Cleaning, filtering, curation, dataset assembly, data engineering \\
 & e & Licensing and data transactions & Data licensing, copyright and consent, data markets and brokers \\
\addlinespace
S2 Compute and physical infrastructure & a & Chips and hardware & Semiconductors, GPUs, hardware manufacturing \\
 & b & Cloud and data centres & Cloud platforms, hosting, data centres \\
 & c & Energy & AI's electricity, power and water demands \\
 & d & Raw materials and minerals & Mining, critical minerals \\
 & e & Decommissioning and e-waste & Disposal, recycling, retirement \\
\addlinespace
S3 Model development and training & a & Architecture design & Model design, research, algorithm development \\
 & b & Pre-training & Training foundation or base models \\
 & c & Fine-tuning and alignment & Adaptation, instruction tuning, reinforcement learning from human feedback \\
 & d & Evaluation & Testing, benchmarks, model evaluation and red-teaming \\
 & e & Toolchain and software dependencies & Machine-learning libraries, frameworks, development pipelines, the open-source software models depend on \\
\addlinespace
S4 Release and provision & a & Release and open-sourcing & Releasing models and weights, publication \\
 & b & Platforms and model marketplaces & Model hubs, repositories, model stores \\
 & c & API access & Model-as-a-service, API provision \\
 & d & Licence terms & Model licences, terms of use and policies \\
\addlinespace
S5 Deployment and application integration & a & Application integration and downstream productization & Integrating models into products, services and systems. This includes downstream products and deployer customization. \\
 & b & Inference operations & Serving, runtime operations and maintenance, including runtime components \\
\addlinespace
S6 Use and end consumption & a & End use and output consumption & Use of AI systems by users and organizations, including the production and consumption of AI outputs \\
\bottomrule
\end{tabularx}
\end{table}
\FloatBarrier

\begin{sidewaystable}
\centering\footnotesize
\caption{The ten most-cited chain frameworks in the corpus, mapped to the six stages. Cells list the sub-elements of Table~\ref{tab:links} that each framework substantively covers, and the final column records its cross-cutting themes. The directed-graph model of \citet{hopkins2025} appears as a contrast row and is not counted among the ten. The bottom row reports how many of all 132 framework works cover each stage, based on the coding of individual sub-elements. The released records contain the full verbatim terms and quotations.}
\label{tab:crosswalk}
\begin{tabular}{@{}lrlllllll@{}}
\toprule
Framework & Cites & S1 & S2 & S3 & S4 & S5 & S6 & Cross-cutting themes \\
\midrule
\citet{hacker2023} & 413 & b, d, e & c & b, c, d & a & a & a & regulation, cybersecurity \\
\citet{tubaro2020} & 241 & a, b, c & --- & d & --- & b & --- & working conditions, employment regulation \\
\citet{muldoon2023} & 109 & a, c, d & a, c, d, e & d & --- & --- & a & coloniality, geopolitics \\
\citet{widder2023} & 106 & --- & --- & a, b, d, e & a & a & a & modularity, accountability \\
\citet{leludec2023} & 69 & a, c, d & --- & a, d, e & --- & a, b & a & data colonialism, division of digital labour \\
\citet{lee2024} & 48 & a, b, c, d, e & --- & a, b, c & a, b, c, d & a, b & a & copyright and liability, safety \\
\citet{sccapitalism} & 43 & c & a, b, c, d, e & --- & --- & --- & --- & environment, geography \\
\citet{bommasani2023} & 43 & a, b, c, d, e & a, c & a, b, c, d, e & a, b, c, d & a, b & a & governance, security \\
\citet{muldoon2024} & 42 & a, b, c, d & --- & b, d & --- & --- & --- & planetary labour markets \\
\citet{wtr2025} & 36 & a, b, c, d, e & a, b, c, d & a, b, c, e & a, b, c, d & a, b & a & governance, capital, geopolitics \\
\addlinespace
\multicolumn{2}{@{}l}{\itshape \citet{hopkins2025} (contrast)} & \multicolumn{7}{l}{\itshape models the chain as a directed graph whose nodes are models and datasets, not firms} \\
\midrule
All 132 framework works (support per stage) & & 104 & 74 & 114 & 81 & 109 & 91 & \\
\bottomrule
\end{tabular}
\end{sidewaystable}
\FloatBarrier

\textbf{Stage-by-evidence coding.} Each of the 341 works was assessed separately for each of the six production stages. We recorded three evidence tiers: conceptual discussion only, original qualitative evidence and original quantitative measurement. For each stage covered, the underlying record retains all applicable tiers and supporting quotations. Table~\ref{tab:matrix} shows only the strongest evidence tier for each work at each production stage. Quantitative evidence takes precedence over qualitative evidence, followed by conceptual discussion. A work can therefore appear in no more than one evidence column within each row. The table note reports the totals for individual works across the corpus.

\begin{table}[!htbp]
\centering\footnotesize
\caption{The 341-work corpus by production stage and strongest evidence tier, after all works were recoded using the final framework. The counts describe evidence in the reviewed AI supply-chain literature. They do not summarise all research on each production stage. Each entry represents one work's coverage of one stage. A work covering several stages therefore appears in several rows, so column totals would count some works more than once. Within each row, quantitative evidence takes precedence over qualitative evidence, followed by conceptual discussion (Appendix~\ref{app:coding}). The three evidence tiers are therefore mutually exclusive within each row. At paper level, 153 works are conceptual-only on all covered stages, 51 have qualitative evidence as their strongest tier, 130 contain quantitative measurement on at least one stage, and seven do not substantively address any of the six stages. These categories sum to 341.}
\label{tab:matrix}
\setlength{\tabcolsep}{4pt}
\begin{tabular}{@{}lrrrr@{}}
\toprule
Stage & Conceptual only & Qualitative (no quant.) & Quantitative & Substantive total \\
\midrule
S1 Data supply & 141 & 40 & 50 & 231 \\
S2 Compute and physical infrastructure & 77 & 13 & 45 & 135 \\
S3 Model development and training & 134 & 17 & 53 & 204 \\
S4 Release and provision & 102 & 8 & 35 & 145 \\
S5 Deployment and application integration & 140 & 18 & 40 & 198 \\
S6 Use and end consumption & 93 & 12 & 24 & 129 \\
\bottomrule
\end{tabular}
\end{table}
\FloatBarrier

\textbf{Data-stage review.} The 90 works with original qualitative or quantitative evidence on data supply were further coded for perspective, evidence source, unit of analysis and geographic scope. We also applied three criteria specific to this stage. They record whether a study substantively analyses named firms, studies commercial supply relations between firms, and quantifies a network with firms as nodes and supply relations as edges. Employment within one organization does not count as an inter-firm relation, and networks of artifacts such as datasets or models do not count as firm-level supply networks. Table~\ref{tab:datastage} reports the results.

\subsection{PRISMA flow diagram}

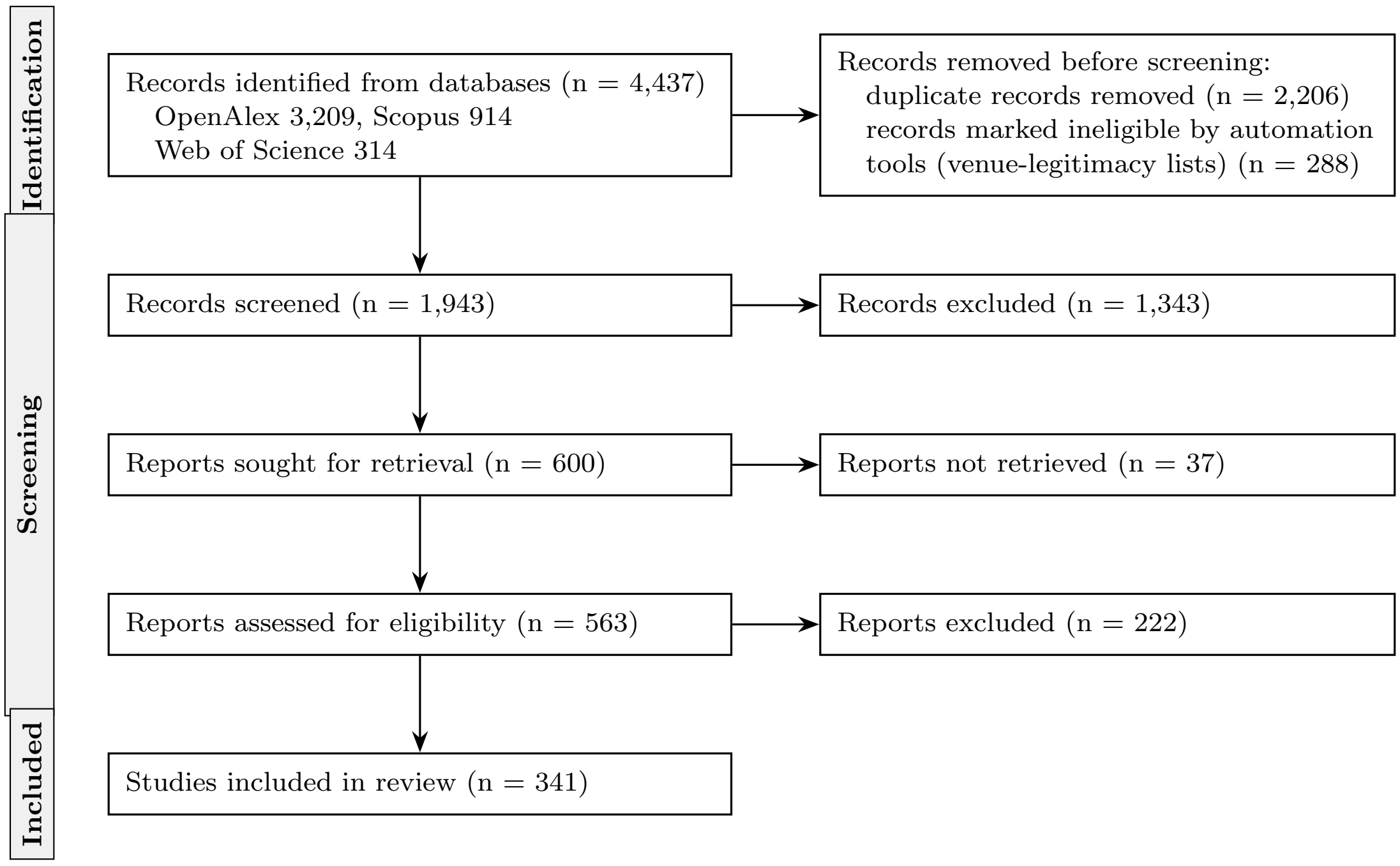
\begin{figure}[!htbp]
\centering
\begin{tikzpicture}[
  box/.style={draw, semithick, align=left, font=\footnotesize, inner sep=5pt, text width=6.1cm},
  sbox/.style={draw, semithick, align=left, font=\footnotesize, inner sep=5pt, text width=5.6cm},
  arr/.style={-{Stealth[length=2.2mm]}, semithick}]
\node[box] (id) {Records identified from databases (n = 4,437)\\ \hspace*{1em}OpenAlex 3,209, Scopus 914\\ \hspace*{1em}Web of Science 314};
\node[sbox, right=0.9cm of id] (rem) {Records removed before screening:\\ \hspace*{1em}duplicate records removed (n = 2,206)\\ \hspace*{1em}records marked ineligible by automation\\ \hspace*{1em}tools (venue-legitimacy lists) (n = 288)};
\node[box, below=1.0cm of id] (scr) {Records screened (n = 1,943)};
\node[sbox, right=0.9cm of scr] (exc1) {Records excluded (n = 1,343)};
\node[box, below=1.0cm of scr] (sou) {Reports sought for retrieval (n = 600)};
\node[sbox, right=0.9cm of sou] (nr) {Reports not retrieved (n = 37)};
\node[box, below=1.0cm of sou] (ass) {Reports assessed for eligibility (n = 563)};
\node[sbox, right=0.9cm of ass] (exc2) {Reports excluded (n = 222)};
\node[box, below=1.0cm of ass] (inc) {Studies included in review (n = 341)};
\draw[arr] (id) -- (scr);
\draw[arr] (id.east) -- (rem.west);
\draw[arr] (scr) -- (sou);
\draw[arr] (scr.east) -- (exc1.west);
\draw[arr] (sou) -- (ass);
\draw[arr] (sou.east) -- (nr.west);
\draw[arr] (ass) -- (inc);
\draw[arr] (ass.east) -- (exc2.west);
\node[draw, fill=gray!12, font=\footnotesize\bfseries, rotate=90, anchor=south, minimum width=1.9cm] at ($(id.west)+(-0.55,0)$) {Identification};
\node[draw, fill=gray!12, font=\footnotesize\bfseries, rotate=90, anchor=south, minimum width=5.2cm] at ($(scr.west)!0.5!(ass.west)+(-0.55,0)$) {Screening};
\node[draw, fill=gray!12, font=\footnotesize\bfseries, rotate=90, anchor=south, minimum width=1.2cm] at ($(inc.west)+(-0.55,0)$) {Included};
\end{tikzpicture}
\caption{PRISMA 2020 flow diagram for a new scoping review based on database searches. Each stage is governed by a criteria table and documented in a per-work record. Table~\ref{tab:queries} records identification, Table~\ref{tab:venue} and the 288-row stage-1 file record venue-legitimacy decisions, and Table~\ref{tab:screen} and the 1,343-row stage-2 file record title-abstract exclusions. The 37 retrieval attempts are recorded in stage 2b. Table~\ref{tab:eligibility} and the 600-row stage-3 file record the 341 included works, 222 exclusions and 37 reports not retrieved.}
\label{fig:prisma}
\end{figure}

Figure~\ref{fig:prisma} reports the selection process on the PRISMA 2020 flow diagram, using the template for new reviews with database searches only \citep{page2021}.

\FloatBarrier

\section{Seed-List Checks}\label{app:seeds}

The seed list starts retrieval but does not bound the network. A company beyond the list enters as a node whenever a reported supply relationship links it to a seed (Section~\ref{sec:collection}). We check the list name by name against independently maintained rosters. The developer-side sources are Epoch AI's notable-models database \citep{epochmodels}, Frontier Model Forum membership \citep{fmf2026} and the Foundation Model Transparency Index \citep{bommasani2024fmti}. The supplier-side source is Everest Group's assessment of annotation service providers \citep{everest2024}. In this appendix, the ecosystem graph denotes the full set of companies and relations before the filter in Section~\ref{sec:construction}. The commercial network denotes the filtered network used in the analysis.

\subsection{Developer side}\label{app:devside}

Epoch AI's notable-models database \citep{epochmodels}, snapshotted on 1 August 2026, lists 285 language and multimodal models released from November 2022 to June 2026. Their developer credits contain 152 organizations after every participant in a collaborative model is counted separately. Roster inclusion means only that an organization is credited as a co-developer of at least one model. Seed eligibility is judged independently under the standard in Section~\ref{sec:collection}. Table~\ref{tab:epoch} summarizes the results.

\begin{table}[!htbp]
\centering\footnotesize
\caption{The Epoch-roster organizations by entity class. The supplementary file records the category and retrieval status of all 152 organisations.}
\label{tab:epoch}
\begin{tabularx}{\textwidth}{@{}Lccc@{}}
\toprule
Entity class & n & Seeds & Non-seeds identified in reports \\
\midrule
Firms with LLM development as a main business & 49 & yes & --- \\
Non-firm bodies (academic institutions, research collectives, government research bodies) & 66 & no & 23 (commercial network 9 / ecosystem graph 14) \\
Firms that develop their own models but do not have LLM development as a main business & 19 & no & 14 (commercial network 8 / ecosystem graph 4 / mentioned only 2) \\
Firms with collaboration credits only (not lead developers) & 11 & no & 2 (commercial network 1 / ecosystem graph 1) \\
Firms below the leading-firm standard & 7 & no & 0 \\
\bottomrule
\end{tabularx}
\end{table}

We classified the 152 roster organizations by hand into the five classes in Table~\ref{tab:epoch}. All 49 firms whose main business includes LLM development are seeds under Section~\ref{sec:collection}. Firms for which LLM development is not a main business are not seeds, although they may still enter the commercial data-supply network. The reports identified 14 of the 19 firms in this class. Eight entered the commercial network, four appeared only in the unfiltered ecosystem graph, and two were mentioned without any recorded supply relationship. The six outside the commercial network either produced models in-house or had no reported commercial dealings. The five firms never mentioned, Ant Group, Bloomberg, Writer, Grammarly and Harrison.ai, build models in-house for their own use and have no publicly reported data-supply transaction with a seed. Non-firm bodies are not seeded because the paper studies the commercial network between companies. The reports nevertheless identified 23 of the 66, and the nine entering the commercial network do so as counterparties in commercial transactions. Most are clients of annotation and data services, including Tsinghua University and Peking University buying from Longmao Data. Firms with collaboration credits only and firms below the leading-firm standard also lie outside the seeding scope. Examples include SAP and Roblox, which enter the roster through the StarCoder credit, and the small labs Inception Labs and Thinking Machines.

All six Frontier Model Forum members are seeds \citep{fmf2026}. The 2024 Foundation Model Transparency Index assesses 14 developers \citep{bommasani2024fmti}. Ten are seeds. Adept and the BigCode consortium, comprising Hugging Face and ServiceNow, are not seeds but were discovered by retrieval and enter the network. Stability AI is excluded because its assessed flagship is a video-generation model outside this paper's scope, while Writer is excluded because LLM development is not a main business. Neither appears in the network.

\FloatBarrier

\subsection{Supplier side}\label{app:supside}

The Everest Group Data Annotation and Labeling Solutions for AI/ML PEAK Matrix Assessment 2024 evaluates 19 annotation service providers across three tiers \citep{everest2024}. As of this writing, it is the only analyst assessment matrix for this category. We judge scope under the inclusion standard in Section~\ref{sec:collection}, and Table~\ref{tab:everest} reports the decision for every provider.

\begin{table}[!htbp]
\centering\footnotesize
\caption{The Everest DAL 2024 providers compared with the seed list. Shaded rows are in scope under Section~\ref{sec:collection}. The business basis of every scope decision was verified on the web for each company. We used Everest's tier ratings when applying the leading-firm criterion.}
\label{tab:everest}
\begin{tabularx}{\textwidth}{@{}llLL@{}}
\toprule
Provider & Tier & Scope judgment & Outcome \\
\midrule
\rowcolor{panel} Appen & Leader & in scope & seed \\
\rowcolor{panel} Centific & Leader & in scope & seed \\
\rowcolor{panel} TELUS International & Leader & in scope & seed \\
\rowcolor{panel} CloudFactory & Major Contender & in scope & seed \\
\rowcolor{panel} Cogito Tech & Major Contender & in scope & seed \\
\rowcolor{panel} FiveS Digital & Major Contender & in scope & seed \\
\rowcolor{panel} iMerit & Major Contender & in scope & seed \\
\rowcolor{panel} Innodata & Major Contender & in scope & seed \\
\rowcolor{panel} Nextwealth & Major Contender & in scope & seed \\
\rowcolor{panel} Sama & Major Contender & in scope & seed \\
\rowcolor{panel} LXT & Major Contender & in scope & seed \\
\rowcolor{panel} Clickworker & Major Contender & in scope & seed (same seed row as LXT, acquired by LXT in 2023) \\
TaskUs & Leader & out of scope (data not core), customer service and content moderation outsourcing & identified, in commercial network \\
Akkodis & Leader & out of scope (data not core), engineering and technology staffing & not mentioned \\
Straive & Major Contender & out of scope (data not core), content and publishing services & not mentioned \\
Innominds & Aspirant & out of scope (data not core), product engineering and IT services & not mentioned \\
Digital Divide Data & Aspirant & out of scope (below the leading-firm standard), impact-sourcing data provider & identified, in commercial network \\
Desicrew & Aspirant & out of scope (below the leading-firm standard), rural-India impact sourcing & not mentioned \\
Impact Enterprises & Aspirant & out of scope (below the leading-firm standard), Zambian impact sourcing & not mentioned \\
\bottomrule
\end{tabularx}
\end{table}

The 12 in-scope providers are all seeds. Of the 7 out of scope, TaskUs and Digital Divide Data were identified in the reports and enter the commercial data-supply network. The other five are mentioned in no report.

\FloatBarrier

\subsection{Seed region distribution}\label{app:regions}

Table~\ref{tab:seedregions} gives the headquarters regions of the 149 seeds.

\begin{table}[!htbp]
\centering\footnotesize
\caption{Headquarters regions of the 149 seeds (71 developers, 78 data and annotation companies).}
\label{tab:seedregions}
\setlength{\tabcolsep}{4.5pt}
\begin{tabular}{@{}lrrr@{}}
\toprule
Headquarters & Developers & Data and annotation & Total \\
\midrule
United States & 14 & 33 & 47 \\
China & 15 & 14 & 29 \\
India & 3 & 8 & 11 \\
South Korea & 6 & 2 & 8 \\
United Kingdom & 0 & 7 & 7 \\
Japan & 5 & 1 & 6 \\
Canada & 1 & 3 & 4 \\
Israel & 2 & 2 & 4 \\
France & 2 & 1 & 3 \\
United Arab Emirates & 3 & 0 & 3 \\
Thailand & 2 & 1 & 3 \\
Australia & 2 & 1 & 3 \\
17 further regions (1--2 each, including Germany, Russia, Vietnam and Brazil) & 16 & 5 & 21 \\
\midrule
\textbf{Total} & \textbf{71} & \textbf{78} & \textbf{149} \\
\bottomrule
\end{tabular}
\end{table}

\FloatBarrier

\section{Interpretation Rules for the Extraction Instructions}\label{app:extraction}

This appendix gives the interpretation rules for the extraction step in Section~\ref{sec:construction}. DeepSeek-V4-Pro processes each report separately and returns JSON with three keys: \texttt{entities}, \texttt{relationships} and \texttt{evidence}. The final key records the report citation indices supporting every actor and edge.

\subsection{The four principles of the instructions}\label{app:extractprinciples}

\begin{enumerate}
\item \textbf{Scope.} Extraction is confined to the LLM data supply chain. The extraction instructions distinguish data suppliers, model developers and compute providers to guide which actors are included. An actor may fall into more than one category. These categories describe what actors supply, regardless of how they use the inputs they receive. Data suppliers create, license or distribute datasets and content, or provide annotation, evaluation, collection and related data work. Model developers consume data or models and build, adapt or operate models of their own. Compute providers supply compute or model hosting. Compute lies outside the paper's analytical object, but the role is defined during extraction so that infrastructure relations can be identified from the outset and removed during filtering (Section~\ref{sec:construction}).
\item \textbf{Inclusion and exclusion rules.} Pure image, video, music and speech generation labs do not count as model developers. They enter the graph only when they supply data or labour to an LLM actor, with their role defined by that relationship. Their own upstream suppliers are not traced during extraction.
\item \textbf{Coverage and abstention.} Every actor named or described in a report is included, with low confidence recorded when classification is uncertain. Real but unnamed actors receive descriptive entity names. A named actor without a stated counterparty receives an entity but no edge. Unsupported fields are left empty rather than inferred.
\item \textbf{Citations as the audit trail.} Every actor, every edge and every non-\texttt{unknown} field must list all citation indices the report attaches, for the source verification of quality evaluation (Section~\ref{sec:quality}).
\end{enumerate}

\subsection{Field-by-field interpretation rules}\label{app:fieldruleset}

Table~\ref{tab:fieldrules} gives the values and interpretation rules for all six fields. Table~\ref{tab:ontology} provides their design basis, and the released code contains the complete instruction text.

\begin{table}[!htbp]
\centering\scriptsize
\caption{Values and interpretation rules for the six fields, translated from the extraction instructions. Table~\ref{tab:ontology} gives the values and design basis. This table records the classification tests and operating rulings.}
\label{tab:fieldrules}
\begin{tabularx}{\textwidth}{@{}p{2.45cm}p{2.95cm}LL@{}}
\toprule
Field & Values & Core test & Abstention and special cases \\
\midrule
\texttt{sector} (entity-level) & \texttt{commercial}\newline \texttt{academic}\newline \texttt{research}\newline \texttt{open\_source}\newline \texttt{ngo}\newline \texttt{government}\newline \texttt{unknown} & Institutional character, independent of the entity's supply role on the chain. The two are judged separately. & \texttt{unknown} where the report does not show it \\
\texttt{relation\-ship\_type} & \texttt{provides\_data}\newline \texttt{provides\_labor}\newline \texttt{provides\_model}\newline \texttt{provides\_infra\-structure}\newline \texttt{other} & What the supplier provides. Work performed to a buyer's specifications is \texttt{provides\_labor}, even when the output is a dataset. Purchasing a supplier's existing dataset or content product is \texttt{provides\_data}. Distillation, synthetic generation through API calls, and model-as-judge (LLM-as-judge, RLAIF) are all \texttt{provides\_model} with \texttt{activity} left empty, because what changes hands is model access rather than a finished dataset. The one exception is a supplier that itself generates and delivers a finished synthetic dataset, recorded \texttt{provides\_data} flagged \texttt{synthetic\_data} & Mandatory, no abstention. \texttt{other} requires an explanation. A pure equity relation with no supply flow is \texttt{other} plus \texttt{equity\_linked}. Multiple flows between one pair of actors get multiple edges, never merged \\
\texttt{activity} (array) & \texttt{existing\_data}\newline \texttt{annotation}\newline \texttt{synthetic\_data} & Classify the data by how it was produced. A model's judgments or labels are therefore \texttt{synthetic\_data}, not \texttt{annotation}. Filtering and deduplication of existing corpora is \texttt{existing\_data}. When the supplied data have mixed origins, we record each supported value on the same edge. The activity on a labour relationship can take any of these three values, since labour may involve collecting, annotating or generating data & Filled only on data and labour edges. Left empty without evidence. \\
\texttt{labor\_geography} (array) & country names & Where the human data work actually happens, not headquarters, so a US company whose annotation is done in Kenya is recorded Kenya. Where the supplier performs the work itself and the report mentions only its own country, that country is the work location & Filled only on labour edges and collection-type data edges. Empty where the report does not tie a location to the actual work. No fallback to headquarters or world knowledge. \\
\texttt{deal\_type} (array, non-exclusive) & \texttt{market}\newline \texttt{equity\_linked}\newline \texttt{in\_house}\newline \texttt{open\_or\_grant} & \texttt{market} requires evidence of payment or commercial dealings. A bare ``provides services'' is not enough. Supply within one corporate group is \texttt{in\_house}, covering internal teams, subsidiaries and controlled units supplying their parent. Minority equity is \texttt{equity\_linked}. The classification reflects the current supply arrangement, rather than the transaction that created it. After an acquisition is completed, internal supply is \texttt{in\_house}. The acquisition payment itself is not \texttt{market}. \texttt{market} and \texttt{equity\_linked} can coexist on one edge & Empty array without evidence. An empty array means that the report does not establish an arrangement type. An internal team not separately named is recorded as a self-loop, with the company as both source and target \\
\texttt{lifecycle\_stage} & \texttt{pretraining}\newline \texttt{instruction\_\-tuning}\newline \texttt{preference\_\-alignment}\newline \texttt{evaluation}\newline \texttt{unknown} & SFT is \texttt{instruction\_tuning}. RLHF, DPO, RLAIF and safety-alignment training are \texttt{preference\_alignment} & Filled only where the report names the stage. A bare ``training'' or ``fine-tuning'' is \texttt{unknown}, never guessed \\
\bottomrule
\end{tabularx}
\end{table}

\FloatBarrier

\section{Network Construction}\label{app:construction}

This appendix documents the complete construction from retrieval reports to the commercial data-supply network described in Section~\ref{sec:construction}. Section~\ref{app:funnel} gives the step-by-step counts as a construction funnel. Sections~\ref{app:identify}--\ref{app:dupsweep} then describe identification, hierarchical attribution, entity resolution, network filtering and final duplicate detection, with the decision rules, parameters and counts that can be checked against the saved records.

\subsection{Construction overview}\label{app:funnel}

\begin{figure}[p]
\centering
\resizebox{!}{0.88\textheight}{%
\begin{tikzpicture}[
  font=\footnotesize\sffamily,
  stage/.style={draw=ink!70, semithick, fill=panel, rounded corners=1pt,
    align=center, text width=10.4cm, inner sep=5pt},
  pool/.style={draw=ink!70, semithick, fill=panel, rounded corners=1pt,
    align=left, text width=4.15cm, inner sep=4.5pt, font=\scriptsize\sffamily},
  op/.style={draw=ink!55, semithick, fill=white, rounded corners=1pt,
    align=left, text width=4.15cm, inner sep=4.5pt, font=\scriptsize\sffamily},
  final/.style={stage, fill=ink!85, text=white},
  arr/.style={-{Stealth[length=2.2mm]}, semithick, draw=ink!70},
  carr/.style={-{Stealth[length=1.8mm]}, thin, dashed, draw=ink!60},
  lbl/.style={font=\scriptsize\itshape\sffamily, text=ink, align=left, text width=4.6cm}]
\node[stage] (rep) at (0,0) {\textbf{149 retrieval reports}};
\node[stage, below=0.8cm of rep] (card) {\textbf{3,927 entity cards}\\ 5,918 raw relations \,$\cdot$\, 34,736 evidence points};
\draw[arr] (rep) -- (card) node[midway, right=2.2mm, lbl] {extraction (Appendix~\ref{app:extraction}): entities and relations extracted from each report};
\node[pool, anchor=north] (ptop) at ($(card.south)+(-4.9,-0.55)$) {\textbf{top-level 2,697}\\ seven classes kept as standalone entities, straight to deduplication: companies $\cdot$ subsidiaries (independent legal persons, never folded into parents) $\cdot$ non-commercial organizations $\cdot$ open datasets $\cdot$ collectives $\cdot$ named individuals $\cdot$ the evidence-insufficient residual class (per-class treatment: Table~\ref{tab:idclasses})};
\node[pool, anchor=north] (psub) at ($(card.south)+(0,-0.55)$) {\textbf{lower-level 674}\\ not standalone entities, each to be attached to the company that owns it: internal teams 583 $\cdot$ models 30 $\cdot$ proprietary datasets 61. Proprietary means retrieval finds the dataset owned by a company. Datasets identified as openly released stay top-level};
\node[pool, anchor=north] (panon) at ($(card.south)+(4.9,-0.55)$) {\textbf{undisclosed 556}\\ counterparties whose identity the reporting does not disclose (``Top Five Medical Device Company''). No disclosed identity is available for entity resolution, so these counterparties remain standalone nodes marked as anonymous};
\draw[arr] (card.south) -- (ptop.north);
\draw[arr] (card.south) -- (psub.north);
\draw[arr] (card.south) -- (panon.north);
\node[right=2.2mm of card, lbl] {identification (D.2): one web search per card determines what each name is, ten classes (Table~\ref{tab:idclasses}), and whom it belongs to. The verdicts sort the cards into three pools};
\node[op, anchor=north] (sub1) at ($(psub.south)+(0,-0.3)$) {\textbf{attachment (D.3):}\\[1pt]
--\enspace exact name match 583\\
--\enspace model-adjudicated 45\\
--\enspace for 33 cards, the owner had no card of its own. We created 32 top-level nodes under the identified parent names (one duplicate pair shares one)\\
--\enspace parent not found for 13, kept standalone};
\node[op, anchor=north] (sub2) at ($(sub1.south)+(0,-0.3)$) {\textbf{in-company deduplication (D.4) and hand audit:}\\[1pt]
--\enspace merging name variants of the same internal unit reduces the 661 attached cards and the 16 cards re-attached from the anonymous pool to \textbf{551 internal unit clusters} across 209 companies\\
--\enspace the 13 no-parent cards contain one duplicate pair, \textbf{12 standalone units} remain};
\node[op, anchor=north] (top1) at ($(ptop.south)+(0,-0.4)$) {\textbf{top-level deduplication (D.4)}, on the $2{,}697+32=2{,}729$ top-level nodes: name variants referring to the same entity are merged, as with variants of HuggingFace. About a quarter of the names merge};
\node[op, anchor=north] (top2) at ($(top1.south)+(0,-0.4)$) {\textbf{hand audit:} 3 confirmed wrong merges split $\Rightarrow$ \textbf{2,069 companies and organizations}};
\node[op, anchor=north] (an1) at ($(panon.south)+(0,-0.4)$) {\textbf{no resolution, full hand audit} $556\to\textbf{536}$\\[1pt]
--\enspace 16 named internal teams re-attached to their companies\\
--\enspace two spelling-duplicate pairs each merged to one card\\
--\enspace two aliases of the named nodes Ai2 and LibGen folded in};
\draw[arr] (ptop) -- (top1);
\draw[arr] (top1) -- (top2);
\draw[arr] (psub) -- (sub1);
\draw[arr] (sub1) -- (sub2);
\draw[arr] (panon) -- (an1);
\draw[carr] (sub1.west) -- (sub1.west -| top1.east);
\draw[carr] (an1.west) -- ++(-0.22,0) |- (sub2.east);
\node[op, text width=12.9cm, anchor=north] (roll) at ($(sub2.south)+(0,-0.32)$) {\textbf{relations carried to the company level}, both endpoints resolved to their owning companies, none lost:\\[1pt]
--\enspace company edges 3,072 (from 4,552 raw) \enspace--\enspace self-loops 167 (763), kept out of the topology as internal-supply attributes \enspace--\enspace anonymous-side edges 576 (603)\\
--\enspace excluding self-loops, 3,648 graph edges ($3{,}072+576$). Conservation of all 5,918 relations and 34,736 evidence points asserted in code};
\draw[arr] (top2.south) -- (roll.north -| top2.south);
\draw[arr] (sub2.south) -- (roll.north -| sub2.south);
\draw[arr] (an1.south) -- (roll.north -| an1.south);
\node[stage, below=0.32cm of roll] (kg) {\textbf{Ecosystem graph}\\ 2,617 entities: 2,069 companies and organizations,\\ 536 anonymous, 12 units with no parent found\\ 3,647 company-level relations (one contradicted edge removed, D.5)};
\draw[arr] (roll) -- (kg);
\node[stage, below=1.45cm of kg] (net) {\textbf{Commercial data-supply network}\\ 1,394 nodes (named 975 + anonymous 419)\\ 1,959 typed commercial edges (labour 1,158 $\cdot$ data 503 $\cdot$ model 298)};
\draw[arr] (kg) -- (net) node[midway, right=2.2mm, lbl, text width=6.6cm] {headquarters retrieval per entity (found: companies 96.6\% $\cdot$ subsidiaries 99.1\% $\cdot$ organizations overall 97.2\%). Filtering (D.5): only commercial relations carrying data dependence are kept};
\node[op, text width=10.4cm, below=0.3cm of net] (sweep) {\textbf{final hand audit, duplicate detection (D.6):} five mechanical rules generate candidate pairs over the built network's 975 named nodes. Hand adjudication confirms 8 duplicate pairs (7 top-level, 1 unattached unit). Merging these pairs means that 8 edges collapse onto existing edges and 1 becomes a self-loop, all of them labour};
\draw[arr] (net) -- (sweep);
\node[final, below=0.3cm of sweep] (netf) {\textbf{Final commercial data-supply network}\\ 1,386 nodes (named 967 + anonymous 419)\\ 1,950 typed commercial edges (labour 1,149 $\cdot$ data 503 $\cdot$ model 298)};
\draw[arr] (sweep) -- (netf);
\end{tikzpicture}}%
\caption{The construction funnel from reports to the commercial network, organized by the three pools of the identification verdicts, each pool carrying its own operations and audit. Dashed arrows mark the two cross-pool flows (32 newly created top-level nodes and 16 re-attached named teams). A given anonymous counterparty can hold one edge with each of several companies, so anonymous-side edges outnumber anonymous nodes.}
\label{fig:funnel}
\end{figure}
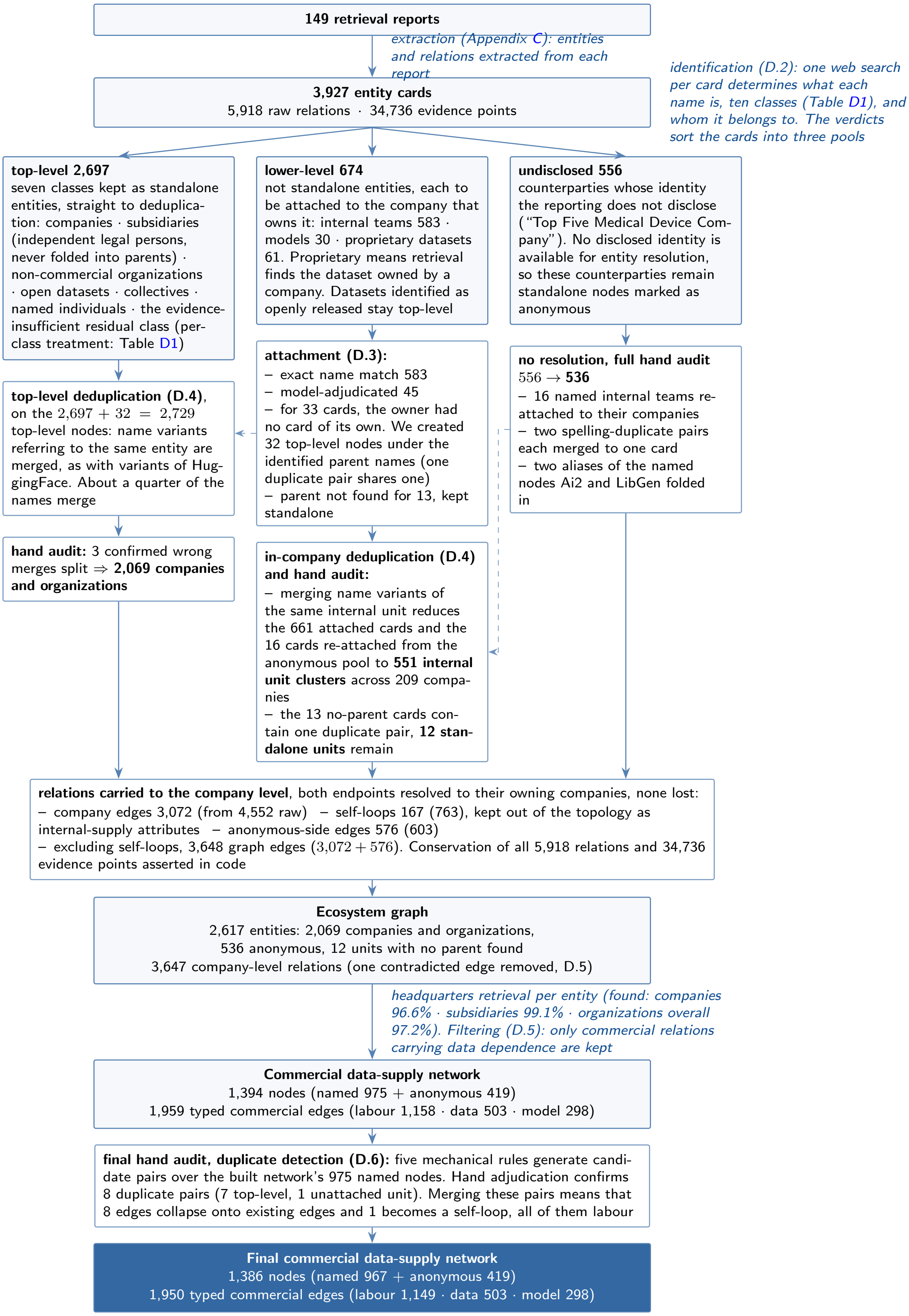

Figure~\ref{fig:funnel} gives the construction steps and counts. Identification sorts the 3,927 entity cards into top-level, lower-level and anonymous pools. Top-level entities proceed to deduplication, while teams, models and proprietary datasets are attached to their owners. Counterparties whose identities are not disclosed remain standalone anonymous nodes. All anonymous records and every cluster containing more than one record are reviewed manually. Final duplicate detection then checks whether the same entity remains as two separate nodes. Every correction triggers a scripted rebuild of all downstream artifacts. Raw relations are then carried to company level by replacing both endpoints with their owning companies. Program assertions verify that all 5,918 relations and 34,736 evidence records are conserved.

\FloatBarrier

\subsection{The identification layer}\label{app:identify}

Hierarchical attribution requires us to identify what each name refers to and, where relevant, which organisation owns it. For each entity card, deepseek-v4-flash searches the web for up to three rounds, rewriting the query after each round. From the returned snippets, it assigns one of the ten entity classes in Table~\ref{tab:idclasses}. For lower-level entities it also records the parent organisation's name and aliases. Decisions rely only on the returned snippets. When they do not provide enough information, the card is marked low confidence and the parent remains empty.

\begin{table}[!htbp]
\centering\footnotesize
\caption{Class labels and their distribution over all 3,927 cards.}
\label{tab:idclasses}
\begin{tabularx}{\textwidth}{@{}llLr@{}}
\toprule
Label & Treatment & Meaning & Cards \\
\midrule
\texttt{parent\_company} & kept top-level & Independent company or group, owned by no larger company & 969 \\
\texttt{non\_commercial\_org} & kept top-level & Non-commercial institution (universities, research institutes, government bodies, media) & 632 \\
\texttt{subsidiary} & kept top-level & Legally independent subsidiary controlled by a parent and never folded into the parent & 598 \\
\texttt{team} & attached to its parent & Internal team, department or laboratory of a company, no separate legal identity & 583 \\
\texttt{undisclosed} & anonymous pool & Anonymous, confidential or undisclosed counterparty that takes no part in resolution & 556 \\
\texttt{group} & kept top-level & Collective of people or institutions that is no single legal person, such as Appen's crowd-worker network or the C9 university league & 218 \\
\texttt{dataset} & split by ownership & Dataset or corpus. Proprietary ones (61) are attached to their owner, openly released ones (108) stay top-level & 169 \\
\texttt{other} & kept top-level & Residual cases and cards whose evidence does not suffice to fix a class. Kept as unidentified standalone entities. & 145 \\
\texttt{model} & attached to its developer & Model or model family & 30 \\
\texttt{person} & kept top-level & Named individual & 27 \\
\bottomrule
\end{tabularx}
\end{table}

A model from an independent family, qwen3.5-flash, re-checks the identifications against exactly the snippet evidence used by the generating side. It judges whether those snippets support the asserted class and parent. All 1,420 entities asserting a parent were checked individually, and 83.5\% of the parentage assertions, or 1,186, were supported. Support rates were 96.4\% for models, 97.8\% for non-commercial organizations, 92.0\% for subsidiaries, 87.3\% for datasets and 74.4\% for teams. The lower team rate mainly reflects the strictness of the re-check. Team names are often descriptive designations that do not appear verbatim on a web page. Of the 145 rejected team assertions, 128, or 88\%, include the parent's name within the team name itself, as in ``Baidu ERNIE Team''.

We also ran a blind human check after the initial re-check round. The sample contained 100 of the 1,204 assertions then on record and was stratified by the re-check verdict. It included 75 supported and 25 rejected assertions, with the rejected stratum sampled at twice its population share, using random seed 42. The human judged each assertion without seeing the re-check verdict, and the verdicts agreed in 78 cases. None of the 75 supported assertions was overturned. The human agreed with three of the 25 rejections. All 22 disagreements arose because the re-check required the entity name to appear verbatim in the snippets, a stricter standard than the human applied. The 83.5\% rate is therefore a conservative lower bound.

\FloatBarrier

\subsection{Hierarchical attribution}\label{app:attach}

Following Table~\ref{tab:idclasses}, the 3,927 cards form three pools. There are 2,697 top-level entities, 674 lower-level entities comprising 583 teams, 30 models and 61 proprietary datasets, and 556 anonymous counterparties. Subsidiaries remain separate because they have independent legal personality and outward supply behaviour. Folding a subsidiary into its parent, such as Google into Alphabet, would assign supply relations to a company that was not the transacting party. Anonymous cards do not enter entity resolution and remain standalone nodes.

Each lower-level unit is attached to a parent in the following order.

\begin{enumerate}
\item The parent name given by the identification layer (the unit's own name where none was given) is matched exactly against all entity names.
\item If exact matching fails, we use text embeddings to retrieve the ten most similar candidate names. A large language model then judges which organisation the unit belongs to. The model's decision concerns organisational membership, rather than name similarity. For example, ``Meta Analysis Team'' does not belong to Meta.
\item If the matched owner is itself an internal unit, we follow its ownership links until we reach a top-level organisation. We retain the intermediate units in the ownership record.
\item If no match is found but the identification step supplied a parent name, we create a top-level node with that name. If no parent name is available, the unit remains a standalone node.
\end{enumerate}

\subsection{Modifications and parameters of entity resolution}\label{app:er}

\begin{figure}[!tbp]
\centering
\begin{tikzpicture}[
  font=\footnotesize\sffamily,
  stage/.style={draw=ink!70, semithick, fill=panel, rounded corners=1pt,
    align=left, text width=8.3cm, inner sep=5pt},
  branch/.style={draw=ink!60, semithick, fill=white, rounded corners=1pt,
    align=left, text width=3.95cm, inner sep=4pt, font=\scriptsize\sffamily,
    minimum height=2.9cm},
  final/.style={stage, align=center, fill=ink!85, text=white},
  dev/.style={draw=none, fill=ink!85, text=white, font=\tiny\bfseries\sffamily,
    inner sep=2.5pt, rounded corners=1pt},
  devnote/.style={font=\tiny\sffamily, text=black!65, align=left, text width=3.1cm},
  notebox/.style={draw=ink!45, semithick, dashed, fill=white, rounded corners=1pt,
    align=left, text width=11.4cm, inner xsep=5pt, inner ysep=7pt,
    font=\scriptsize\sffamily},
  arr/.style={-{Stealth[length=2.2mm]}, semithick, draw=ink!70},
  lbl/.style={font=\scriptsize\itshape\sffamily, text=ink, align=left, text width=4.2cm}]
\node[stage, align=center] (names) {\textbf{2,729 top-level names}};
\node[stage, below=0.62cm of names] (blocks) {names embedded as vectors (only the name is encoded) and cosine similarity computed pairwise. Names at similarity $\geq 0.75$ connect into groups, and groups are never compared with one another};
\node[branch, below=0.62cm of blocks, xshift=-2.25cm] (small) {\textbf{small group ($\leq$10 names)}\\ the whole group goes to the model as one batch};
\node[branch, below=0.62cm of blocks, xshift=2.25cm] (large) {\textbf{large group ($>$10 names)}\\ $k$-means splits the group's vectors into at most 5 subclusters. Batches of 10 are drawn round-robin across subclusters, so each batch mixes more and less similar names (Note~A)};
\node[stage, below=0.62cm of large.south, xshift=-2.25cm] (judge) {\textbf{model equivalence judging by batch:} which names in the batch refer to the same entity, judged on a per-name profile (name $\cdot$ supply roles $\cdot$ region $\cdot$ mention count $\cdot$ up to 3 evidence descriptions), not on the name alone};
\node[stage, below=0.62cm of judge] (rep) {\textbf{representative iterative merging, within each group (Note~B):}\\[1pt]
1.\enspace each cluster's most-mentioned name becomes its representative\\
2.\enspace representatives are re-packed into batches by name similarity, similar representatives landing in one batch\\
3.\enspace each batch is re-judged. When representatives refer to the same entity, their entire clusters are merged\\
4.\enspace stop when the cluster count stops falling, at most 5 rounds};
\node[stage, below=0.62cm of rep] (cross) {\textbf{cross-group adjudication:} cluster pairs whose similarity falls in $[0.55, 0.75)$, and who therefore sit in different groups, are judged pair by pair};
\node[final, below=2.1cm of cross] (out) {\textbf{2,069 canonical entities} (with the human-audit corrections)};
\draw[arr] (names) -- (blocks);
\draw[arr] (blocks.south) ++(0,-0.05) -- (small.north);
\draw[arr] (blocks.south) ++(0,-0.05) -- (large.north);
\draw[arr] (small.south) -- (judge.north -| small.south);
\draw[arr] (large.south) -- (judge.north -| large.south);
\draw[arr] (judge) -- (rep);
\draw[arr] (rep) -- (cross);
\draw[arr] (cross) -- (out) node[midway, right=2.2mm, lbl] {every merge requires explicit model approval. Failed or anomalous calls never merge, so faults miss merges rather than create them};
\node[dev, right=1.5mm of judge.east, yshift=2mm] (d1) {deviation 1};
\node[devnote, below=0.8mm of d1.south west, anchor=north west] {the original judges on database attribute fields. We judge on compiled profiles};
\node[dev, anchor=west] (d2) at ($(rep.east)+(0.15,0.72)$) {deviation 2};
\node[devnote, below=0.8mm of d2.south west, anchor=north west] {at step 1, the original takes the name nearest the cluster centre as representative};
\node[dev, anchor=west] (d3) at ($(rep.east)+(0.15,-1.05)$) {deviation 3};
\node[devnote, below=0.8mm of d3.south west, anchor=north west] {at step 4, the original judges in a single pass};
\node[notebox, anchor=north west] (nA) at ($(out.south west)+(0,-0.62)$) {When a batch contains only similar names, the model has no clear examples of different entities to compare them with. Including less similar names provides these comparisons and helps the model distinguish aliases from separate entities.};
\node[dev, anchor=west] at ($(nA.north west)+(0.32,0)$) {Note~A, mixing more and less similar names};
\node[notebox, anchor=north west] (nB) at ($(nA.south west)+(0,-0.45)$) {When a group is too large for one batch, names for the same entity may fall into different batches and remain uncompared. Each cluster has one representative name, so later rounds contain fewer names. Regrouping representatives by name similarity can then bring previously separated names into the same batch. If the model judges two representatives to be the same entity, we merge their whole clusters. Each round can therefore compare names that earlier batches kept apart.};
\node[dev, anchor=west] at ($(nB.north west)+(0.32,0)$) {Note~B, representative iterative merging};
\end{tikzpicture}
\caption{Top-level deduplication as instantiated from \citet{fu2025}, with its three deviations from the original marked at the stages where they act. Notes A and B give the motivation of the two batching devices.}
\label{fig:dedup}
\end{figure}
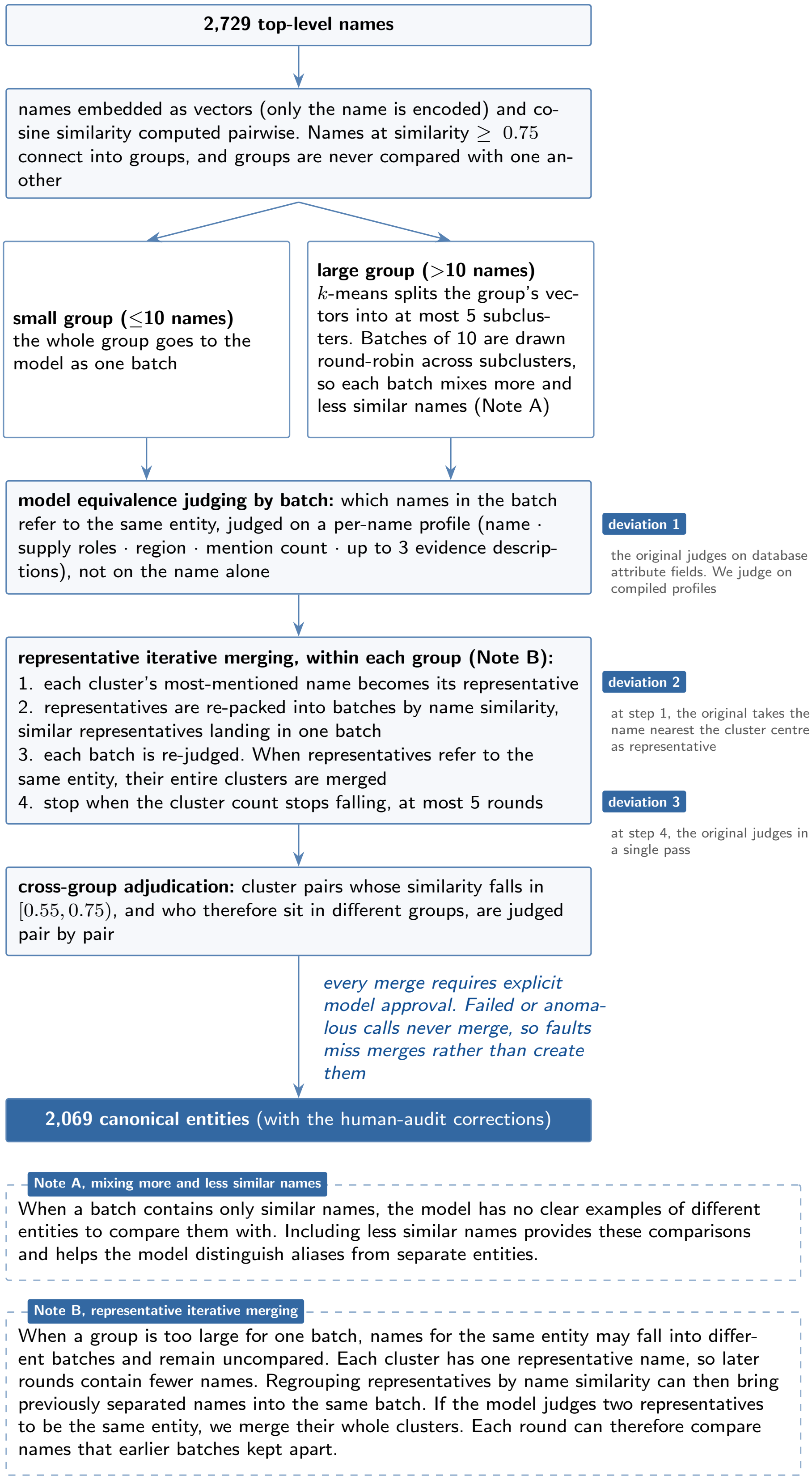

\textbf{Top-level deduplication.} A company may appear under several names among the top-level nodes, and deduplication merges these name variants into one entity. The algorithm follows the LLM-based in-context clustering method of \citet{fu2025}. Figure~\ref{fig:dedup} marks the three deviations in our implementation, and Table~\ref{tab:erparams} gives the parameters.

\FloatBarrier

Deviation~1 follows from the data structure. The original method operates on database records with attribute fields, while our entities initially have only names. We therefore compile a profile for each card from its name, supply roles, region, cross-report mention count and up to three descriptions sampled from the evidence attached to the entity and its edges. Equivalence is judged from these profiles. The instructions also encode the domain rules. Name variants, abbreviations and cross-language names of one entity may merge, while a parent remains separate from its named sub-units and platforms.

\begin{table}[!htbp]
\centering\footnotesize
\caption{Top-level deduplication parameters. All sources of randomness are fixed, making the run reproducible.}
\label{tab:erparams}
\begin{tabular}{@{}ll@{}}
\toprule
Parameter & Value \\
\midrule
Embedding model & text-embedding-v4 (multilingual, 1{,}024 dimensions), names only \\
Equivalence-judging model & deepseek-v4-flash, temperature 0, 14{,}670 calls in total \\
Grouping threshold & cosine similarity 0.75, connected components form groups \\
Cross-group candidate band & $[0.55, 0.75)$, adjudicated pair by pair \\
Batch size & 10 records, with large groups batched by $k$-means round-robin (at most 5 subclusters) \\
Representative merging & to convergence, at most 5 rounds, using the most-mentioned member as representative \\
Retries & 3 per call, with key rotation \\
\bottomrule
\end{tabular}
\end{table}

Deduplication merges about a quarter of the names. Every multi-member cluster was re-checked by hand, and three confirmed wrong merges were split. The top level therefore contains 2,069 canonical entities.

\textbf{In-company deduplication.} After attachment, sub-units under one parent may contain duplicate aliases for the same unit, such as ``Human Data Team'' and ``OpenAI Human Data Team''. Cards are grouped by parent company, and a large model merges only aliases that denote the same unit. Cards without a parent form a separate bucket under the same rule. Within-company alias merging does not change company-level topology. The subsequent relation-merging step moves relations recorded on lower-level units to their owning company. Thus, a report stating that Scale AI supplies Meta AI, Meta's internal research division, becomes Scale AI supplying Meta and lands on the same company-level edge as relations recorded directly on Meta.

\FloatBarrier

\subsection{The order of adjudication in network filtering}\label{app:filter}

We apply two fixed rules to select the commercial data-supply network from the merged graph. The rules operate on the fields of Table~\ref{tab:ontology} and are executed uniformly in code.

\textbf{Rule one, dependence type (on \texttt{relationship\_type}).} The 5,918 raw relations comprise 2,210 labour, 1,563 data, 580 model, 734 compute and 831 other relations. The three classes carrying data dependence contain 4,353 relations and are retained. Compute-only relationships are excluded because they do not carry the data dependence examined in this network. We also exclude pure investment and acquisition relations in the other class. Self-loops whose endpoints resolve to one company do not enter the topology and are stored as internal-supply attributes of that node.

\textbf{Rule two, commercial character (on \texttt{deal\_type}).} A relation may carry several arrangement types, while an institution's commercial status comes from its identification class. The rules below are applied in order, and the first matching rule decides.

\begin{enumerate}
\item A relation containing \texttt{market} or \texttt{equity\_linked} is ruled commercial.
\item A relation containing \texttt{in\_house} is ruled commercial if either endpoint is a commercial institution, and commons otherwise.
\item A relation purely \texttt{open\_or\_grant} is ruled commons.
\item A relation with no recorded arrangement is ruled commons if the supplying end is a fully non-commercial institution, and commercial otherwise.
\end{enumerate}

Rule 2 retains in-house supply as commercial when at least one endpoint is a commercial organisation. Supply between legally separate companies in the same group is still priced and recorded in their accounts. These relationships can change with geopolitical conditions or market structure. A group may buy more from independent suppliers or rely more heavily on companies it controls.

The filter acts on edges rather than entities, so paid transactions involving universities or government agencies enter like any other edge. One edge flagged during quality evaluation was removed from the filtered result because its sources explicitly denied a commercial agreement: The Atlantic supplying data to Cohere. Every other flagged assertion was reviewed and retained (Section~\ref{sec:quality}).

\subsection{The final duplicate detection}\label{app:dupsweep}

Deduplication can err through both over-merging and under-merging. The manual review of every multi-member cluster in Section~\ref{app:er} checks for over-merges. Under-merging occurs when two records referring to the same entity remain as separate nodes, a known difficulty in entity resolution \citep{christophides2021,fu2025}. Detecting these cases requires more than name comparison because an entity may change its name or use different names across languages. The built commercial network contains 975 named nodes and roughly 475,000 possible pairs, too many for direct inspection. The five rules in Table~\ref{tab:dupsweep} reduced this space to 312 candidate pairs. Each was adjudicated by hand using the two entities' evidence, headquarters and relations.

\begin{table}[!htbp]
\centering\footnotesize
\caption{The five candidate-generation rules used for final duplicate detection. Candidates are generated mechanically, and every pair is adjudicated by hand.}
\label{tab:dupsweep}
\begin{tabular}{@{}lp{9.6cm}@{}}
\toprule
Rule & Candidate condition \\
\midrule
Seed reconciliation & each of the 149 seed organizations must resolve to exactly one node. If a seed's name variants match two nodes, the nodes form a candidate pair \\
Name containment & after normalization, stripping legal suffixes and punctuation, one name contains the other \\
Name similarity & character-sequence similarity of the normalized names at 0.80 or above \\
Shared corporate domain & the two entities' evidence URLs share a corporate web domain that matches one side's name \\
Identity marker & one entity's evidence notes name the other immediately after a fixed marker vocabulary (\emph{now}, \emph{formerly}, \emph{renamed}, \emph{rebranded}, \emph{known as} and variants), a recorded rename or alias statement \\
\bottomrule
\end{tabular}
\end{table}

The two records in each of eight pairs were confirmed to refer to the same entity and were merged. The pairs typically linked a Chinese name to its English brand name, as with Haitian Ruisheng and DataoceanAI. The earlier name-matching step had treated these names as separate entities. The other 304 pairs were not merged because the evidence was insufficient or the entities were independent companies under the method's rules.

\FloatBarrier

\section{Judging Rules and Expert Calibration of the Quality Evaluation}\label{app:quality}

This appendix gives the execution standard for the quality evaluation in Section~\ref{sec:quality}, reproduces the judging rules verbatim and documents the expert-review protocol. Table~\ref{tab:quality} reports the scores and per-field results, which are not repeated here.

\subsection{Judged unit and execution standard}\label{app:judging}

The smallest evaluation unit is one assertion in one report. It may assert the existence of a relation or one populated field on a relation or entity. A unit's evidence comprises all original web pages cited for it. For a relation unit, this set also includes the pages cited for its two endpoint entities in the same report (Section~\ref{sec:quality}). The qwen3.5-flash judge and the DeepSeek-V4-Pro extractor belong to different model families, so no family evaluates its own output. Each page is read up to twenty thousand characters. A unit citing more than ten pages is judged in batches of ten, and support from any batch counts as support. A contradiction flag is retained only when no batch supports the assertion. For units with at least one reachable source, judge verdicts are binary. A unit is supported when the pages state the asserted value or facts that amount to it. In all other cases, the unit is classified as not supported. Sources that actively point to a different value add a contradiction flag. Every unit receives an outcome. Units with no reachable source after pooling, one on the existence axis and 55 on the field axis, remain in the automated support-rate denominators and contribute zero support. They are recorded separately as unverifiable and excluded from expert calibration because no source-based reassessment is possible.

The judge also receives a list of alternative names for each entity, identified during entity resolution. This list establishes name identity only and contains no relation facts.

The three judging rule texts below reproduce the original wording. The few-shot examples are omitted here and released in full with the code.

\begin{promptpanel}{Field judging rule}
You are an auditor for an academic knowledge graph of the LLM DATA supply chain.\\
You are an auditor given ONE \{kind\} (an entity OR a directed relationship), the typed FIELD VALUES an extractor assigned to it, and the SOURCE TEXT: content fetched from the original web pages cited for this \{kind\}. The source text is cited for the \{kind\} as a whole, not for individual fields.\\
Your task: for EACH field, decide whether the SOURCE TEXT as a whole establishes the assigned value. The field values are labels from the codebook below; judge whether the source text establishes the label's DEFINITION, not whether the label word itself appears.

\medskip
Pick exactly ONE verdict per field:\\
- "supported": the source text establishes the value, either by stating it or by describing facts that amount to it.\\
- "not\_supported": the source text is not sufficient to establish the assigned value.

\medskip
Additionally set "contradicts": true ONLY when the source text actively points to a DIFFERENT value; otherwise false.

\medskip
\textrm{\itshape [nine worked examples omitted]}

\medskip
For ARRAY fields, judge the WHOLE field: "supported" only if EVERY listed value is supported; "not\_supported" if any listed value has no basis or is contradicted (set "contradicts" accordingly). Name the failing value in the reason.

\medskip
Return STRICT JSON ONLY (no fences, no prose), one entry per field shown:\\
\{"<field>": \{"verdict": "supported|not\_supported", "contradicts": true|false, "reason": "<=25 words, state what the source text says or only says"\}\}
\end{promptpanel}

\begin{promptpanel}{Judge notes (issued with the field rule)}
JUDGE NOTES (decision rules applied when reading the source text):\\
- NAME RESOLUTION: the source may refer to an entity by a different name than the assigned label -- a translation, transliteration, former name, stock ticker, or the entity's well-known products and models. Resolving such references to the entity is part of reading the source, not outside knowledge. Do not import facts beyond the identity of the name.\\
- market: a commercial engagement between independent commercial parties -- described as client, customer, partnership, or cooperation around the supplied product or service -- is a market arrangement unless the text indicates an equity tie, the same corporate group, or free / open provision. Commercial terms such as prices or fees are rarely published and are not required.\\
- sector: an entity described as a company, business, startup, or vendor, or shown operating commercially (clients, pricing, sales, funding), is commercial; universities and research institutes are academic; ministries and state agencies are government.\\
- labor\_geography: delivery locations described for the supplier's workforce apply to its client engagements, unless the text places the specific engagement elsewhere. For in-house work described with no separate delivery location, the company's own location is where the work is performed.
\end{promptpanel}

\begin{promptpanel}{Existence judging rule}
You are an auditor for a knowledge graph of the LLM DATA supply chain.\\
You are given ONE directed relationship (source -> target) and the SOURCE TEXT: content fetched from the original web pages cited for this relationship.\\
Your task: decide ONLY whether the SOURCE TEXT as a whole establishes that THIS LINK EXISTS, i.e. source and target really have some supply / business / ownership connection (source supplies, serves, sells to, works with, invests in, or is part of target). IGNORE whether the specific relationship label is right; judge ONLY that a real link exists.

\medskip
Pick exactly one verdict:\\
- "supported": the source text establishes the connection.\\
- "not\_supported": the source text is not sufficient to establish the connection.

\medskip
Additionally set "contradicts": true ONLY when the source text actively indicates the two are NOT connected; otherwise false.

\medskip
\textrm{\itshape [three worked examples omitted]}

\medskip
Return STRICT JSON ONLY: \{"verdict": "supported|not\_supported", "contradicts": true|false, "reason": "<=25 words, state what the source text says or only says"\}
\end{promptpanel}

The existence judgment also receives the name-resolution note and the list of alternative entity names.

\subsection{Expert-review protocol}\label{app:humanvalidation}

\textbf{Review interface.} The interface presented both experts with the same assertion, field definition, decision rules and complete list of cited original URLs used for Qwen's evidence input. Neither expert had ever seen Qwen's item-level outcomes, three-run votes or rationales. The interface explicitly required them to verify the original web content and base their judgements on it.

For each relation unit, the evidence pool combined citations attached to the relation with those attached to both endpoint entities. The reviewed units contained a median of 42 cited sources and a maximum of 94. To help the experts find relevant evidence, \texttt{deepseek-v4-pro-0813} identified potentially relevant URLs and passages before review. It also linked passages that might need to be read together. It did not decide whether an assertion was supported. The complete URL list remained available, and the experts checked the original pages before making their final judgements.

\textbf{AC1 calculation.} We compare expert--expert and Qwen run--run agreement using the same reviewed units. These comprise 100 relation-existence and 77 relation-level field units with three Qwen outcomes. The 23 single-scored \texttt{sector} units are excluded from both comparisons.

For two raters $A$ and $B$, axis $a$ denotes either relation existence or field support. Let $T_{ak}^{(A,B)}$ denote the reviewed units in Qwen sampling stratum $k\in\{0,1\}$ for which both raters have binary outcomes. The two strata contain assertions classified by Qwen as supported or not supported. The stratum weight $w_{ak}$ is its proportion among all eligible assertions with binary Qwen outcomes on axis $a$. We write $y_A(u)=1$ when $A$ judges unit $u$ supported and $y_A(u)=0$ when it judges it not supported. The weighted proportions for the four possible pairs of judgements are
\begin{equation}
p_{ij,a}^{(A,B)}
=
\sum_{k\in\{0,1\}} w_{ak}
\frac{\sum_{u\in T_{ak}^{(A,B)}}\mathbf{1}\{y_A(u)=i,\ y_B(u)=j\}}
     {|T_{ak}^{(A,B)}|},
\qquad i,j\in\{0,1\}.
\label{eq:expert_cells}
\end{equation}
Here, $A$ and $B$ denote either the two experts or two Qwen runs. We omit the comparison and axis indices in the following explanation. The proportion $p_{11}$ covers assertions that both raters judged supported. The proportions $p_{10}$ and $p_{01}$ cover assertions judged supported only by $A$ and only by $B$, respectively. The proportion $p_{00}$ covers assertions that both raters judged not supported. The observed agreement and the mean support proportion are
\begin{equation}
P_o=p_{11}+p_{00},
\qquad
\bar p=\frac{(p_{11}+p_{10})+(p_{11}+p_{01})}{2}.
\end{equation}
For two raters and binary outcomes, Gwet's AC1 is
\begin{equation}
\mathrm{AC1}
=
\frac{P_o-2\bar p(1-\bar p)}
     {1-2\bar p(1-\bar p)}.
\label{eq:expert_ac1}
\end{equation}
This is the binary form of Gwet's original definition \citep{gwet2008}. The reported Qwen run--run value is the arithmetic mean across the three run pairs,
\begin{equation}
\overline{\mathrm{AC1}}_{\mathrm{run\text{-}run},a}
=
\frac{\mathrm{AC1}_{a}^{(1,2)}+\mathrm{AC1}_{a}^{(1,3)}+\mathrm{AC1}_{a}^{(2,3)}}{3}.
\label{eq:runrun_ac1_mean}
\end{equation}

\FloatBarrier

\section{Robustness of the Conclusions}\label{app:robustness}

This appendix reports the random-perturbation check referenced in Section~\ref{sec:quality}.

\subsection{Design}

The check covers five concluding criteria from the main text. A1 measures how far the network-wide overlap $\Omega$ deviates from null model A, which rewires by degree propensity, and null model B, which swaps edges while preserving degrees (Section~\ref{sec:systemic}). A2-1 compares the share of supply edges cut by targeted removal of top suppliers with random removal (Figure~\ref{fig:risks}a). A2-2 compares the reach upper bound of the top supplier with the mean reach of all suppliers (Figure~\ref{fig:risks}b). Among relationships whose two endpoints are in the United States or China, B1 is the proportion that stays within the same country (Section~\ref{sec:geo}). B2 counts, by direction, cross-border model-supply edges that feed a model developer (Figure~\ref{fig:crosscamp}). Of the nine US-to-China model edges in Section~\ref{sec:geo}, seven feed developers, and none of the three China-to-US model edges does. The developer role is computed on the observed network and held fixed.

Random edge deletion tests sensitivity to relationships that may have been included incorrectly. Each replicate deletes a uniformly random 10\%, 15\% or 20\% of the commercial network's edges, corresponding to 195, 292 and 390 edges. Direction reversal tests sensitivity to errors in identifying the supplier and buyer. Each replicate reverses a uniformly random 10\%, 15\% or 20\% of the edges. Every perturbation level uses 500 replicates.

Each criterion is evaluated under the perturbation family that can change it. Direction reversal affects A1, A2 and B2 because these criteria use edge direction. B1 depends only on the countries of the two endpoints and is invariant to reversal, so deletion provides its check. Deletion creates no new edges, leaving the China-to-US count for B2 at its baseline of zero, so reversal provides the relevant check for B2.

\subsection{Results}

\begin{table}[!htbp]
\centering\footnotesize
\caption{The five criteria under random edge deletion at three strengths.}
\label{tab:robustdel}
\begin{tabular}{@{}lrrrr@{}}
\toprule
& & \multicolumn{3}{c}{Share of edges deleted (mean $\pm$ sd, 500 replicates)} \\
\cmidrule(lr){3-5}
Criterion & Baseline & 10\% & 15\% & 20\% \\
\midrule
A1 $\Omega$ & 91.169 & 72.2 $\pm$ 8.4 & 64.4 $\pm$ 8.7 & 57.2 $\pm$ 8.9 \\
A1 $z_A$ (propensity null) & $+2.96$ & $+2.64\pm0.61$ & $+2.54\pm0.74$ & $+2.35\pm0.87$ \\
A1 $z_B$ (degree-preserving null) & $+4.72$ & $+4.64\pm0.72$ & $+4.49\pm0.87$ & $+4.24\pm1.00$ \\
A2-1 cut share, top 20 removed & 0.294 & 0.300 $\pm$ 0.013 & 0.303 $\pm$ 0.015 & 0.304 $\pm$ 0.017 \\
A2-1 cut share, top 40 removed & 0.446 & 0.459 $\pm$ 0.017 & 0.463 $\pm$ 0.018 & 0.466 $\pm$ 0.021 \\
A2-1 random-40 control & 0.060 & 0.065 $\pm$ 0.002 & 0.068 $\pm$ 0.002 & 0.072 $\pm$ 0.002 \\
A2-2 top-supplier reach bound & 125 & 111.0 $\pm$ 6.3 & 104.4 $\pm$ 6.6 & 98.1 $\pm$ 7.3 \\
A2-2 reach / mean supplier reach & 8.766 & 8.89 $\pm$ 0.50 & 8.90 $\pm$ 0.55 & 9.03 $\pm$ 0.62 \\
B1 within-country share (US and China) & 0.946 & 0.946 $\pm$ 0.003 & 0.946 $\pm$ 0.004 & 0.946 $\pm$ 0.005 \\
B2 model supply into developers, US $\to$ CN & 7 & 6.3 $\pm$ 0.8 & 6.0 $\pm$ 1.0 & 5.6 $\pm$ 1.0 \\
B2 model supply into developers, CN $\to$ US & 0 & 0.0 $\pm$ 0.0 & 0.0 $\pm$ 0.0 & 0.0 $\pm$ 0.0 \\
\bottomrule
\end{tabular}
\end{table}

At each deletion level, the mean results remain consistent with the main findings (Table~\ref{tab:robustdel}). $\Omega$ falls mechanically as edges are removed, and the null models are recomputed on every perturbed network, making the $z$ score the comparable quantity. Across 1,500 replicates, $z_B$ remains significant at the one-sided 5\% level in 1,495. Its minimum is 1.34, and the five replicates below the significance threshold all occur at 20\% deletion. $z_A$ remains significant in 1,305 replicates and positive in 1,498. The gap between targeted and random removal never closes, with the smallest ratio in any replicate still 5.6. B1 remains centred at 0.946, ranging from 0.935 to 0.960. The US-to-China B2 count falls from 7 to 5.6 on average, while the difference between directions stays positive in all 1,500 replicates.

\begin{table}[!htbp]
\centering\footnotesize
\caption{The five criteria under random direction reversal at three strengths.}
\label{tab:robust}
\begin{tabular}{@{}lrrrr@{}}
\toprule
& & \multicolumn{3}{c}{Share of edges reversed (mean $\pm$ sd, 500 replicates)} \\
\cmidrule(lr){3-5}
Criterion & Baseline & 10\% & 15\% & 20\% \\
\midrule
A1 $\Omega$ & 91.169 & 132.9 $\pm$ 26.8 & 128.6 $\pm$ 23.3 & 120.9 $\pm$ 19.3 \\
A1 $z_A$ (propensity null) & $+2.96$ & $+4.13\pm1.25$ & $+3.97\pm1.31$ & $+3.74\pm1.26$ \\
A1 $z_B$ (degree-preserving null) & $+4.72$ & $+6.45\pm1.43$ & $+6.33\pm1.54$ & $+6.04\pm1.48$ \\
A2-1 cut share, top 20 removed & 0.294 & 0.327 $\pm$ 0.021 & 0.330 $\pm$ 0.021 & 0.331 $\pm$ 0.019 \\
A2-1 cut share, top 40 removed & 0.446 & 0.483 $\pm$ 0.025 & 0.484 $\pm$ 0.026 & 0.483 $\pm$ 0.024 \\
A2-1 random-40 control & 0.060 & 0.056 $\pm$ 0.002 & 0.055 $\pm$ 0.002 & 0.054 $\pm$ 0.002 \\
A2-2 top-supplier reach bound & 125 & 122.5 $\pm$ 10.2 & 121.5 $\pm$ 10.7 & 118.3 $\pm$ 11.6 \\
A2-2 reach / mean supplier reach & 8.766 & 4.04 $\pm$ 0.88 & 3.45 $\pm$ 0.59 & 3.16 $\pm$ 0.47 \\
B1 within-country share (US and China) & 0.946 & 0.946 $\pm$ 0.000 & 0.946 $\pm$ 0.000 & 0.946 $\pm$ 0.000 \\
B2 model supply into developers, US $\to$ CN & 7 & 6.5 $\pm$ 0.9 & 6.2 $\pm$ 1.1 & 6.1 $\pm$ 1.2 \\
B2 model supply into developers, CN $\to$ US & 0 & 0.9 $\pm$ 0.9 & 1.4 $\pm$ 1.1 & 1.8 $\pm$ 1.1 \\
\bottomrule
\end{tabular}
\end{table}

At each reversal level, the mean results retain the patterns observed in the original network (Table~\ref{tab:robust}). Across the 1,500 replicates, $z_B$ remains significant at the one-sided 5\% level in every case, with a minimum of 1.71. $z_A$ remains significant in 1,444 replicates and positive in 1,496. The directional asymmetry stays positive in 1,464. For A2-2, the top supplier's reach relative to the mean across suppliers falls from 8.8 to 3.2. The ratio remains above one, although its magnitude is smaller. Reversal raises $\Omega$ from 91 to between 121 and 133 and raises the associated A1 $z$ scores. This perturbation therefore does not stress A1, while deletion provides the relevant stress test.

\FloatBarrier

\subsection{Baseline and settings}

$z_A$ and $z_B$ come from Monte Carlo null models and vary mildly with the number of draws. The table baselines and all perturbation evaluations use 500 draws for null model A and 200 for null model B. The main-text values $z_A=+3.03$ and $z_B=+5.05$ use 2{,}000 and 1{,}000 draws and are the more accurate estimates. The two settings differ by no more than 0.35. The A2-1 random control is also a Monte Carlo mean based on 200 draws, while its baseline column gives the closed-form expectation $40/665$. The remaining table quantities involve no sampling. Significance is evaluated one-sided at the 5\% level, $z \ge 1.645$, matching the one-sided empirical $p$ in the main text. All random seeds are fixed, and rerunning reproduces the tables digit for digit.

\subsection{Tracing upstream and downstream supply relationships}\label{app:closure}

Sections~\ref{sec:systemic} and~\ref{sec:geo} use directed paths to trace direct and indirect supply relationships. Let $G=(V,E)$ be a directed graph in which $j\to t$ means that $j$ supplies $t$. We write $j\rightsquigarrow i$ when a directed path runs from $j$ to $i$.

On the model-supply graph, the downstream closure
\[
\mathrm{Desc}(i)=\{j\mid i\rightsquigarrow j,\ j\neq i\}
\]
contains all other organisations reachable from developer $i$ along model-supply links. Following outgoing links from $i$ and excluding $i$ from the reported set gives $\mathrm{Desc}(i)$. In Section~\ref{sec:systemic}, the developer's model reach is $\rho_i=|\mathrm{Desc}(i)|$. For the upper bound on the reach of data poisoning, we start with the affected suppliers' direct buyers and add the organisations reachable downstream through those buyers' models. Each organisation is counted once.

On the labour-supply graph $G_L=(V_L,E^L)$, the upstream closure
\[
U_i=\{i\}\cup\{j\mid j\rightsquigarrow i\}
\]
contains developer $i$ and all organisations that supply it with labour directly or indirectly. To obtain $U_i$, we use breadth-first search to follow incoming links from $i$. Starting with $U_i^{(0)}=\{i\}$, we expand the set one tier at a time according to
\[
U_i^{(k+1)}
=
U_i^{(k)}
\cup
\bigl\{j\mid (j\to t)\in E^L
\text{ for some }t\in U_i^{(k)}\bigr\}.
\]
The first round adds the developer's direct labour suppliers. The second adds any of their suppliers that have not already been reached. An organisation first enters at round $k$ if its shortest labour-supply path to $i$ has length $k$. The search stops when a round adds no new organisation, at which point the resulting set is $U_i$. With adjacency lists and a record of visited nodes, each reachable node is expanded once and each edge is examined at most once. A single traversal therefore takes $O(|V|+|E|)$ time.

Section~\ref{sec:geo} uses these upstream relationships to measure two features of a developer's labour supply. For geographic breadth $B_i$, we take all labour relationships whose supplier and recipient both belong to $U_i$ and count the distinct work countries reported across them (equation~\eqref{eq:sc62-breadth}).

For the branch share $R_i$, each direct labour relationship from a supplier $s$ to developer $i$ starts a separate branch. We combine the countries reported on that relationship with those reported on the labour links upstream of $s$, tracing those links without passing back through $i$ (equation~\eqref{eq:sc62-branch}). Among branches with at least one reported work country, $R_i$ is the share for which the only reported country is the developer's headquarters country (equation~\eqref{eq:sc62-home}).

\FloatBarrier

\section{Evidence-Source Classification}\label{app:sources}

This appendix records the source-classification protocol behind Figure~\ref{fig:sources}. Classification operates at hostname level, with subdomains of one registrable domain judged separately because they may serve different publishing roles. For example, ashbyhq.com is the corporate site of a recruiting-software company, while jobs.ashbyhq.com is a job board carrying openings from other companies, so the two receive different classes. Each hostname is judged independently three times by qwen3.5-plus under the fixed codebook in Table~\ref{tab:codebook}. The majority decides, with a tie assigned to \texttt{other}. The judge sees only corpus-derived signals: the hostname, up to five cited page titles and up to three URL paths. No hand-maintained domain list is used. We classify each hostname by how it publishes or hosts information, rather than by who owns it.

\begin{table}[!htbp]
\centering\footnotesize
\caption{The ten source categories, defined by each website's publishing role.}
\label{tab:codebook}
\begin{tabularx}{\textwidth}{@{}p{2.0cm}X@{}}
\toprule
Class & Definition \\
\midrule
company & a single company's or commercial organization's own website about itself (corporate site, product pages, company blog on its own domain) \\
news & an editorial news organization or trade press with independent reporting, any language \\
wire & a press-release distribution service, publishing companies' announcements without editorial reporting \\
academic & scholarly venues and research institutions (preprints, journals, proceedings, universities, research institutes, think tanks, national research programmes) \\
platform & developer or artifact-hosting platforms where the cited content is a hosted artifact (models, datasets, code, packages) \\
social & user-generated content and personal publishing (social networks, forums, blogging platforms, video, Q\&A). A company's blog hosted on Medium or Substack is social \\
directory & aggregated profiles and reference works, compiled not reported (encyclopedias, business databases, review sites, job boards) \\
filing & statutory disclosure channels (securities regulators, exchange filing systems, corporate registries, annual-report repositories) \\
government & government bodies and intergovernmental organizations other than filing channels \\
other & none fits, or unidentifiable \\
\bottomrule
\end{tabularx}
\end{table}

The protocol has two checks. All three votes agree for 94.4\% of the 2,308 hostnames. A random sample of one hundred hostnames was also checked item by item against the codebook, with agreement in 98 cases.

\FloatBarrier

\section{Retrieval Settings}\label{app:models}

Retrieval uses the VeriTrace framework \citep{Zho26}, with the configuration in Table~\ref{tab:models}. Later-stage models are specified where their procedures are described. Appendix~\ref{app:extraction} covers extraction, Appendix~\ref{app:construction} covers identification and entity resolution, and Appendix~\ref{app:quality} covers the judge and expert calibration.

\begin{table}[!htbp]
\centering\footnotesize
\caption{The retrieval configuration. Retrieval ran in June 2026 over 149 runs.}
\label{tab:models}
\begin{tabular}{@{}p{6.4cm}p{7.4cm}@{}}
\toprule
Item & Value \\
\midrule
Planning, search formulation, cognitive graph, report writing & qwen3.5-plus \\
Page reading, result pre-filtering, source quality checking & qwen3.5-flash \\
Model service & Alibaba Cloud DashScope \\
Search engine & Serper, 10 results per query \\
Stop rule & stop when the agent marks the concepts in the seed's cognitive graph as resolved, or after 20 rounds \\
Model calls & 45,666 over the 149 runs \\
\bottomrule
\end{tabular}
\end{table}

\FloatBarrier

\end{document}